\pdfoutput=1
\documentclass[conference]{IEEEtran}
\usepackage[utf8]{inputenc}
\usepackage{times}
\usepackage[numbers,sort&compress]{natbib}
\usepackage{amsmath,amssymb,mathtools}

\usepackage{amsthm}
\usepackage{graphicx}
\usepackage{booktabs}
\usepackage{array}
\usepackage{tabularx}
\let\labelindent\relax
\usepackage{enumitem}
\usepackage{xspace}
\usepackage{xcolor}
\usepackage{placeins}
\usepackage{microtype}
\usepackage{tikz}
\usetikzlibrary{arrows.meta,calc,positioning,fit,backgrounds}
\PassOptionsToPackage{hyphens}{url}
\usepackage[bookmarks=true]{hyperref}
\usepackage[capitalise]{cleveref}
\makeatletter
\g@addto@macro{\UrlBreaks}{\UrlOrds}
\mathchardef\UrlBreakPenalty=100
\mathchardef\UrlBigBreakPenalty=100
\makeatother

\definecolor{linkColor}{HTML}{4B3363}
\hypersetup{
  colorlinks=true,
  linkcolor=linkColor,
  citecolor=linkColor,
  filecolor=linkColor,
  urlcolor=linkColor
}
\providecommand{\doi}[1]{doi:~\href{https://doi.org/#1}{\nolinkurl{#1}}}

\makeatletter
\newcommand{\setpageteaser}[1]{\long\def\@IEEEaftertitletext{#1}}
\providecommand{\captionof}[2]{\def\@captype{#1}\caption{#2}}
\newenvironment{strip}{%
  \par\vspace{0pt}\noindent\begin{minipage}{\textwidth}\centering
}{%
  \end{minipage}\par\vspace{4pt}
}
\makeatother

\graphicspath{{figs/}}

\newcolumntype{Y}{>{\raggedright\arraybackslash}X}
\newcommand{\papertablestyle}{\footnotesize\renewcommand{\arraystretch}{1.0}}
\newcommand{\parhead}[1]{\par\smallskip\noindent\phantomsection\textbf{#1.}\hspace{0.35em}\ignorespaces}
\newcommand{\ctl}[1]{\textsf{#1}}

\newcommand{\retone}{ReTone\xspace}
\newcommand{\bench}{BodyShift\xspace}
\newcommand{\ppt}{\,\textup{pp}\xspace}
\newcommand{\dd}{\mathrm d}
\newcommand{\qs}{q^{\star}}
\newcommand{\tff}{\tau_{\mathrm{ff}}}
\newcommand{\tc}{\tau_{c}}
\newcommand{\tdes}{\tau_{\mathrm{des}}}
\newcommand{\tmax}{\tau_{\max}}
\newcommand{\tL}{\tau_{L}}
\newcommand{\tauext}{\tau_{\mathrm{ext}}}
\newcommand{\Cbox}{\mathcal C}
\newcommand{\kv}{\kappa_v}
\newcommand{\ev}{\eta_v}
\newcommand{\ke}{k_e}
\newcommand{\ze}{\zeta_e}
\newcommand{\Rs}{R^{\star}}
\newcommand{\Ls}{L_{\mathrm{tot}}}
\newcommand{\gv}{V}
\newcommand{\ximod}{\xi_{\mathrm{mod}}}
\newcommand{\tload}{\tau_{\mathrm{load}}}
\newcommand{\Ts}{T^{\star}}
\newcommand{\kobs}{k_{\mathrm{o}}}
\newcommand{\sat}{\operatorname{sat}}
\newcommand{\clip}{\operatorname{clip}}
\newcommand{\Dfour}{\mathcal{A}}

\theoremstyle{plain}
\newtheorem{observation}{Observation}

\crefname{observation}{Observation}{Observations}
\Crefname{observation}{Observation}{Observations}
\crefname{equation}{Eq.}{Eqs.}
\Crefname{equation}{Equation}{Equations}
\crefname{figure}{Fig.}{Figs.}
\Crefname{figure}{Figure}{Figures}
\crefname{table}{Table}{Tables}
\Crefname{table}{Table}{Tables}
\crefname{section}{Sec.}{Secs.}
\Crefname{section}{Section}{Sections}
\crefname{appendix}{Appendix}{Appendices}
\Crefname{appendix}{Appendix}{Appendices}

\newcommand{\paperauthors}{%
  \IEEEauthorblockN{Junyu Shi\textsuperscript{1}, Yong Sun\textsuperscript{1}, Yuyang Xu\textsuperscript{2}, Zhiyuan Zhang\textsuperscript{1}, and Qiang Nie\textsuperscript{1,\dag}}
  \IEEEauthorblockA{\textsuperscript{1}The Hong Kong University of Science and Technology (Guangzhou)\quad
    \textsuperscript{2}New York University\\[-1pt]
    \texttt{jshi890@connect.hkust-gz.edu.cn}\quad \textsuperscript{\dag}Corresponding author: \texttt{qiangnie@hkust-gz.edu.cn}\vspace{-12pt}}}
\newcommand{\paperauthorsplain}{Junyu Shi, Yong Sun, Yuyang Xu, Zhiyuan Zhang, and Qiang Nie}
\newcommand{\papertitle}{ReTone: Online Joint Impedance Adaptation\\for Any Frozen Humanoid Motion Tracker}
\newcommand{\papertitleplain}{ReTone: Online Joint Impedance Adaptation for Any Frozen Humanoid Motion Tracker}
\newcommand{\projecturl}{\href{https://sorenshi.github.io/retone-project-page/}{\nolinkurl{sorenshi.github.io/retone-project-page/}}}

\hypersetup{
  pdftitle={\papertitleplain},
  pdfauthor={\paperauthorsplain},
  pdfsubject={},
  pdfkeywords={Humanoid Robots; Whole-Body Motion Tracking; Variable Impedance; Actuator Degradation}
}

\begin{document}

\title{\papertitle}
\author{\paperauthors}

\setpageteaser{\begin{strip}
\includegraphics[width=\textwidth]{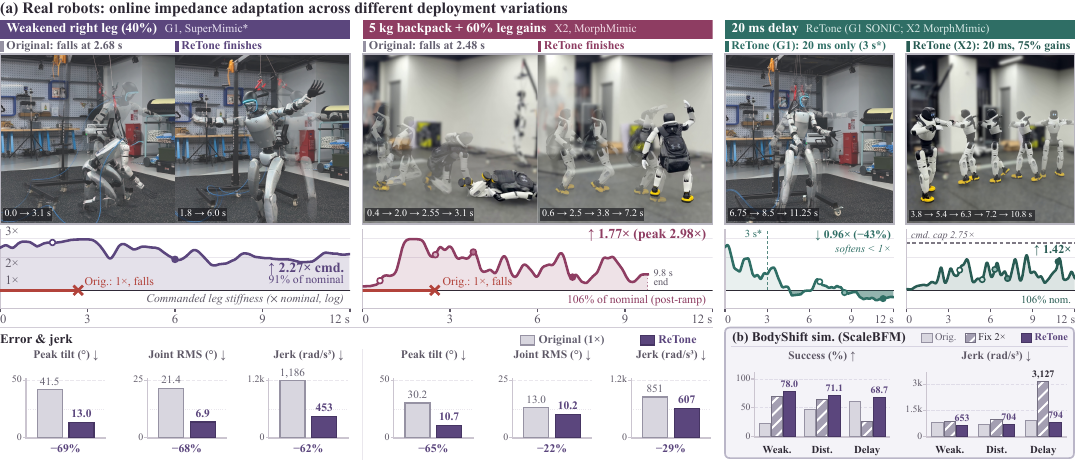}
\captionof{figure}{\retone adapts joint impedance online across different variations while keeping the motion tracker frozen. (a)~Real robots: under 40\% right-leg weakening or a 5\,kg backpack with 60\% leg gains, the robot falls with original gains, whereas \retone stiffens the legs to finish each motion with much lower error and jerk (bottom left). Under 20\,ms delay (right), \retone softens below nominal when delay acts alone (G1), yet still stiffens when delay coincides with 75\% drive gains (X2). Curves show commanded leg stiffness (right leg on G1 squat; percentages denote inferred unsaturated stiffness). (b)~BodyShift simulation (ScaleBFM): fixed $2\times$ gains ($\sqrt{2}\times$ damping) hurt sharply under delay (\emph{Delay}), whereas \retone improves weakened legs (\emph{Weak.}), disturbances (\emph{Dist.}), and delay alike with lower jerk.}
\label{fig:teaser}
\vspace{4pt}
\end{strip}
}
\maketitle

\begin{abstract}
Pretrained humanoid motion trackers are deployed frozen yet can fail when actuators weaken, drive gains are retuned, payloads are added, or command delay grows.
No fixed gain table handles them all: weakened actuators need larger gains, heavy payloads favor stiffer control, and delay limits allowable stiffness.
At 50\,Hz, a held target or torque residual shifts only the torque offset, leaving the inner servo's unsaturated stiffness and damping unchanged.
We present \retone, a plug-in joint-impedance adapter that lets one frozen tracker handle all these different, even opposing, variations without altering its weights, observations, or targets.
\retone separates desired-impedance choice from hardware compensation: a tone layer raises desired gains when a momentum observer detects unexplained effort, and a recurrent network outputs gain and feed-forward commands.
Distilled from a privileged teacher that caps desired stiffness for delay before compensating hardware, the network uses command-referenced telemetry and per-joint memory to sustain compensation even after tracking recovers.
Across five trackers on \bench (15,238 scenarios each), \retone averages 79.6\% success (vs.\ 56.9\% for original and 71.2\% for tuned fixed gains), outperforms 50\,Hz residual adapters, and cuts jerk by 45.3\% versus tuned gains.
Experiments on a Unitree G1 and an AgiBot X2 Ultra show real-robot feasibility across payloads, lowered gains, delay, and actuator weakening.\ Project page: \projecturl.

\end{abstract}

\IEEEpeerreviewmaketitle

\section{Introduction}\label{sec:intro}

A single motion tracker can now reproduce a large repertoire of whole-body skills on a humanoid robot~\citep{peng2018deepmimic,he2024omnih2o,sonic2025,holomotion2026,scalebfm2026,hgpt2026,beyondmimic2025,chen2025gmt,supermimic2026}. Such trackers are deployed with frozen weights, yet the robot keeps changing: payloads are added, actuators weaken, operators retune the drives' proportional-derivative (PD) gains, and command delay varies. Dynamics randomization~\citep{tobin2017,peng2018sim2real} covers only anticipated variations, and retraining a large tracker for every change is costly. A frozen tracker can therefore fail outright: with right-leg actuator strength reduced to 40\% of nominal, a Unitree G1 running SuperMimic* (our reproduction of SuperMimic) with its original gains fell at 2.68\,s during a squat (\cref{fig:teaser}a).

Different deployment variations demand opposing joint impedances: weakened actuators and lowered drive gains require larger gain commands to restore stiffness, heavy loads favor higher stiffness, whereas command delay requires softer joints to stay stable. Retuning fixed gains therefore trades one failure for another. On ScaleBFM~\citep{scalebfm2026}, doubling proportional gains ($\sqrt{2}\times$ damping) raises success from 46.7\% to 64.7\% under disturbances, yet cuts it from 60.7\% to 26.5\% under delay (\cref{fig:teaser}b). Existing adapters for pretrained trackers leave drive gains fixed, instead modifying joint targets~\citep{resmimic,stabres2026}, motion references~\citep{parsuram2026cgmt}, or residual torques~\citep{son2026tam}. When drives hold each command between tracker updates, however, a target or torque offset adds only a constant torque within torque limits, leaving the servo's stiffness and damping unchanged and unable to meet these opposing impedance demands directly.

We present \retone, a plug-in online adapter that commands the drive gains directly, varying each joint's stiffness and damping much as muscle co-contraction regulates limb impedance~\citep{hogan1984,burdet2001}. Placed between the tracker and motor drives, \retone adjusts PD gains and feed-forward torque while leaving the frozen tracker's weights, observations, and joint targets untouched, letting one frozen tracker adapt online across weakened actuators, retuned gains, heavy loads, and command delay.

Our servo-level analysis (\cref{sec:analysis}) identifies three design requirements. \emph{(i)~Command gains.} A weakened actuator or a retuned drive rescales the stiffness and damping that a joint delivers; under the conditions of \cref{obs:mask}, only a gain command can undo this rescaling exactly within the command and torque limits. \emph{(ii)~Choose desired impedance before compensating.} External loads favor higher delivered stiffness, whereas command delay limits it in a delayed feedback loop (\cref{sec:delay}). Both demands act on the stiffness \emph{delivered}: at 40\% strength and nominal drive gains, a joint delivers only 40\% of its commanded stiffness below saturation, so capping the command directly would leave it far too soft. The delay limit must therefore apply to the desired stiffness, before the command is scaled up to compensate. \emph{(iii)~Retain evidence.} Once compensation succeeds, recent motion can look nominal (\cref{obs:evidence}). Sustaining compensation then requires evidence beyond a finite window of motion alone, such as internal memory~\citep{francis1976} or signals that relate the issued commands to the drive's response.

\retone meets all three requirements with two lightweight modules (\cref{sec:method}), fitted offline for each tracker and robot. The \emph{tone layer} estimates unexplained effort using a generalized-momentum observer~\citep{deluca2003,haddadin2017}; it raises the desired gains whenever this effort rises above its recent baseline. In simulation, a privileged teacher caps the desired stiffness for delay and then computes the gain and feed-forward commands that compensate weakened actuators and retuned drives. A \emph{recurrent restoration network} imitates those commands using command-referenced telemetry and per-joint memory, sustaining compensation even after tracking recovers. One adapter thus stiffens joints under heavy loads, weakened actuators, or lowered gains, limits stiffness under delay, and reconciles the two when they coincide.

To evaluate such adaptation, we introduce \bench (\cref{sec:protocol}). Existing benchmarks stress trackers through external interaction~\citep{thorarena}; \bench also varies the robot's hardware. From existing motion datasets, we build 15,238 paired scenarios per tracker spanning hardware variations, external disturbances, and their combinations. Across five frozen trackers, \retone raises mean success from 56.9\% with original gains and 71.2\% with tuned fixed gains to 79.6\%, with 45.3\% lower mean jerk than tuned fixed gains (\cref{sec:results}). It also outperforms our 50\,Hz re-implementations of ResMimic~\citep{resmimic} and TAM~\citep{son2026tam} on every tracker.

Deployed directly from simulation on a Unitree G1 and an AgiBot X2 Ultra, \retone completes motions where original gains fail across actuator weakening, lowered drive gains, heavy payloads, and command delay, while actively softening joints when delay acts alone (\cref{fig:teaser}a; \cref{sec:res_hardware}). In summary, we contribute (i)~a servo-level analysis of what adaptation can compensate and what it requires; (ii)~\retone, a plug-in online adapter that handles opposing deployment variations while the tracker stays frozen; and (iii)~\bench for simulation evaluation across five trackers, alongside real-robot experiments on two humanoids.

\section{Analysis of Servo-Level Adaptation}\label{sec:analysis}
\label{sec:setting}%
Before designing an adapter, we ask what low-rate servo commands can achieve above a fast inner joint loop. Modeling each joint separately (\cref{fig:method}, left), we determine which variations a held command can compensate for (\cref{sec:matching}), which delivered impedance to aim for (\cref{sec:delay}), and what to sense and remember (\cref{sec:evidence}); proofs are in \cref{app:proofs}.

Every $\Delta=20$\,ms (50\,Hz), the frozen tracker sends a target $\qs$, while the adapter supplies a stiffness multiplier $\kappa\in[1/3,3]$, a damping-ratio multiplier $\eta\in[1/2,2]$, and a feed-forward torque $\tff$ ($|\tff|\le\tfrac12\tmax$). The drive holds this packet while its inner PD loop reads fresh $(q,\dot q)$ at 200\,Hz--1\,kHz (1\,kHz on hardware). Given the held packet and error $e=\qs-q$,
\begin{equation}
\begin{aligned}
\tc&=\sat_{l\tmax}\!\big(\kappa k_sK_0 e-\sqrt{\kappa}\,\eta d_sD_0\dot q+\tff\big),\\
\tau&=\rho\,\tc-\tL ,
\end{aligned}
\label{eq:servo}
\end{equation}
where $\tc$ is the reported \emph{drive torque}, $\tau$ is the \emph{delivered torque}, $K_0,D_0>0$ are nominal PD gains, $\tmax$ is the nominal torque limit, and $\sat_a$ clips to $[-a,a]$. The $\sqrt{\kappa}$ factor makes $\eta$ scale the damping ratio independently of $\kappa$. Hidden parameters $\theta=(\rho,k_s,d_s,l,\tL,L_c)$ capture actuator strength $\rho>0$ ($\rho<1$ when weakened), drive-gain scales $k_s,d_s>0$, torque-limit scale $l>0$, parasitic torque $\tL$, and whole-packet command delay $L_c\ge0$, with nominal value $(1,1,1,1,0,0)$. These bounds cover threefold stiffness and twofold damping-ratio shifts at nominal gains and leave at least $\tfrac12\tmax$ for feedback at $l=1$. They also keep derivative scaling $\sqrt{\kappa}\,\eta\le2\sqrt3\approx3.46$ (relative to $d_sD_0$), within hardware safeguards ($\kappa\le3.05$, $\sqrt{\kappa}\,\eta\le3.5$; \cref{app:hw_system}). Results extend to any positive bounds.

\subsection{Which Changes Can Servo Adaptation Compensate?}\label{sec:matching}
\label{sec:masking}%
Let $(\kv,\ev)$ be the desired gain multipliers within the bounds (chosen in \cref{sec:delay}); on the nominal robot with $\tff=0$, they produce the unsaturated torque $\tdes=\kv K_0e-\sqrt{\kv}\,\ev D_0\dot q$. An adapter \emph{masks} $\theta$ from time $t_a\ge0$ if the deployed robot, starting from the same state and tracker history at $t_a$, reproduces the nominal trajectory for all $t\ge t_a$ under identical reference, link dynamics, external forces $\tauext$, noise, and desired gains. The tracker then cannot tell that the hardware changed; time before $t_a$ is left for identification.

With zero command delay ($L_c=0$) and no saturation, \cref{eq:servo} reduces to the affine PD law $\tau=\rho k_s\kappa K_0\,e-\rho d_s\sqrt\kappa\,\eta D_0\,\dot q+\rho\tff-\tL$, with delivered stiffness $\ke=\rho k_s\kappa K_0$ and damping ratio $\ze=\eta d_s\sqrt{\rho/k_s}\,\zeta_0$ at fixed inertia ($\zeta_0$ nominal). Matching all three terms to $\tdes$ identically in $(e,\dot q)$ yields
\begin{equation}
\kappa=\frac{\kv}{\rho k_s},\qquad
\eta=\frac{\ev}{d_s\sqrt{\rho/k_s}},\qquad
\tff=\frac{\tL}{\rho}.
\label{eq:hide}
\end{equation}
In log coordinates, with $u=(\log\kappa,\log\eta)$ and $v=(\log\kv,\log\ev)$, hardware shifts the commanded gains: the delivered log-impedance $(\log(\ke/K_0),\log(\ze/\zeta_0))$ equals $u+\delta(\theta)$, so the gain part of \cref{eq:hide} reads $u=v-\delta(\theta)$, where
\begin{equation}
\delta(\theta)=\big(\log(\rho k_s),\,\log(d_s\sqrt{\rho/k_s})\big).
\label{eq:delta}
\end{equation}
A control period is \emph{regular} at a joint if neither the nominal nor the deployed drive saturates, its samples $(e,\dot q)$ include three non-collinear points (fixing an affine law), and the motion uniquely determines the joint torque (which can fail in rigid double support; \cref{app:contact}).

\begin{observation}[Exact compensation]\label{obs:mask}
Assume zero command delay ($L_c=0$), well-posed dynamics, and constant $\theta$ per period.
\begin{enumerate}[label=(\roman*),leftmargin=1.7em,nosep,topsep=1pt]
\item If \cref{eq:hide} lies within the bounds and both $|\tdes|\le\tmax$ and $|\tdes+\tL|\le\rho l\tmax$ hold at every joint and servo instant along the nominal motion, commanding \cref{eq:hide} masks $\theta$ from the start.
\item Conversely, masking $\theta$ from $t_a$ onward requires \cref{eq:hide} at each joint in every regular period starting at or after $t_a$.
\end{enumerate}
\end{observation}

Prior residual adapters~\citep{resmimic,son2026tam} keep the gains fixed ($u=v$) and add a held target offset $\Delta\qs$ or torque residual. Below saturation, either one only adds a constant torque over the period, leaving the PD slopes $\partial\tau/\partial e$ and $\partial\tau/\partial\dot q$ unchanged. By \cref{obs:mask}(ii), neither can mask a hardware shift with $\delta(\theta)\ne0$ on a regular period.

\parhead{Bounded authority}
When $v-\delta(\theta)\notin\Cbox=[-\log3,\log3]\times[-\log2,\log2]$, clipping $\Pi_{\Cbox}(v-\delta(\theta))$ minimizes $\|u+\delta(\theta)-v\|_2^2$ over $u\in\Cbox$. Let $R=\ke/(\kv K_0)$ be the delivered-to-desired ratio, and let the \emph{headroom} $H=\kappa_{\max}\rho k_s/\kv$ be its value at $\kappa_{\max}=3$. Because $\kappa\in[1/3,3]$ spans a factor of nine, $R$ lies in $[H/9,H]$, and the closest value to $R=1$ is the \emph{bounded stiffness ratio}
\begin{equation}
\Rs(H)=\max\{H/9,\min\{1,H\}\},
\label{eq:curve}
\end{equation}
with damping clipped analogously (\cref{app:mask_proof}).

In summary, within command and torque limits, gains compensate for weakening ($\rho$) and retuned drives ($k_s,d_s$) where held residuals cannot, while $\tff$ cancels constant $\tL$. No command enlarges torque capacity ($|\tau+\tL|\le\rho l\tmax$), and delay ($L_c>0$) cannot generally be masked causally since packets arrive $L_c$ late (\cref{app:obs_delay}).

\subsection{Which Impedance Should the Adapter Aim For?}\label{sec:delay}
Heavy external loads and command delay place competing demands on \emph{delivered} stiffness $\ke$. Consider a scalar joint of inertia $I>0$, delivered stiffness $\ke>0$, damping ratio $\ze>0$, and deviation $x(t)$ from its reference under a constant external torque $\tload$. Suppose the tracker reacts to $x$ by shifting its target by $-cx$, where $c>-1$ keeps static stiffness positive. This feedback arrives after total delay $\Ls=L+L_c$, the nominal loop delay $L>0$ plus command delay $L_c\ge0$, while the servo reads $(q,\dot q)$ without delay:
\begin{equation}
I\ddot x(t)=-\ke x(t)-2\ze\sqrt{\ke I}\,\dot x(t)-c\ke x(t-\Ls)+\tload.
\label{eq:delay_ode}
\end{equation}
At equilibrium ($\ddot x=\dot x=0$), $x_\infty=\tload/[(1+c)\ke]$. The load leaves $\delta(\theta)$ unchanged and is not masked, so keeping $|x_\infty|$ small under heavier loads favors higher $\ke$.

Command delay, by contrast, can cap $\ke$ from above. Stability of \cref{eq:delay_ode} depends on its unforced part ($\tload=0$); after rescaling time by $\sqrt{I/\ke}$, the delay enters only through $T=\Ls\sqrt{\ke/I}$. Let $\Ts(\ze,c)\in(0,\infty]$ be the smallest dimensionless delay at which a characteristic root reaches the imaginary axis~\citep{hale1993} (\cref{app:delay_proof}), with $\Ts=\infty$ if none exists. The loop is asymptotically stable for all delays up to $\Ls$ if and only if $T<\Ts$, i.e., $\ke<I(\Ts/\Ls)^2$. For finite $\Ts$ at fixed $I,\ze,c$, adding $L_c$ scales this bound by $(L/(L+L_c))^2$ relative to $L_c=0$ ($L_c=L$ quarters it). Higher damping (up to $\ze=1/\sqrt{2}$) enlarges the set of gains $c$ for which the loop is stable at every delay. This model motivates our inverse-square delay cap without guaranteeing whole-body stability.

Thus, the adapter should aim for a \emph{delivered} stiffness as high as external loads require without exceeding the delay cap, paired with higher damping under delay. Because both criteria constrain delivered stiffness $\ke=\rho k_s\kappa K_0$ rather than commanded $\kappa K_0$, desired gains $(\kv,\ev)$ must be chosen and capped \emph{before} compensating for hardware shifts (\cref{sec:teacher}; \cref{app:gate}). Applying a delay cap directly to the command $\kappa$ instead scales the delivered limit by $\rho k_s$, leaving weakened joints ($\rho k_s<1$) overly soft while allowing stiffened drives ($\rho k_s>1$) to exceed the stability bound.

\subsection{What Must the Adapter Sense and Remember?}\label{sec:evidence}
Successful compensation erases its own evidence: once motion looks nominal again, motion alone no longer shows that the hardware changed.

\begin{observation}[Evidence erasure]\label{obs:evidence}
Assume zero command delay ($L_c=0$), time-invariant $\theta$, and $\delta(\theta)\ne0$ at joint $j$. Consider a \emph{command-blind} adapter: it reads only the last $W$ seconds of reference, motion, targets, and desired gains (not its own commands or drive torque), and outputs $u=v,\ \tff=0$ whenever this window matches the nominal robot. It cannot mask $\theta$ from $t_a$ onward if a regular period of joint $j$ starts at or after $t_a+W$.
\end{observation}

If masking held for $W$ seconds, the window from $t_a+W$ onward would look nominal, so the adapter would revert to $u=v$, violating \cref{obs:mask}(ii) on any subsequent regular period. To avoid this erasure under such nominal-reset behavior, an adapter can keep memory of past faults~\citep{francis1976}, monitor \emph{command-referenced} signals linking commands to robot response (\cref{app:signals}), or both. We use three such signals: (a)~under retuned gains ($k_s,d_s$), drive torque $\tc$ can depart from the PD torque a nominal drive would produce for $u$; (b)~the mismatch between $\tc$ and the torque required by nominal dynamics can persist after tracking recovers, revealing weakening ($\rho$) and parasitic torque ($\tL$) (\cref{sec:tone}); and (c)~a nominal forward model given $u$ can mispredict the next state when $\delta(\theta)\ne0$. \retone pairs recurrent memory with all three signals (\cref{sec:student}).

\section{ReTone}\label{sec:method}

\begin{figure*}[t!]
\centering
\includegraphics[width=0.93\textwidth]{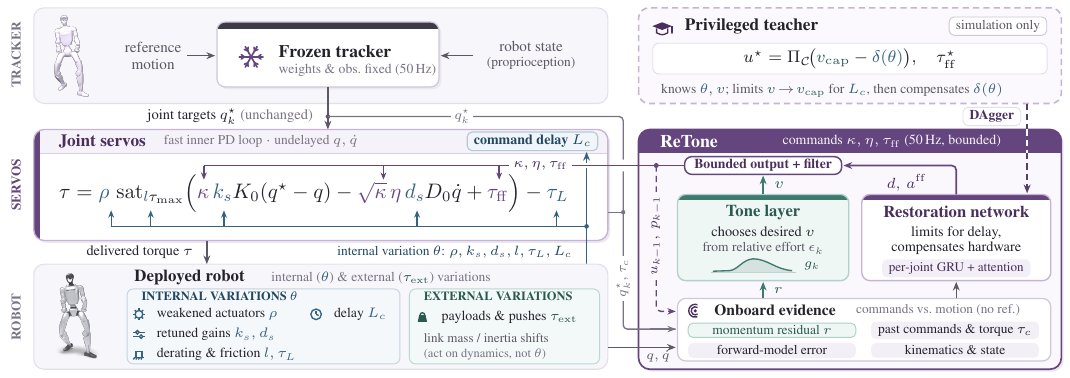}
\caption{Overview of \retone. The frozen tracker's targets reach the servos unchanged; \retone adds stiffness, damping, and feed-forward torque commands. The \emph{tone layer} sets desired log-gains $v$ from rising unexplained effort (\cref{eq:gate}). The \emph{restoration network} reads command-referenced signals without the reference motion and outputs gain ($d$) and feed-forward ($a^{\mathrm{ff}}$) pre-activations mapped through a bounded stage and filter (\cref{eq:student}). In simulation, a privileged teacher uses $\theta$ to cap desired stiffness for delay before compensating hardware; dashed paths carry $u_{k-1}$ and $p_{k-1}=\tau_{\mathrm{ff},k-1}/(\tfrac12\tmax)$.}
\label{fig:method}
\vspace{-4pt}
\end{figure*}

\retone runs alongside the frozen tracker at 50\,Hz (every 20\,ms), between the tracker and the motor drives (\cref{fig:method}). At each control step $k$, the \emph{tone layer} chooses the desired impedance (\cref{sec:delay}), and the \emph{restoration network} converts it into gain and feed-forward commands learned to respect the delay limit and compensate the hardware (\cref{sec:matching,sec:evidence}); the tracker's targets pass through unchanged. A \emph{privileged teacher}, used only in simulation, supplies the commands that the network learns to imitate. Both modules are fitted offline for each tracker and robot. Settings are in \cref{sec:bench_impl} and \cref{app:method}.

\subsection{Tone Layer: Choosing Desired Impedance from Effort}\label{sec:tone}

The tone layer raises the desired gains when the robot's effort rises. It monitors effort rather than tracking error because stiffening a loaded joint reduces the error, so a gate driven by error could close while the load persists (\cref{app:gate}). A generalized-momentum observer~\citep{deluca2003,haddadin2017} estimates the effort that the nominal dynamics and reported drive torques cannot explain,
\begin{equation}
\xi=M\dot\gv+h-S^{\top}\tc .
\label{eq:xi_def}
\end{equation}
Here $\gv$ is the generalized velocity, $M$ and $h$ are the inertia matrix and bias forces of the nominal model, and $S^\top$ maps joint torques to generalized forces. External loads and actuator weakening can contribute to $\xi$ even after tracking recovers.

Foot contact also creates large residuals, so the tone layer detects a \emph{rise} in effort, not its level. The observer returns a filtered estimate $r$ of $\xi$, which we smooth to obtain $\bar r_k$. The \emph{effort} $y_k$ averages the $m$ largest values of $|\bar r_{k,j}|/\tau_{\max,j}$ across joints $j$, and its baseline $\underline y_k$ is a rolling lower quantile of $y$ with a positive floor. After startup, the clipped relative rise $\epsilon_k$ of $(y_k-\underline y_k)/\underline y_k$ drives a logistic gate $g_k$ shared by all joints,
\begin{equation}
g_k=\sigma\!\Big(\frac{\epsilon_k-\epsilon_{\mathrm{on}}}{\epsilon_{\mathrm{w}}}\Big),\quad
v_{k,j}=\Pi_{\beta\Cbox}\big(v^0_j+\alpha_{\mathrm{type}(j)}g_k\big).
\label{eq:gate}
\end{equation}
Here $\sigma$ is the logistic function, with threshold $\epsilon_{\mathrm{on}}$ and width $\epsilon_{\mathrm{w}}$. The boost fades as the baseline catches up with a steady effort. We fit the base log-gains $v^0_j$ per joint and the nonnegative amplitudes $\alpha$ per joint type by an evolution strategy and proximal policy optimization (PPO)~\citep{schulman2017}. Projecting onto $\beta\Cbox$ ($0<\beta<1$) keeps $v$ inside $\Cbox$, keeping \cref{eq:student} finite.

\subsection{Privileged Teacher: Delay-Aware Labels in Simulation}\label{sec:teacher}

On the robot, $\theta_k$ is hidden, so the restoration network (\cref{sec:student}) must infer the right command from onboard signals. In simulation, $\theta_k$ is known: a \emph{privileged teacher} computes that command in closed form from \cref{sec:analysis}, without reinforcement learning, and it serves as the label that the network imitates.

The teacher follows \cref{sec:delay}: under command delay ($L_c>0$), it caps desired stiffness and raises the damping ratio in $v_k=(v_{\kappa,k},v_{\eta,k})$ (keeping $v_{\mathrm{cap},k}=v_k$ at $L_c=0$), then compensates the hardware:
\begin{equation}
\begin{aligned}
v_{\mathrm{cap},k}&=(\min\{v_{\kappa,k},\log\bar\kappa\},\max\{v_{\eta,k},\log\underline\eta\})\;(L_c\!>\!0),\\
u^\star_k&=\Pi_{\Cbox}\big(v_{\mathrm{cap},k}-\delta(\theta_k)\big).
\end{aligned}
\label{eq:teacher}
\end{equation}
The stiffness cap uses \cref{sec:delay}'s inverse-square form, while the damping floor rises heuristically:
\begin{equation}
\bar\kappa(L_c)=\kappa_0\Big(\frac{L_0}{L_0+L_c}\Big)^2,\qquad
\underline\eta(L_c)=\eta_{\mathrm{ref}}^{\,(L_c/L_{\mathrm{ref}})^2}.
\label{eq:cap}
\end{equation}
We evaluate both at $\min\{L_c,L_{\mathrm{ref}}\}$, so the floor peaks at $\eta_{\mathrm{ref}}$. The stiffness scale $\kappa_0$ and the delay scale $L_0$ are calibrated per tracker on training scenarios (\cref{sec:bench_impl}; \cref{tab:delay_knots}). The cap constrains the teacher's pre-compensation desired gains (subject to $\Cbox$ after projection), not the network's output.

The feed-forward label $\tau^\star_{\mathrm{ff},k}$ cancels the simulated parasitic torque $\hat\tau_{L,k}$ by adding $\hat\tau_{L,k}/\rho$ at the drive (with an extra term when the gain bounds clip the compensating gains; \cref{eq:teacher_ff}).

\subsection{Restoration Network: Learning Persistent Compensation}\label{sec:student}

\parhead{Inputs}
The network reads the joint motion, the tracker's targets, static joint descriptors, and the estimated base state, but not the reference motion (\cref{tab:input_features}). Three groups of command-referenced features implement signals (a)--(c) of \cref{sec:evidence} and help distinguish a compensated robot from a nominal one: the drive torque compared with previous commands, the momentum residual regressed on the drive torque, and the one-step error of a forward model fitted on nominal transitions.

\parhead{Memory and output}
A gated recurrent unit (GRU) with weights shared across joints keeps one state per joint, the memory motivated by \cref{obs:evidence}. A self-attention layer links these states and a global token. For each joint, the network outputs a gain pre-activation correction $d_{k,j}$ and a feed-forward pre-activation $a^{\mathrm{ff}}_{k,j}$. With $B=\operatorname{diag}(\log3,\log2)$,
\begin{equation}
a^g_{k,j}=\operatorname{arctanh}(B^{-1}v_{k,j})+d_{k,j},\quad
\bar u_{k,j}=B\tanh a^g_{k,j}.
\label{eq:student}
\end{equation}
Thus a zero correction returns the tone layer's gains ($\bar u=v$ before filtering), and any correction keeps $\bar u$ inside $\Cbox$. We low-pass filter $\bar u$ and rate-limit both the log-gains and the bounded torque $\tfrac12\tmax\tanh a^{\mathrm{ff}}$.

\parhead{Training}\label{sec:training}
With the tone layer and forward model frozen, we train the network (the \emph{student}) by dataset aggregation (DAgger)~\citep{ross2011}, repeating three steps. \emph{(i)~Roll out.} The teacher controls the simulated episodes at first; over the iterations, the student takes over. \emph{(ii)~Label.} At every visited state, including those reached under the student's own commands, the teacher computes its full command. \emph{(iii)~Fit.} The student fits these labels (clipped inside $(-1,1)$ before $\operatorname{arctanh}$; \cref{app:distill}) by weighted squared pre-activation error (\cref{eq:student}).

To see why this teaches persistence, consider an otherwise nominal joint at 50\% strength ($\rho=0.5$) with $\kv=\ev=1$. Once the student commands $\kappa=2$ and $\eta=\sqrt2$, tracking may recover, and the motion then looks nominal. The teacher still sees $\rho=0.5$ and labels these states with the same correction. Fitting them teaches the student to sustain compensation from its memory and command-referenced inputs when the motion no longer shows the fault (\cref{obs:evidence}).

\section{The \texorpdfstring{\bench}{BodyShift} Benchmark}\label{sec:protocol}

\begin{table*}[t!]
\centering\papertablestyle\renewcommand{\arraystretch}{0.85}\setlength{\tabcolsep}{3.1pt}
\caption{\retone raises success rates and cuts joint jerk on all five frozen trackers in \bench. Columns compare original gains (\ctl{O}), tuned fixed gains (\ctl{F}), and \retone (\ctl{R}) over 15,238 scenarios per tracker. Top rows give success rates (\%) by block and by class of hardware variation; bottom rows report overall metrics. Parentheses give scenario counts, and bold marks the best result.}
\label{tab:main}
\begin{tabular*}{\textwidth}{@{\extracolsep{\fill}}l rrr rrr rrr rrr rrr@{}}
\toprule
 & \multicolumn{3}{c}{SONIC} & \multicolumn{3}{c}{ScaleBFM} & \multicolumn{3}{c}{HoloMotion} & \multicolumn{3}{c}{HGPT} & \multicolumn{3}{c}{SuperMimic*}\\
\cmidrule(lr){2-4}\cmidrule(lr){5-7}\cmidrule(lr){8-10}\cmidrule(lr){11-13}\cmidrule(lr){14-16}
Block or class & \ctl{O} & \ctl{F} & \ctl{R} & \ctl{O} & \ctl{F} & \ctl{R} & \ctl{O} & \ctl{F} & \ctl{R} & \ctl{O} & \ctl{F} & \ctl{R} & \ctl{O} & \ctl{F} & \ctl{R}\\
\midrule
Hardware variations (9,808) & 63.1 & 69.3 & \textbf{78.4} & 30.4 & 69.2 & \textbf{80.3} & 72.6 & 81.5 & \textbf{89.9} & 70.8 & 82.0 & \textbf{90.0} & 49.3 & 71.9 & \textbf{80.4}\\
\quad Strength or gain scaling, from $t=0$ (3,944) & 65.2 & 71.8 & \textbf{81.8} & 34.8 & 70.9 & \textbf{83.0} & 73.7 & 81.4 & \textbf{90.6} & 74.2 & 84.0 & \textbf{91.5} & 54.5 & 73.1 & \textbf{82.7}\\
\quad Strength faults or drift, mid-motion (2,016) & 53.9 & 62.5 & \textbf{68.5} & 22.1 & 68.0 & \textbf{75.4} & 63.5 & 76.7 & \textbf{83.0} & 63.6 & 77.1 & \textbf{84.2} & 39.6 & 66.9 & \textbf{71.9}\\
\quad Robot instances (1,800) & 58.4 & 66.9 & \textbf{76.2} & 22.1 & 68.1 & \textbf{76.8} & 67.6 & 83.7 & \textbf{87.8} & 62.8 & 80.7 & \textbf{88.3} & 40.6 & 74.7 & \textbf{76.5}\\
\quad Two-factor combinations (480) & 45.8 & 58.5 & \textbf{74.2} & 2.8 & 58.4 & \textbf{79.4} & 56.4 & 73.8 & \textbf{91.8} & 53.0 & 69.3 & \textbf{89.8} & 18.3 & 61.7 & \textbf{76.4}\\
\quad Friction and link mass (900) & 87.9 & 92.9 & \textbf{96.6} & 35.2 & 88.3 & \textbf{90.7} & 93.9 & \textbf{99.7} & 99.5 & 81.2 & 97.7 & \textbf{98.7} & 58.9 & \textbf{98.1} & 95.4\\
\quad Command delay (428) & 63.8 & 43.5 & \textbf{69.5} & 60.7 & 26.5 & \textbf{68.7} & 85.7 & 56.5 & \textbf{99.1} & 90.7 & 66.9 & \textbf{91.6} & 83.9 & 26.6 & \textbf{89.1}\\
\quad Torque-limit derating (240) & 81.4 & \textbf{81.7} & 80.4 & 74.3 & 86.8 & \textbf{88.1} & \textbf{97.2} & 96.9 & 95.0 & 93.8 & 93.9 & \textbf{94.2} & 77.5 & 77.6 & \textbf{78.9}\\
\midrule
Disturbance (4,150) & 67.6 & 69.1 & \textbf{73.0} & 46.7 & 64.7 & \textbf{71.1} & 75.1 & 77.8 & \textbf{83.9} & 72.9 & 76.6 & \textbf{81.7} & 65.1 & 69.8 & \textbf{78.1}\\
Combined (1,280) & 27.9 & 35.0 & \textbf{44.8} & 10.9 & 31.1 & \textbf{46.8} & 41.2 & 52.3 & \textbf{58.9} & 37.7 & 57.8 & \textbf{64.9} & 16.5 & 36.1 & \textbf{56.6}\\
\midrule
All scenarios: success (\%) $\uparrow$ & 61.4 & 66.4 & \textbf{74.1} & 33.2 & 64.8 & \textbf{75.0} & 70.6 & 78.0 & \textbf{85.6} & 68.6 & 78.5 & \textbf{85.6} & 50.8 & 68.3 & \textbf{77.7}\\
All scenarios: error (mm) $\downarrow$ & 28.4 & 26.4 & \textbf{23.1} & 37.9 & 28.0 & \textbf{25.5} & 28.2 & 25.7 & \textbf{20.8} & 22.5 & 19.6 & \textbf{17.9} & 35.8 & 28.3 & \textbf{22.3}\\
All scenarios: jerk (rad/s$^3$) $\downarrow$ & 734 & 1050 & \textbf{642} & 710 & 1003 & \textbf{656} & 764 & 1262 & \textbf{699} & 467 & 595 & \textbf{404} & 1104 & 2274 & \textbf{981}\\
\bottomrule
\end{tabular*}
\end{table*}

\bench evaluates adapters for frozen trackers under hardware variations, external disturbances, and their combinations (\cref{tab:main}; \cref{app:benchmark_protocol}), extending interaction benchmarks~\citep{thorarena} with hardware shifts across paired motions, perturbations, and seeds.

\parhead{Scenarios and splits}\label{sec:bench_scenarios}\label{sec:bench_split}\label{sec:bench_subset}
A \emph{scenario} fixes a 12\,s window from 354 motions~\citep{scalebfm2026,mahmood2019amass,harvey2020lafan1}, a perturbation, and three shared seeds; an \emph{episode} is one run. Each tracker faces 15,238 test scenarios (\cref{tab:main}: 9,808 hardware; 4,150 disturbances, including 2,950 gravity loads and 800 impacts/pushes; 1,280 combinations) plus 645 unperturbed windows. Adapters train on 11,779 and calibrate on 595 disjoint-motion scenarios, with out-of-distribution test severities (\cref{tab:training_ranges}). Ablations (\cref{sec:res_learning}) use the 2,200-scenario subset $\Dfour$ (700 weakened legs, 500 leg faults, 600 lowered gains, 400 delay; \cref{tab:main}'s 428 add 28 motions).

\parhead{Trackers and sensing}\label{sec:bench_trackers}\label{sec:bench_sensing}
Five frozen 50\,Hz trackers run on a 29-joint Unitree G1 in MuJoCo~\citep{todorov2012}: SONIC~\citep{sonic2025}, ScaleBFM~\citep{scalebfm2026}, HoloMotion~\citep{holomotion2026}, HGPT~\citep{hgpt2026}, and SuperMimic* (our trained SuperMimic~\citep{supermimic2026}). Tracker and adapter share proprioception, plus drive-torque telemetry under noise D1.

\parhead{Controllers}\label{sec:bench_comparators}
We compare \emph{original gains} (\ctl{O}), \emph{tuned fixed gains} (\ctl{F}, best test-set $(\kappa,\sqrt\kappa)$ scale over $\kappa\in\{1,1.5,2,2.5\}$), the \emph{tone layer alone} (\ctl{T}, $u=v$), full \retone (\ctl{R}), and two privileged oracles using true $\theta$ (teacher \cref{eq:teacher}; unbounded reference \cref{eq:hide}). Five baselines complete the suite (\cref{app:baselines}): \emph{RLS} (recursive least squares estimating $\rho$ for \cref{eq:hide}), \emph{PPO} (RL on \retone's inputs), a matched \emph{target-offset adapter} (same teacher, inputs, and budget at tone-layer gains), and 50\,Hz re-implementations of \emph{ResMimic}~\citep{resmimic} (targets) and \emph{TAM}~\citep{son2026tam} (residual torque) on \ctl{O}.

\parhead{Metrics}\label{sec:bench_metrics}
An episode \emph{succeeds} if it completes without triggering termination (e.g., pelvis/torso height $>0.25$\,m or tilt $>1.0$\,rad). \emph{Keypoint error} is per-axis mean absolute position error over 14 bodies in the heading frame, and \emph{jerk} is mean absolute third finite joint-angle difference, both averaged before termination; success gaps use percentage points (pp) (\cref{app:stats}).

\parhead{Implementation}\label{sec:bench_impl}
\retone uses one architecture and hyperparameter set across trackers (\cref{app:method}). The tone layer monitors effort via a 0.1\,s momentum observer against an 8\,s rolling baseline. Delay caps (\cref{eq:cap}) calibrate $(\kappa_0,L_0)$ per tracker at 0 and 40\,ms with $\eta_{\mathrm{ref}}=1.4$. The 63,491-parameter restoration network reads 41 per-joint features (16 command-referenced) and 15 global features via a 64-unit per-joint GRU and cross-joint attention, trained over 7,680 DAgger episodes.

\section{Simulation Results}\label{sec:results}

\begin{figure*}[t!]
\centering
\includegraphics[width=0.89\textwidth]{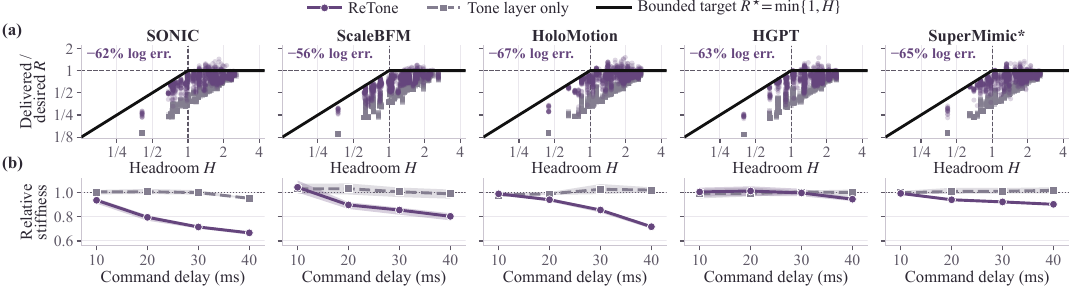}
\caption{Gain commands move delivered stiffness toward $\Rs$, and \retone's leg stiffness drops from 10 to 40\,ms delay on every tracker. (a)~Weakened/low-gain joints ($\rho k_s<0.97$): delivered-to-desired ratio $R$ vs.\ headroom $H$ and $\Rs=\min\{1,H\}$ (\cref{eq:curve}); percentages show drop in mean log-distance to $\Rs$ from \ctl{T} to \retone. (b)~Delivered leg stiffness under delay relative to unperturbed windows (geometric mean, quartiles).}
\label{fig:collapse}
\end{figure*}

\begin{figure*}[t!]
\centering
\includegraphics[width=0.89\textwidth]{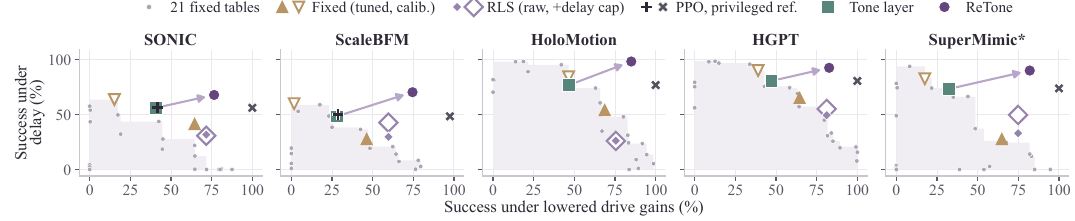}
\caption{No tested uniform fixed table matches \retone on both lowered gains and delay. Success under delay (400 scenarios) vs.\ lowered gains (600) for 21 uniform tables and other controllers (1 seed/scenario; \emph{calib.}: best on calibration; \emph{+delay cap}: true-delay cap; PPO on SONIC/ScaleBFM). Shading: fixed-table-dominated region; arrow: \ctl{T} to \retone.}
\label{fig:tradeoff_main}
\end{figure*}

We evaluate overall performance (\cref{sec:res_main}), test the predictions of the servo analysis (\cref{sec:res_restore}), and ablate \retone's components and interface (\cref{sec:res_learning}).

\subsection{Overall Benchmark Performance}\label{sec:res_main}

\retone outperformed the original and the tuned fixed gains on every tracker, with lower joint jerk than either (\cref{tab:main}). Over 15,238 scenarios per tracker, its mean success rate was 79.6\%, against 56.9\% for \ctl{O}, 71.2\% for \ctl{F}, and 67.3\% for the tone layer alone (\ctl{T}; \cref{tab:supp_tone_attribution}). It led \ctl{F} by 7.1--10.2\ppt on individual trackers and the most successful of the four candidate tables by 6.2--9.4\ppt (\cref{app:fixed_tables}). \ctl{F} raised the five-tracker mean jerk from 756 to 1,237\,rad/s$^3$, whereas \retone lowered it to 676\,rad/s$^3$, 45.3\% below \ctl{F} and below \ctl{O} on every tracker. Among \ctl{O}, \ctl{F}, and \ctl{R}, \retone had the highest success rate in every block on every tracker and in 31 of the 35 tracker--class pairings. Its margin over \ctl{F} reached 14.7--21.0\ppt on two-factor and 6.6--20.5\ppt on combined scenarios.

On hardware variations, \retone reached 83.8\%, within 2.7\ppt of the privileged teacher (86.5\%), with the restoration network adding 13.5--20.0\ppt to \ctl{T}. Where the teacher label is $u^\star=v$, changes over \ctl{T} were small ($+0.4$ to $+1.6\ppt$ on disturbances; $-1.2$ to $+1.0\ppt$ under torque derating). On 645 unperturbed windows per tracker, \retone matched or beat \ctl{O} in success, with error within $-2.6$ to $+0.6$\,mm.

\subsection{Validating the Servo-Level Analysis}\label{sec:res_restore}

We test four predictions of \cref{sec:analysis}; agreement under these non-ideal conditions supports, without proving, the analysis.

\parhead{Delivered stiffness (\cref{obs:mask})}
We compare the episode-level delivered-to-desired stiffness ratio $R$ on weakened or low-gain joints against $\Rs(H)$ of \cref{eq:curve} (taking the tone layer's unperturbed stiffness as desired; \cref{fig:collapse}a; \cref{app:deliv_stiffness}): \ctl{T} stayed near $\rho k_s$, whereas adding the restoration network cut the geometric mean fold distance $\max\{R/\Rs,\Rs/R\}$ from 1.80--1.84 to 1.22--1.30 (a 56--67\% drop in log-distance).

\parhead{Command delay (\cref{sec:delay})}
While \ctl{T} kept delivered leg stiffness at 0.95--1.03 of unperturbed, \retone lowered it at 40\,ms vs.\ 10\,ms on every tracker, down to 0.67--0.94 at 40\,ms (\cref{fig:collapse}b). Across all 428 delay scenarios, \retone led \ctl{O} by 0.9--13.4\ppt and \ctl{F} by 24.7--62.5\ppt; none of the 21 uniform fixed tables (\cref{fig:tradeoff_main}) matched \retone on both lowered gains and delay for any tracker.

\parhead{External loads (\cref{sec:delay})}
With nominal hardware across seven load families (2,950 scenarios per tracker, 2--6\,s loads), \ctl{T} alone gained 5.5--27.7\ppt over \ctl{O} and 3.3--7.2\ppt over \ctl{F}, and the restoration network added only 0.6--2.5\ppt; when a backpack coincided with weakened legs, the network added 7.2--34.5\ppt (\cref{app:load_results}).

\begin{figure}[t!]
\centering
\includegraphics[width=0.91\columnwidth]{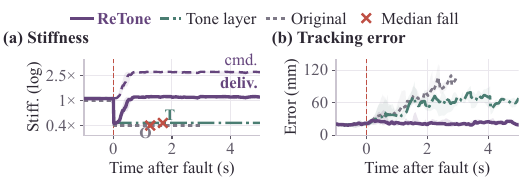}
\caption{SONIC after a mid-motion leg fault to 40\% (16 runs/controller): (a)~commanded (Cmd.) and delivered (deliv.) knee stiffness; (b)~tracking error (active-run medians/quartiles; crosses: median falls).}
\label{fig:fault}
\vspace{-3pt}
\end{figure}

\parhead{Persistence after a fault (\cref{obs:evidence})}
After a mid-motion fault to 40\% leg strength on SONIC (\cref{fig:fault}), all 16 runs per controller fell with \ctl{O} and \ctl{T} (median fall times 1.26 and 1.69\,s). With \retone, commanded knee stiffness rose within 1\,s to restore delivered stiffness, median error of active runs returned to pre-fault levels, yet stiffness stayed raised and 9 of 16 runs completed all 12\,s. Across 256 faults per tracker, 53--75\% lasted at least 2\,s post-onset with commanded stiffness rising $\ge20\%$ ($1.2\times$) on affected joints; among episodes lasting $\ge2$\,s post-onset, log-stiffness rose 0.2--0.4 more on affected than unaffected joints.

\subsection{Ablations and Comparison with Residual Adapters}\label{sec:res_learning}

\begin{figure}[t!]
\centering
\includegraphics[width=0.91\columnwidth]{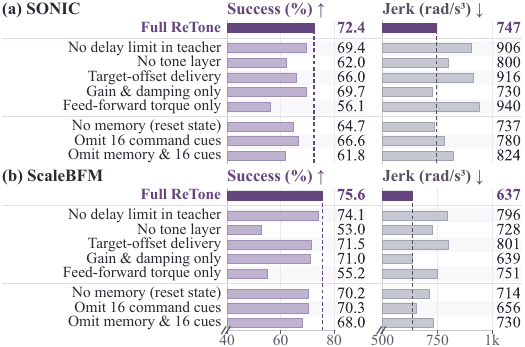}
\caption{Every ablated variant trails full \retone (dashed) in success on $\Dfour$ (2,200 scenarios; \cref{sec:bench_subset}; 3-model means for SONIC and ScaleBFM). Axes start at 40\% and 500\,rad/s$^3$.}
\label{fig:matched}
\vspace{-3pt}
\end{figure}

Ablations and matched-interface tests use $\Dfour$ (2,200 hardware-variation scenarios; \cref{sec:bench_subset}) for SONIC and ScaleBFM (in that order; three-model means for learned variants; \cref{fig:matched}; \cref{app:comp_ablations}). Full \retone reached 72.4\% and 75.6\%, vs.\ 53.2\% and 48.4\% for \ctl{T}.

\parhead{Modules and delay cap}
With the tone layer retained, gain and damping outputs alone gave 69.7\% and 71.0\% success, vs.\ 56.1\% and 55.2\% for feed-forward torque alone. Removing the tone layer ($v=0$) cost 10.4 and 22.7\ppt; omitting the teacher's delay cap (\cref{eq:cap}) cost 3.0 and 1.5\ppt and raised jerk by 21.4\% and 25.0\%. On the same interface, RLS reached 56.9\% and 53.6\%, PPO 52.6\% and 49.2\%, and the privileged teacher 79.4\% and 81.7\%.

\parhead{Memory and command cues (\cref{obs:evidence})}
Resetting recurrent state each step cost 7.7 and 5.4\ppt, omitting the 16 command-referenced cues cost 5.8 and 5.3\ppt, and removing both (keeping estimated foot forces) cost 10.7 and 7.6\ppt with 10.4\% and 14.7\% more jerk.

\begin{table}[t!]
\centering\papertablestyle\renewcommand{\arraystretch}{0.84}\setlength{\tabcolsep}{2.4pt}
\caption{\retone (\ctl{R}) beats original gains (\ctl{O}) and our 50\,Hz ResMimic (Res.) and TAM re-implementations over 15,238 scenarios/tracker (bold: best; \cref{app:external}).}
\label{tab:external_main}
\begin{tabular*}{\columnwidth}{@{\extracolsep{\fill}}l rrrr rrrr@{}}
\toprule
 & \multicolumn{4}{c}{Success rate (\%) $\uparrow$} & \multicolumn{4}{c}{Jerk (rad/s$^3$) $\downarrow$}\\
\cmidrule(lr){2-5}\cmidrule(lr){6-9}
Tracker & \ctl{O} & Res. & TAM & \ctl{R} & \ctl{O} & Res. & TAM & \ctl{R}\\
\midrule
SONIC & 61.4 & 62.3 & 68.1 & \textbf{74.1} & 734 & 745 & 846 & \textbf{642}\\
ScaleBFM & 33.2 & 33.6 & 55.6 & \textbf{75.0} & 710 & 743 & 842 & \textbf{656}\\
HoloMotion & 70.6 & 72.1 & 80.6 & \textbf{85.6} & 764 & 837 & 850 & \textbf{699}\\
HGPT & 68.6 & 69.4 & 78.0 & \textbf{85.6} & 467 & 481 & 497 & \textbf{404}\\
SuperMimic* & 50.8 & 52.8 & 66.4 & \textbf{77.7} & 1104 & 1194 & 1303 & \textbf{981}\\
\midrule
Mean & 56.9 & 58.0 & 69.7 & \textbf{79.6} & 756 & 800 & 868 & \textbf{676}\\
\bottomrule
\end{tabular*}
\vspace{-4pt}
\end{table}

\parhead{Delivery interface (\cref{obs:mask})}
The matched target-offset adapter (keeping tone-layer gains within each period) reached 66.0\% and 71.5\%, 6.4 and 4.1\ppt below \retone with 22.7\% and 25.8\% more jerk. Over all 15,238 scenarios on original gains, ResMimic and TAM trailed \retone in both success and jerk on every tracker (\cref{tab:external_main}): TAM stayed 9.9\ppt below \retone on average and fell 1.6--9.4\ppt below \ctl{O} under delay, as a held offset leaves PD slopes unchanged.

\section{Real-Robot Experiments}\label{sec:res_hardware}

\begin{figure*}[t!]
\centering
\includegraphics[width=\textwidth]{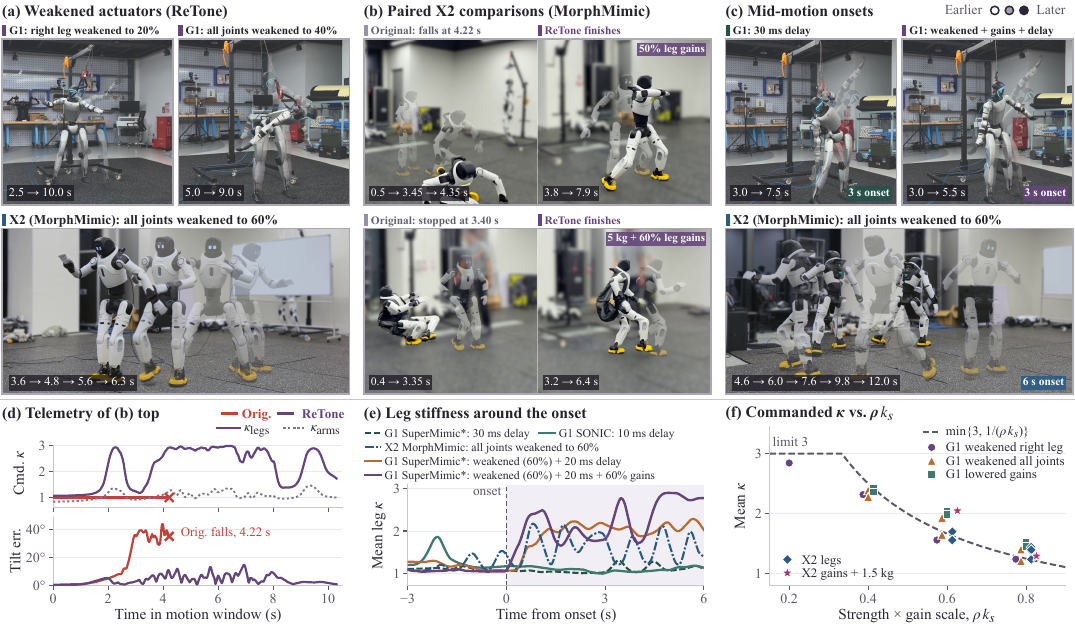}
\caption{\retone adapts joint impedance online on Unitree G1 and AgiBot X2 Ultra across trials distinct from \cref{fig:teaser}. (a)~Weakened actuators (all \retone): G1 arm swings with right leg at 20\%, G1 deep bow at 40\% whole-body strength, and X2 walk at 60\%. (b)~Paired X2 runs: high-step dance at 50\% leg gains (top; Original falls at 4.22\,s) and high-kick dance with a 5\,kg backpack plus 60\% leg gains (bottom; Original stopped at 3.40\,s), both finished by \retone. (c)~Mid-motion onsets (\retone): 30\,ms delay and combined 60\% strength, 60\% gains, and 20\,ms delay from 3\,s on G1, plus 60\% strength from 6\,s on X2. (d)~Commanded $\kappa$ (legs vs.\ arms) and pelvis tilt error for the 50\% leg-gain pair in~(b). (e)~Commanded leg stiffness across five mid-motion onset runs. (f)~Mean commanded $\kappa$ vs.\ $\rho k_s$ across severity sweeps (offset horizontally) against $\min\{3,1/(\rho k_s)\}$.}
\label{fig:hardware}
\vspace{-4pt}
\end{figure*}

We deployed simulation-trained \retone directly on a 29-joint Unitree G1 (SuperMimic* or SONIC) and a 31-joint AgiBot X2 Ultra (MorphMimic~\citep{yang2026morphmimic}), where it adapts the 29 body joints (\cref{fig:hardware}; \cref{app:hardware}).

\parhead{Setup}
Lowered drive gains, command delay, and 1.5--5.0\,kg payloads were physical conditions; actuator weakening and mid-motion faults were imposed in software on healthy motors by scaling sent PD/feed-forward commands by $\rho$ and reported torque by $1/\rho$, reproducing \cref{eq:servo} below saturation while keeping full torque capacity. All hardware results are selected individual runs, not reliability estimates. We report geometric means of commanded ($\kappa$) and inferred unsaturated ($\rho k_s\kappa$) stiffness relative to $K_0$, pelvis tilt as base-frame gravity angle error, and paired metrics over the shared window ($0\le t<T_{\mathrm{Original}}$). Nominal X2 sway 29-joint RMS was $5.75^\circ$ with \retone vs.\ $5.76^\circ$ without.

\parhead{Actuator weakening and lowered drive gains}
On a G1 squat at 40\% right-leg strength (\cref{fig:teaser}a), original gains fell at 2.68\,s, whereas \retone stiffened both legs ($\kappa_R=2.27$, $\kappa_L=2.02$; $0.91\times$ nominal inferred on the weakened leg) to finish while cutting shared-window peak tilt from $41.55^\circ$ to $12.95^\circ$, joint RMS from $21.36^\circ$ to $6.87^\circ$, and jerk by 62\%. On an X2 high-step dance at 50\% leg gains (\cref{fig:hardware}b,d), original gains fell at 4.22\,s, whereas \retone finished with $\kappa=2.17$ ($1.08\times$ nominal inferred) on the legs while keeping unaffected arms near nominal ($\kappa_{\mathrm{arms}}=1.09$), cutting peak tilt from $43.88^\circ$ to $11.19^\circ$ and jerk by 72\%. Across severity sweeps (\cref{fig:hardware}a,f), commands tracked $\min\{3,1/(\rho k_s)\}$ (clipped \cref{eq:hide} at $\kv=1$): in G1 arm swings, $\kappa$ rose from 1.24 to 2.84 as right-leg strength fell from 80\% to 20\% and from 1.52 to 2.42 as gains fell from $k_s=0.8$ to $0.4$ ($-7.3\%$ to $+22.9\%$ of target; $0.93$--$1.23\times$ nominal down to $\rho k_s=0.4$ and $0.57\times$ vs.\ $0.60\times$ bound at $0.2$); unloaded X2 sweeps at $k_s=0.8,0.6$ reached $0.99\times$ and $0.94\times$ nominal.

\parhead{Payloads}
With a 5\,kg backpack (11\% of X2's 44.8\,kg model mass) and 60\% leg gains on two paired dances (\cref{fig:teaser}a; \cref{fig:hardware}b; \cref{tab:hw_dec25}), original gains fell at 2.48\,s (Wednesday) and were stopped at 3.40\,s (high-kick), whereas \retone finished both, cutting peak tilt from $30.17^\circ$/$34.26^\circ$ to $10.70^\circ$/$8.34^\circ$, joint RMS from $13.03^\circ$/$17.21^\circ$ to $10.21^\circ$/$10.03^\circ$, and jerk by 29\%/39\% ($1.06\times$/$0.86\times$ nominal inferred stiffness). Unpaired X2 runs carried 1.5--3.5\,kg (up to 8\% mass) within $0.6^\circ$ of unloaded dance RMS, including two dances at 3.5\,kg plus 20\,ms delay and a 0.32\,m deep squat with 1.5\,kg at $k_s=0.6$.

\parhead{Command delay and combined variations}
For 3\,s delay onsets (post-onset means from 4\,s to end), 20\,ms delay alone on G1 SONIC lowered commanded leg stiffness from 1.67 (above 1 from SONIC's base table; \cref{app:tone_gate}) to 0.96, below the 0.99 cap (\cref{fig:teaser}a); 10\,ms gave 1.07 (cap 1.20; \cref{fig:hardware}e), while SuperMimic* stayed within 0.04 of its 10--30\,ms caps (\cref{fig:hardware}c,e). Conversely, adding a fault to 60\% strength at 3\,s on G1 SuperMimic* raised leg stiffness from 1.19 to 2.04 (and from 1.07 to 2.29 when gains also dropped to $k_s=0.6$). On a paired X2 walk at all-joint $k_s=0.75$ and 20\,ms delay (\cref{fig:teaser}a), original gains fell at 4.18\,s, whereas \retone finished with $\kappa=1.42$ ($1.06\times$ nominal inferred, below its 2.75 command cap), cutting peak tilt from $45.52^\circ$ to $9.80^\circ$, joint RMS from $13.42^\circ$ to $6.65^\circ$, and jerk by 48\%. A harder unpaired X2 run ($k_s=0.65$, 25\,ms) aborted at 3.26\,s (motor error).

\parhead{Mid-motion response}
Across three mid-motion fault trials on G1 and X2 (\cref{fig:hardware}c,e), leg stiffness reached 90\% of its rise in 0.6--0.7\,s and stayed elevated, e.g., $1.15\to1.61$ ($0.96\times$ nominal inferred) after a fault to 60\% strength at 6\,s on X2.

\section{Limitations and Conclusion}\label{sec:conclusion}

\parhead{Limitations}
Each adapter is trained separately for one frozen tracker and robot morphology, cannot enlarge a joint's torque limit, and requires gain-commandable drives with torque telemetry (extended related work is in \cref{app:related}).

\parhead{Conclusion}
\retone adapts joint impedance online for a frozen humanoid tracker by separating desired-impedance choice from hardware compensation, handling opposing variations without altering weights, observations, or targets. Across five trackers on \bench, \retone raised mean success from 56.9\% (original) and 71.2\% (tuned fixed) to 79.6\% with lower jerk than either, and completed paired G1 and X2 demonstrations where original gains failed.

\clearpage
{\emergencystretch=3em\hbadness=10000
\bibliographystyle{plainnat}
\bibliography{references}
}

\clearpage
\setcounter{section}{0}
\setcounter{figure}{0}
\setcounter{table}{0}
\setcounter{equation}{0}
\setcounter{observation}{0}
\renewcommand{\thesection}{S\arabic{section}}
\renewcommand{\thetable}{S\arabic{table}}
\renewcommand{\thefigure}{S\arabic{figure}}
\renewcommand{\theequation}{S\arabic{equation}}
\renewcommand{\theobservation}{S\arabic{observation}}
\renewcommand{\theHsection}{S\arabic{section}}
\renewcommand{\theHtable}{S\arabic{table}}
\renewcommand{\theHfigure}{S\arabic{figure}}
\renewcommand{\theHequation}{S\arabic{equation}}
\renewcommand{\theHobservation}{S\arabic{observation}}
\makeatletter
\setlength{\@fptop}{0pt}
\setlength{\@dblfptop}{0pt}
\setlength{\@fpsep}{10pt}
\setlength{\@dblfpsep}{10pt}
\makeatother
\raggedbottom

\pdfbookmark[0]{Supplementary Material}{supplementary}

\twocolumn[%
  \begin{center}
    {\Huge \papertitle\par}
    \vspace{0.85em}
    {\large Supplementary Material\par}
    \vspace{1.05em}
    {\large \paperauthorsplain\par}
    \vspace{1.6em}
  \end{center}%
]

\noindent\emph{Cross-references.} The prefix S identifies supplementary material. Unprefixed references such as \cref{eq:servo}, \cref{obs:mask}, and \cref{tab:main} point to the main paper. We report success in percent (\%) and differences in percentage points (pp).

\smallskip\noindent\textbf{Contents.}
\Cref{app:proofs} derives the servo results and defines the notation.
\Cref{app:method} gives implementation and training details.
\Cref{app:benchmark_protocol} defines \bench and the controlled subset $\Dfour$.
\Cref{app:results} reports additional simulation results, and \cref{app:visualizations} shows paired simulation sequences.
\Cref{app:hardware} covers the hardware protocol, case analyses, the four paired X2 Ultra trials (\cref{tab:hw_dec25}), and recorded sequences.
\Cref{app:related} discusses related work.

\section{Derivations for the Analysis}\label{app:proofs}

We first establish when a deployed robot with hardware variations reproduces the motion of the nominal robot. We then derive the competing stiffness requirements of heavy external loads and command delay, and examine which measurements still reveal a hardware variation after recovery. \Cref{tab:supp_roadmap} links these arguments to the main text. \Cref{tab:notation} lists the symbols.

\begin{table}[t!]
\centering\papertablestyle\setlength{\tabcolsep}{3pt}
\caption{Overview of the derivations for \cref{sec:analysis}.}
\label{tab:supp_roadmap}
\begin{tabularx}{\columnwidth}{@{}l l Y@{}}
\toprule
Main text & Section & Question addressed \\
\midrule
\cref{sec:setting} & \cref{app:setting} & How do timing, command limits, and hardware enter the loop? \\
\cref{sec:matching} & \cref{app:mask_proof} & When is compensation exact or unique? What do the bounds allow? \\
\cref{sec:delay} & \cref{app:delay_proof} & How does delay limit delivered stiffness in the scalar model? \\
\cref{sec:delay,sec:tone} & \cref{app:gate} & Why limit desired stiffness first and sense effort under heavy external loads? \\
\cref{obs:evidence} & \cref{app:evidence_proof} & Why can a finite window of motion lose evidence of a variation? \\
\cref{sec:evidence} & \cref{app:signals} & Which command-referenced signals can retain evidence? \\
\cref{obs:mask}(ii) & \cref{app:contact} & When does motion determine torque under contact? \\
\bottomrule
\end{tabularx}
\end{table}

\subsection{Setting}\label{app:setting}

\begin{figure*}[t!]
\centering
\begingroup
\definecolor{cPlum}{HTML}{65457D}%
\definecolor{cPlumDark}{HTML}{4A2F5E}%
\definecolor{cPlumTint}{HTML}{F6F2FA}%
\definecolor{cPlumEdge}{HTML}{C5B4D4}%
\definecolor{cTeal}{HTML}{3F7A6F}%
\definecolor{cTealDark}{HTML}{2B5950}%
\definecolor{cTealTint}{HTML}{EFF7F5}%
\definecolor{cTealEdge}{HTML}{B0D0C9}%
\definecolor{cBlue}{HTML}{356280}%
\definecolor{cBlueDark}{HTML}{234760}%
\definecolor{cBlueTint}{HTML}{EFF5F9}%
\definecolor{cBlueEdge}{HTML}{B5CAD9}%
\definecolor{cInk}{HTML}{26222B}%
\definecolor{cMuted}{HTML}{5E5866}%
\definecolor{cSub}{HTML}{7A7385}%
\definecolor{cTier}{HTML}{F7F6FA}%
\definecolor{cTierEdge}{HTML}{E3DFEA}%
\definecolor{cCardEdge}{HTML}{CEC8D8}%
\definecolor{cShadow}{HTML}{ECE8F2}%
\definecolor{cTrackerBar}{HTML}{3F3A47}%
\begin{tikzpicture}[x=1cm, y=1cm, font=\small, text=cInk,
  >={Stealth[length=4.4pt, width=3.5pt]},
  flow/.style={draw=cMuted, line width=0.74pt, rounded corners=2.4pt},
  cmd/.style={draw=cPlum, line width=0.80pt, rounded corners=2.4pt},
  chg/.style={draw=cBlue, line width=0.74pt, rounded corners=2.4pt},
  rowlabel/.style={rotate=90, font=\fontsize{6.8}{7.2}\selectfont\bfseries, text=cSub, inner sep=0pt},
  pill/.style={rounded corners=2.6pt, inner xsep=4.2pt, inner ysep=1.8pt, font=\footnotesize},
  bluepill/.style={draw=cBlueEdge, fill=cBlueTint, text=cBlueDark, line width=0.6pt, rounded corners=2.8pt, inner xsep=4.5pt, inner ysep=2.0pt, font=\footnotesize\bfseries},
  tealpill/.style={draw=cTealEdge, fill=cTealTint, text=cTealDark, line width=0.55pt, rounded corners=2.8pt, inner xsep=4.5pt, inner ysep=1.8pt, font=\footnotesize},
  note/.style={font=\fontsize{7.4}{8.4}\selectfont, text=cMuted, inner sep=1pt},
  lab/.style={font=\fontsize{7.6}{8.4}\selectfont, text=cInk, inner sep=1.6pt}]
\fill[cTier, rounded corners=5pt] (0.56, 3.96) rectangle (16.58, 5.50);
\draw[cTierEdge, line width=0.55pt, rounded corners=5pt] (0.56, 3.96) rectangle (16.58, 5.50);

\fill[cShadow, rounded corners=5pt] (0.60, 1.14) rectangle (16.62, 3.30);
\fill[white, rounded corners=5pt] (0.56, 1.18) rectangle (16.58, 3.34);
\begin{scope}
  \clip[rounded corners=5pt] (0.56, 1.18) rectangle (16.58, 3.34);
  \fill[cPlumTint] (0.56, 2.98) rectangle (16.58, 3.34);
  \draw[cPlumEdge!65!white, line width=0.45pt] (0.56, 2.98) -- (16.58, 2.98);
  \fill[cPlum] (0.56, 1.18) rectangle (0.66, 3.34);
\end{scope}
\draw[cPlumEdge, line width=0.68pt, rounded corners=5pt] (0.56, 1.18) rectangle (16.58, 3.34);

\fill[cTier, rounded corners=5pt] (0.56, -0.22) rectangle (16.58, 0.74);
\draw[cTierEdge, line width=0.55pt, rounded corners=5pt] (0.56, -0.22) rectangle (16.58, 0.74);

\node[rowlabel] at (0.22, 4.73) {TRACKER};
\node[rowlabel, text=cPlum] at (0.22, 2.26) {SERVO};
\node[rowlabel] at (0.22, 0.26) {BODY};

\node[note, align=center] (ref) at (1.58, 4.62) {reference\\motion};

\fill[cShadow, rounded corners=4pt] (2.94, 4.14) rectangle (6.52, 5.06);
\fill[white, rounded corners=4pt] (2.90, 4.18) rectangle (6.48, 5.10);
\begin{scope}
  \clip[rounded corners=4pt] (2.90, 4.18) rectangle (6.48, 5.10);
  \fill[cTrackerBar] (2.90, 4.98) rectangle (6.48, 5.10);
\end{scope}
\draw[cCardEdge, line width=0.6pt, rounded corners=4pt] (2.90, 4.18) rectangle (6.48, 5.10);
\begin{scope}[shift={(3.40, 4.60)}, scale=0.175, cPlum, line width=0.8pt, line cap=round]
  \foreach \a in {0,60,120,180,240,300}{
    \draw (\a:0) -- (\a:1.05);
    \draw (\a:0.62) -- ($(\a:0.62)+(\a+38:0.32)$);
    \draw (\a:0.62) -- ($(\a:0.62)+(\a-38:0.32)$);
  }
  \fill[cPlum] (0,0) circle (0.14);
\end{scope}
\node[anchor=west, font=\fontsize{8.6}{9.5}\selectfont\bfseries, text=cInk] at (3.72, 4.70) {Frozen tracker};
\node[anchor=west, font=\fontsize{6.6}{7.4}\selectfont, text=cSub] at (3.72, 4.40) {fixed weights and input format};

\fill[cShadow, rounded corners=4pt] (8.14, 4.14) rectangle (11.94, 5.06);
\fill[white, rounded corners=4pt] (8.10, 4.18) rectangle (11.90, 5.10);
\begin{scope}
  \clip[rounded corners=4pt] (8.10, 4.18) rectangle (11.90, 5.10);
  \fill[cPlum] (8.10, 4.77) rectangle (11.90, 5.10);
\end{scope}
\draw[cPlum, line width=0.75pt, rounded corners=4pt] (8.10, 4.18) rectangle (11.90, 5.10);
\node[font=\fontsize{8.6}{9.5}\selectfont\bfseries, text=white] at (10.00, 4.93) {Adapter};
\node[font=\fontsize{6.8}{7.6}\selectfont, text=cMuted] at (10.00, 4.47) {no reference motion or $\theta$};

\fill[white, rounded corners=3.5pt] (12.68, 4.24) rectangle (16.28, 5.04);
\draw[cCardEdge, line width=0.5pt, rounded corners=3.5pt] (12.68, 4.24) rectangle (16.28, 5.04);
\node[anchor=west, font=\fontsize{7.4}{8.2}\selectfont\bfseries, text=cInk] at (12.88, 4.79) {50\,Hz control rate};
\node[anchor=west, font=\fontsize{7.2}{8.0}\selectfont, text=cMuted] at (12.88, 4.46) {one packet every $\Delta=20$\,ms};

\draw[flow,->] (2.28, 4.62) -- (2.87, 4.62);
\draw[flow,->] (6.48, 4.62) -- (8.07, 4.62) node[lab, midway, above] {$\qs_k$};

\draw[flow] (4.69, 4.18) -- (4.69, 3.55) -- (7.10, 3.55);
\node[lab, anchor=south] at (5.90, 3.56) {target $\qs_k$};
\draw[cmd] (9.45, 4.18) -- (9.45, 3.55) -- (7.10, 3.55);
\node[lab, anchor=south, text=cPlumDark] at (8.32, 3.56) {$\kappa_k,\,\eta_k,\,\tau_{\mathrm{ff},k}$};
\fill[cMuted] (7.10, 3.55) circle (1.25pt);

\node[anchor=west, font=\fontsize{8.5}{9.3}\selectfont\bfseries, text=cPlumDark] at (0.88, 3.16) {Joint drive};
\node[anchor=west, font=\fontsize{6.65}{7.4}\selectfont, text=cSub] at (2.56, 3.16) {fast inner PD loop at every servo instant};

\draw[white, line width=2.4pt] (7.10, 3.34) -- (7.10, 2.98);
\draw[flow,->] (7.10, 3.55) -- (7.10, 2.91);
\node[bluepill] (dly) at (7.10, 2.71) {delay $L_c$};
\node[note, anchor=east] at (6.16, 2.71) {packet, held for $\Delta$};

\fill[cShadow!80!white, rounded corners=4pt] (3.44, 1.28) rectangle (10.78, 2.18);
\fill[white, rounded corners=4pt] (3.40, 1.32) rectangle (10.74, 2.22);
\begin{scope}
  \clip[rounded corners=4pt] (3.40, 1.32) rectangle (10.74, 2.22);
  \fill[cTier] (3.40, 1.96) rectangle (10.74, 2.22);
  \draw[cTierEdge, line width=0.45pt] (3.40, 1.96) -- (10.74, 1.96);
\end{scope}
\draw[cCardEdge, line width=0.6pt, rounded corners=4pt] (3.40, 1.32) rectangle (10.74, 2.22);
\node[font=\fontsize{7.4}{8.0}\selectfont\bfseries, text=cInk] at (7.07, 2.09) {PD law and torque limit};
\node[font=\fontsize{8.2}{9.2}\selectfont, text=cInk] at (7.07, 1.63)
  {$\tc=\sat_{{\color{cBlue}l}\tmax}\!\big({\color{cPlum}\kappa}\,{\color{cBlue}k_s}K_0\,e-{\color{cPlum}\sqrt{\kappa}\,\eta}\,{\color{cBlue}d_s}D_0\,\dot q+{\color{cPlum}\tff}\big)$};
\draw[flow,->] (dly.south) -- (7.10, 2.24);

\node[bluepill, minimum width=1.02cm] (rho) at (12.30, 1.77) {$\times\,\rho$};
\node[draw=cCardEdge, line width=0.8pt, circle, fill=white, inner sep=1.6pt, font=\footnotesize\bfseries, text=cInk] (sum) at (13.75, 1.77) {$+$};
\draw[flow,->] (10.74, 1.77) -- (rho.west) node[lab, pos=0.28, above] {$\tc$};
\draw[flow,->] (rho.east) -- (sum.west);
\draw[chg,->] (13.75, 2.56) node[lab, above, text=cBlueDark] {$\tL$} -- (sum.north) node[lab, pos=0.62, right, text=cBlueDark] {$-$};

\fill[cMuted] (11.30, 1.77) circle (1.25pt);
\draw[flow] (11.30, 1.77) -- (11.30, 2.98);
\draw[white, line width=2.4pt] (11.30, 2.98) -- (11.30, 3.34);
\draw[flow,->] (11.30, 2.94) -- (11.30, 4.16);
\node[lab, anchor=west] at (11.40, 3.62) {drive torque $\tc$ {\color{cMuted}(telemetry)}};

\draw[flow,->] (sum.east) -- (14.80, 1.77) -- (14.80, 0.76);
\node[lab, anchor=west] at (14.89, 0.96) {delivered torque $\tau$};

\node[anchor=west, font=\fontsize{8.5}{9.3}\selectfont\bfseries, text=cInk] at (0.88, 0.26) {Robot};
\node[note, anchor=west] at (2.06, 0.26) {dynamics of \cref{eq:eom}};
\node[tealpill, anchor=west] at (5.68, 0.26) {external forces $\tauext$};
\node[pill, fill=white, draw=cCardEdge, line width=0.45pt, text=cMuted, anchor=east] at (16.32, 0.26) {sensors: $q$, $\dot q$, base IMU (attitude, gyro, accel.)};

\draw[flow,->] (5.20, 0.74) -- (5.20, 1.30);
\node[lab, anchor=west] at (5.30, 0.96) {$q,\ \dot q$ {\color{cMuted}at every servo instant, undelayed}};

\draw[flow] (16.58, 0.26) -- (17.28, 0.26) -- (17.28, 5.32) -- (4.69, 5.32);
\draw[flow,->] (4.69, 5.32) -- (4.69, 5.12);
\draw[flow,->] (10.00, 5.32) -- (10.00, 5.12);
\node[lab, rotate=90, anchor=south, text=cMuted] at (17.78, 2.79) {proprioception, sampled every $\Delta$};
\end{tikzpicture}%
\endgroup
\caption{Control of the deployed robot under internal and external variations. Every $\Delta=20$\,ms the frozen tracker issues a joint target $\qs_k$ and the adapter issues stiffness and damping-ratio multipliers $\kappa_k,\eta_k$ and a feed-forward torque $\tau_{\mathrm{ff},k}$ (purple). The joint drive holds this packet and evaluates the PD law (with error $e=\qs_k-q$ when $L_c=0$) on undelayed joint measurements at its own, much higher rate. The hardware parameters $\theta$ (blue) are a command delay $L_c$, installed-gain scales $k_s,d_s$, a torque-limit scale $l$, an actuator strength $\rho$, and a parasitic torque $\tL$ at the joint. External forces $\tauext$ (teal) act on the robot dynamics. The adapter reads proprioception, the tracker's targets, and drive-torque telemetry, but neither the reference motion nor $\theta$.}
\label{fig:architecture}
\end{figure*}
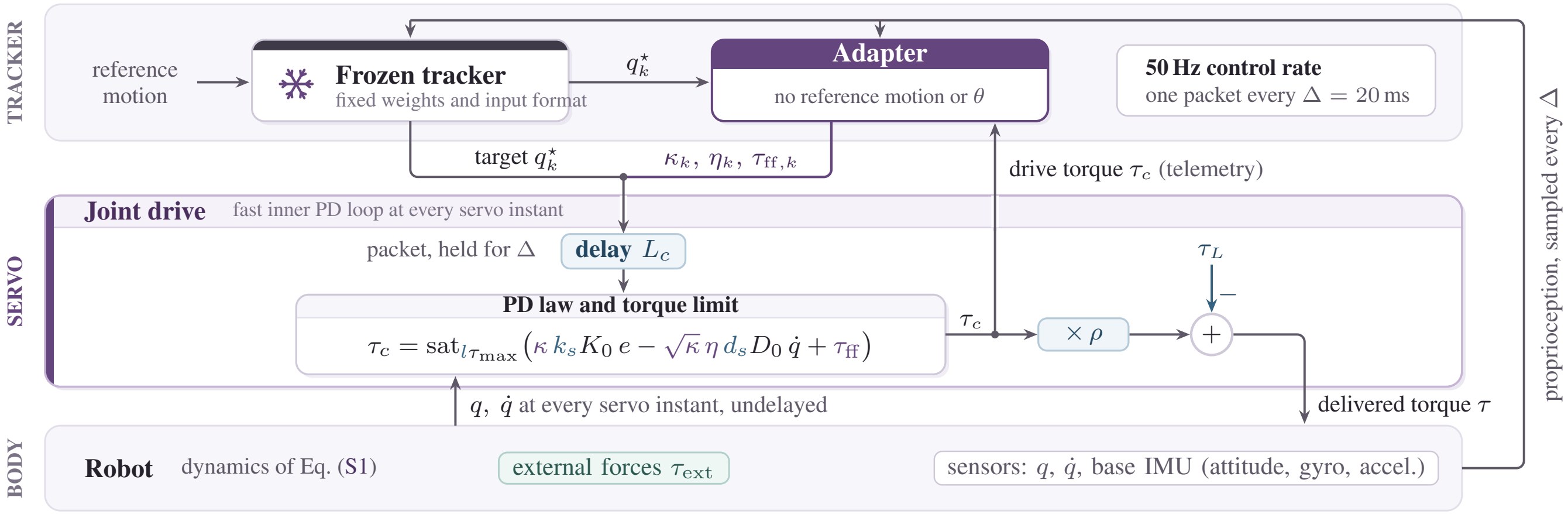

\parhead{Two rates}
At the 50\,Hz control rate ($t_k=k\Delta$, $\Delta=20$\,ms), the frozen tracker outputs a joint target $\qs_k$, and the adapter chooses for every joint a stiffness multiplier $\kappa_k$, a damping-ratio multiplier $\eta_k$, and a feed-forward torque $\tau_{\mathrm{ff},k}$ (\cref{fig:architecture}). Each drive holds this packet until the next one arrives and evaluates the servo law of \cref{eq:servo} at a much higher rate (every 1 or 5\,ms in our simulations, and at 1\,kHz on our hardware platforms; \cref{app:hw_system}) on fresh measurements of $q$ and $\dot q$. A control period thus contains multiple servo instants (4 or 20 in simulation) that share one command. The servo law is written for one joint, where $e(t)$ is the position error with respect to the currently held target ($e(t)=\qs_k-q(t)$ on $[t_k,t_{k+1})$ when $L_c=0$).

\parhead{Independent stiffness and damping-ratio commands}
For a common effective inertia $I>0$, the nominal damping ratio is $\zeta_0=D_0/(2\sqrt{K_0 I})$. The commanded stiffness is $\kappa K_0$. On the nominal robot, scaling the derivative gain by $\sqrt\kappa\,\eta$ gives a damping ratio $\sqrt{\kappa}\,\eta D_0/(2\sqrt{\kappa K_0 I})=\eta\zeta_0$, independent of $\kappa$.

\parhead{Choice of bounds}
The reciprocal intervals $\kappa\in[1/3,3]$, $\eta\in[1/2,2]$ give a symmetric box $\Cbox=[-\log3,\log3]\times[-\log2,\log2]$ for $u=(\log\kappa,\log\eta)$. Below saturation, $\kappa=1/(\rho k_s)$ restores nominal stiffness for $1/3\le\rho k_s\le3$. The multiplier on velocity noise in the derivative term is at most $2\sqrt3\approx3.46$ relative to the installed gain $d_sD_0$. At $l=1$, $|\tff|\le\tfrac12\tmax$ leaves at least $\tmax/2$ in either direction for feedback. Derating can reduce this margin to zero. These design bounds lie within the independent hardware safeguards ($\kappa\le3.05$, $\sqrt{\kappa}\,\eta\le3.5$, $|\tff|\le\tfrac12\tmax$; \cref{app:hw_system}), and the bounded-compensation analysis below extends directly to arbitrary positive bounds (\cref{app:mask_proof}). They do not guarantee stability or prevent saturation.

\begin{table}[t]
\centering\papertablestyle\setlength{\tabcolsep}{3.5pt}
\caption{Hardware parameters $\theta$ of one joint (\cref{eq:servo}).}
\label{tab:changes}
\begin{tabularx}{\columnwidth}{@{}l Y c@{}}
\toprule
Symbol & Meaning and typical origin & Nominal\\
\midrule
$\rho>0$ & Actuator strength: gain from drive torque to delivered torque. A loss of motor torque constant gives $\rho<1$. & 1\\
$k_s,d_s>0$ & Scales of the stiffness and damping gains installed in the drive relative to $K_0,D_0$ (a retuned or miscalibrated PD table). & 1\\
$l>0$ & Scale of the torque limit (derating). & 1\\
$\tL$ & Parasitic torque that opposes the drive at the joint, such as added joint friction. & 0\\
$L_c\ge0$ & Command delay: the time a packet takes from the controller to the drive. & 0\\
\bottomrule
\end{tabularx}
\end{table}

\parhead{Hardware parameters}
\Cref{tab:changes} lists the parameters $\theta=(\rho,k_s,d_s,l,\tL,L_c)$ of one joint. The nominal robot has $\theta_0=(1,1,1,1,0,0)$ at every joint. With a command delay $L_c>0$, the packet issued at $t_k$ reaches the drive at $t_k+L_c$, while the drive still measures $q$ and $\dot q$ without delay. The analysis treats $\tL$ as constant over each control period, which is exact for a constant offset and for Coulomb friction while the joint velocity keeps its sign. The simulated friction depends on the velocity, and the teacher's feed-forward label of \cref{eq:teacher_ff} evaluates it at the start of the period. Payloads, pushes, and changes of link mass act through link dynamics or external forces in
\begin{equation}
M_a\dot\gv+h_a=S^{\top}\tau+J_c^{\top}\lambda+\tauext ,
\label{eq:eom}
\end{equation}
where $\gv$ stacks the base and joint velocities, $M_a$ and $h_a$ are the inertia matrix and the bias forces of the actual robot, $\tau$ stacks the delivered joint torques of \cref{eq:servo}, $S=[\,0\;\;\mathrm{Id}_n\,]$ selects the $n$ joints, $J_c$ and $\lambda$ are the contact Jacobian and the contact forces, and $\tauext$ is the generalized force of external loads and pushes.

\parhead{Desired torque and masking}
Desired log-gains $v=(\log\kv,\log\ev)\in\Cbox$ specify the response to reproduce. The nominal loop uses $u=v$ and $\tff=0$, so its unsaturated torque is $\tdes$ as defined in \cref{sec:masking}. The deployed loop uses the adapter's command. An adapter \emph{masks} $\theta$ from time $t_a$ onward if the deployed robot reproduces the motion of a nominal loop initialized at $t_a$ with the same state and tracker history. Both loops share the reference, link dynamics, external forces, sensor noise, and desired gains. We assume a unique closed-loop evolution for the specified inputs and contact model.

The tracker uses the reference and measured motion. It cannot observe $\theta$, the adapter's commands, or drive torque, so equal motion and equal tracker histories imply equal targets. The tone layer can read drive torque. To compare like with like, the nominal loop therefore receives the sequence $v_k$ produced on the deployed robot.

\subsection{Exact Compensation (\texorpdfstring{\cref{obs:mask}}{Observation 1})}\label{app:mask_proof}

\parhead{Delivered impedance on the deployed robot}
At zero command delay ($L_c=0$) and below saturation, \cref{eq:servo} gives
\[
\tau=\rho k_s\kappa K_0 e-\rho d_s\sqrt\kappa\,\eta D_0\dot q+\rho\tff-\tL .
\]
At the same inertia $I$ in both loops, this law has \emph{delivered stiffness} $\ke=\rho k_s\kappa K_0$ and \emph{delivered damping ratio} $\ze=\eta\,d_s\sqrt{\rho/k_s}\;\zeta_0$. With $\delta(\theta)$ of \cref{eq:delta}, $\log(\ke/K_0)=u_\kappa+\delta_\kappa(\theta)$ and $\log(\ze/\zeta_0)=u_\eta+\delta_\eta(\theta)$. The command $u$ yields on the deployed robot the impedance that $u+\delta(\theta)$ yields on the nominal robot. The compensating command of \cref{eq:hide} is $u=v-\delta(\theta)$ with $\tff=\tL/\rho$.

\parhead{The compensating command delivers the desired torque}
With \cref{eq:hide}, $\kappa k_s=\kv/\rho$ and $\sqrt{\kappa}\,\eta\,d_s=\sqrt{\kv}\,\ev/\rho$, so the argument of the saturation in \cref{eq:servo} is $(\tdes+\tL)/\rho$. Since $\rho\,\sat_{a}(z/\rho)=\sat_{\rho a}(z)$, the delivered torque is
\begin{equation}
\tau(t)=\sat_{\rho l\tmax}\!\big(\tdes(t)+\tL\big)-\tL
\label{eq:range}
\end{equation}
at every servo instant, whatever the target and the motion. By \cref{eq:range}, $\tau=\tdes$ whenever $|\tdes+\tL|\le\rho\,l\,\tmax$. If $|\tdes|\le\tmax$ and $|\tdes+\tL|\le\rho\,l\,\tmax$ hold at every joint along the motion of the nominal loop and the command is within its bounds, the nominal motion satisfies the deployed loop's equations at every servo instant. Since the closed-loop evolution is uniquely determined by the initial state, inputs, and contact model, the deployed robot, starting from the same state, moves as the nominal one does. The tracker then issues the same targets in both loops, and the argument repeats period by period. This is \cref{obs:mask}(i). It is an identity between joint torques, so it holds for the full dynamics of \cref{eq:eom}, with floating base and contact.

\parhead{Uniqueness on regular periods}
Suppose that a held command $(\kappa',\eta',\tff')$ makes an unsaturated joint deliver $\tdes$ at every servo instant of a control period. The desired gains $(\kv,\ev)$ are likewise constant over the period, because $v_k$ is updated once per period. By \cref{eq:servo} and the definition of $\tdes$ (\cref{sec:masking}), at each of these instants
\begin{multline*}
0=\big[\rho k_s\kappa'-\kv\big]K_0\,e(t)\\
-\big[\rho\,d_s\sqrt{\kappa'}\,\eta'-\sqrt{\kv}\,\ev\big]D_0\,\dot q(t)+\big[\rho\,\tff'-\tL\big].
\end{multline*}
A function $a_1e+a_2\dot q+a_3$ that vanishes at three points $(e,\dot q)$ that do not lie on one line has $a_1=a_2=a_3=0$. If the joint visits such points, the three brackets vanish, and the command is that of \cref{eq:hide}. On a period in which the drive saturates on neither robot, an adapter that masks $\theta$ must deliver $\tdes$ wherever the motion determines the joint torque, which gives \cref{obs:mask}(ii). With known external forces and only rigid foot contacts, motion determines all joint torques in flight and single support. It also determines free-arm torques in double support. In rigid double support, six combinations of leg torques are generically not determined by it (\cref{app:contact}).

\parhead{Torque range}
By \cref{eq:servo}, every command gives $|\tau+\tL|=\rho\,|\tc|\le\rho\,l\,\tmax$. No command enlarges the torque range of a joint. A derated torque limit alone ($l<1$) has $\delta(\theta)=0$ and calls for no gain correction.

\parhead{Held target offsets and torques}
A target offset $\Delta\qs$ that is held over the period replaces $e$ by $e+\Delta\qs$ and so adds the constant $\kappa k_sK_0\,\Delta\qs$ inside the saturation, exactly as a feed-forward torque does. An adapter that keeps the gains at $u=v$ and acts through held offsets or torques therefore changes only the constant term of the unsaturated law of \cref{sec:matching} while preserving its two slopes. By \cref{obs:mask}(ii) it cannot mask a variation with $\delta(\theta)\ne0$ on a regular period. Even if it makes the torque correct at the update instant, $\tau(t_k)=\tdes(t_k)$, for the rest of the period \cref{eq:servo} gives
\begin{multline}
\tau(t)-\tdes(t)=(\rho k_s-1)\,\kv K_0\,\big[e(t)-e(t_k)\big]\\
-(\rho\,d_s-1)\sqrt{\kv}\,\ev D_0\,\big[\dot q(t)-\dot q(t_k)\big].
\label{eq:intersample}
\end{multline}
Between two updates, the joint responds to any deviation with the uncompensated stiffness and damping (for example, with only $40\%$ of the desired stiffness when $\rho=0.4$ and $k_s=1$).

\parhead{Bounded gain command}
When $v-\delta(\theta)$ lies outside the box $\Cbox$, the adapter can issue its projection $\Pi_{\Cbox}(v-\delta(\theta))$, which clips each coordinate to its interval. This minimizes $\|u+\delta(\theta)-v\|_2$ over $\Cbox$ because the squared error separates into two independent scalar problems. This projection minimizes error in the log-impedance coefficients alone, rather than closed-loop torque or tracking error. Let $R=\ke/(\kv K_0)=\rho k_s\kappa/\kv$ be the ratio of delivered to desired stiffness, and let the headroom $H=3\rho k_s/\kv$ be its value at the upper bound $\kappa=3$. The compensating multiplier $\kappa=\kv/(\rho k_s)=3/H$ lies in $[1/3,3]$ exactly when $1\le H\le9$, and then $R=1$. For $H<1$ the command stops at $\kappa=3$, and the joint delivers the fraction $R=H$ of the desired stiffness. For $H>9$ it stops at $\kappa=1/3$, and the joint stays $R=H/9$ times as stiff as desired. This is \cref{eq:curve}. For general positive bounds $\kappa\in[\kappa_{\min},\kappa_{\max}]$, replacing $3$ by $\kappa_{\max}$ and $9$ by $\kappa_{\max}/\kappa_{\min}$ yields the same clipped curve $\Rs(H)=\max\{(\kappa_{\min}/\kappa_{\max})H,\min\{1,H\}\}$ with $H=\kappa_{\max}\rho k_s/\kv$. Damping-ratio clipping on $\eta\in[1/2,2]$ follows the analogous rule with $H_\eta=2d_s\sqrt{\rho/k_s}/\ev$ and $\Rs_\eta(H_\eta)=\max\{H_\eta/4,\min\{1,H_\eta\}\}$. For joints with $\rho k_s\le1$, $H\le3/\kv\le9$ because $\kv\ge1/3$, and \cref{eq:curve} reduces to $\Rs=\min\{1,H\}$. At $\rho=0.4$ and $k_s=1$, for example, a desired $\kv=1$ gives $H=1.2$ and is restored exactly with $\kappa=2.5$, whereas $\kv=1.5$ gives $H=0.8$ and $80\%$ of the desired stiffness.

\subsection{Command Delay (\texorpdfstring{\cref{sec:delay}}{Sec. II-B})}\label{app:delay_proof}\label{app:obs_delay}

\parhead{Causal limits on masking a delay}
In the nominal loop the joint torque responds to the target $\qs_k$ from time $t_k$ onward. With a command delay $L_c>0$, the packets that act on the deployed robot during $[t_k,t_k+L_c)$ were issued before $t_k$, before the tracker computed $\qs_k$. Consider two admissible continuations that share the same history up to the latest packet-transmission instant before $t_k$ and the same local state $(q,\dot q)$ at $t_k$, but whose subsequent tracker targets differ and demand different unsaturated joint torques on a joint whose torque is determined by the motion (\cref{app:contact}). A single causal packet transmitted before $t_k$ cannot reproduce both nominal responses. Moreover, when the delay is not a multiple of the control period, one held packet would have to serve two consecutive targets. A delay is therefore accommodated rather than compensated, by choosing an impedance that the delayed loop tolerates.

\parhead{Scalar model}
In the scalar delay loop of \cref{eq:delay_ode}, linear stability depends on its homogeneous (unforced) part ($\tload=0$), where a joint of inertia $I>0$ with delivered stiffness $\ke>0$ and delivered damping ratio $\ze>0$ (\cref{app:mask_proof}) tracks a reference under a tracker with feedback gain $c>-1$, nominal loop delay $L>0$, and total loop delay $\Ls=L+L_c$. The first two terms on the right-hand side of \cref{eq:delay_ode} are the servo's own undelayed feedback, and the third is the tracker's delayed correction. Substituting $x(t)=\exp\!\big(s\,t\sqrt{\ke/I}\big)$ into the unforced equation gives the characteristic equation
\begin{equation}
s^{2}+2\ze s+1+c\,\mathrm e^{-sT}=0,\qquad T=\Ls\sqrt{\ke/I},
\label{eq:char}
\end{equation}
in which the stiffness and the delay appear only through the \emph{dimensionless delay} $T$. At fixed $I,\ze,c$, quadrupling the stiffness has the same effect on stability as doubling the delay.

\parhead{Critical delay}
For $T=0$ the loop is stable, because $\ze>0$ and $1+c>0$. As $T$ grows, it can lose stability only when a root of \cref{eq:char} reaches the imaginary axis~\citep{hale1993}. A root at $s=0$ would require $1+c=0$, which $c>-1$ excludes, and the roots come in conjugate pairs because the coefficients are real. It therefore suffices to consider a root $s=\mathrm i\omega$ with $\omega>0$. Separating real and imaginary parts and squaring and adding with $w=\omega^{2}>0$ gives
\begin{equation}
\begin{aligned}
c\cos(\omega T)&=\omega^{2}-1,\qquad c\sin(\omega T)=2\ze\omega,\\
F(w)&\coloneqq w^{2}+(4\ze^{2}-2)w+1=c^{2}.
\end{aligned}
\label{eq:crossing}
\end{equation}
Conversely, any root $w=\omega^{2}>0$ of $F(w)=c^{2}$ has $2\ze\omega>0$ and hence $c\ne0$, so $(\omega^{2}-1+\mathrm i\,2\ze\omega)/c$ lies on the unit circle off the real axis and fixes a unique angle $\omega T\in(0,2\pi)$ modulo $2\pi$, yielding a positive delay $T>0$. Let $\Ts(\ze,c)$ be the smallest such $T>0$, with $\Ts=\infty$ if $F(w)=c^{2}$ has no root $w>0$. The loop is asymptotically stable for every delay up to $\Ls$ exactly when $T<\Ts$. For example, $\ze=1/2$ and $c=1$ give $\omega=1$ and $\Ts=\pi/2$. The loop is stable as long as the delay is shorter than a quarter of the undamped period $2\pi\sqrt{I/\ke}$ of the joint.

\parhead{Inverse-square law}
The critical delay $\Ts$ depends only on $\ze$ and $c$, which stay fixed when we vary $\kappa$ alone at fixed inertia, hardware, and tracker gain. The stability condition $T<\Ts$ therefore bounds the delivered stiffness and, whenever $\Ts$ is finite, scales it with the command delay as
\begin{equation}
\begin{aligned}
\ke&<\ke^{\star}(L_c)=I\Big(\frac{\Ts}{L+L_c}\Big)^{2},\\
\frac{\ke^{\star}(L_c)}{\ke^{\star}(0)}&=\Big(\frac{L}{L+L_c}\Big)^{2}.
\end{aligned}
\label{eq:invsq}
\end{equation}
A command delay equal to the tracker's own loop delay divides the tolerated stiffness by four.

\parhead{Effect of damping}
Higher damping widens the range of tracker gains $c>-1$ that tolerate arbitrary delays ($\Ts=\infty$), up to $\ze=1/\sqrt{2}$. For $0<\ze<1/\sqrt{2}$, the quadratic $F(w)$ in \cref{eq:crossing} attains its minimum $4\ze^{2}(1-\ze^{2})$ at $w=1-2\ze^{2}>0$, so $F(w)=c^{2}$ has no root $w>0$ (and thus $\Ts=\infty$) precisely when $|c|<2\ze\sqrt{1-\ze^{2}}$, a range that grows with $\ze$. For $\ze\ge1/\sqrt{2}$, $4\ze^{2}-2\ge0$, so $F(w)>1$ for every $w>0$ and $\Ts=\infty$ for all $-1<c\le1$. For $c>1$, however, $F(0)=1<c^{2}$ and $F(w)\to\infty$ as $w\to\infty$, so continuity guarantees a root $w>0$ and hence a finite $\Ts$ at every $\ze>0$. Raising $\ze$ above $1/\sqrt{2}$ therefore no longer enlarges this delay-independent range. The teacher of \cref{sec:teacher} accordingly raises the damping ratio under delay while it lowers the stiffness.

\parhead{From the scalar model to the humanoid}
On the humanoid the joints are coupled and the tracker is a nonlinear policy, so \retone keeps the form of \cref{eq:invsq} and calibrates its two constants, a stiffness scale $\kappa_0$ and a fitted delay scale $L_0$, for each tracker from closed-loop rollouts (\cref{sec:teacher,app:method_teacher}). The fitted $L_0$ need not equal the model delay $L$. Neither the cap nor the heuristic damping floor certifies stability of the coupled robot.

\subsection{External Loads and the Gating Signal}\label{app:gate}

\parhead{Heavy external loads call for higher stiffness}
At a stable equilibrium of \cref{eq:delay_ode} under a constant external torque $\tload$, setting $\ddot x=\dot x=0$ deflects the joint by $x_\infty=\tload/[(1+c)\,\ke]$, which is inversely proportional to the delivered stiffness (with $c>-1$ ensuring positive static stiffness $(1+c)\ke>0$). Heavy external loads thus favor higher delivered stiffness, whereas \cref{eq:invsq} bounds delivered stiffness by a limit $\ke^{\star}$ that shrinks with command delay for finite $\Ts$. When the stiffness needed to keep $|x_\infty|$ within a tolerance reaches or exceeds $\ke^{\star}$, no single stiffness satisfies both requirements at fixed $I,\ze,c$ when stability is required for all delays up to $\Ls$.

\parhead{Order of the two steps}
Both \cref{eq:invsq} and the static deflection $x_\infty$ constrain the \emph{delivered} stiffness, which differs from the commanded stiffness by the factor $\rho k_s$. Suppose the calibrated cap is $1.2K_0$ and the desired stiffness reaches it. Under actuator weakening $\rho=0.5$ ($k_s=1$), capping the desired stiffness and then compensating commands $\kappa=2.4$ and delivers $1.2K_0$, whereas capping the command at $\kappa=1.2$ delivers $0.6K_0$, half the intended stiffness. Conversely, under stiffened drive gains ($k_s=1.5$, $\rho=1$), capping the command at $\kappa=1.2$ delivers $1.8K_0$ and exceeds the $1.2K_0$ stability cap. The cap therefore belongs to the choice of the desired impedance, before hardware compensation.

\parhead{Effort remains informative as tracking improves}
Suppose a memoryless gate raises $\kv$ above one only while the steady error magnitude exceeds a threshold $x_0>0$. When the desired stiffness is delivered, $|x_\infty|=\bar x/\kv$, where $\bar x$ is the error magnitude at $\kv=1$. Any $\kv>\bar x/x_0$ closes the gate. Hence no steady operating point can maintain $\kv>\max\{1,\bar x/x_0\}$. This matters when a heavy load or a weakened joint calls for a sustained correction. A constant external torque still contributes to the momentum residual when the position error shrinks. Contact, model error, and the rolling baseline can also affect the actual gate (\cref{app:tone_gate}).

\subsection{Evidence Erasure (\texorpdfstring{\cref{obs:evidence}}{Observation 2})}\label{app:evidence_proof}

Assume zero command delay ($L_c=0$) and a constant hardware variation with $\delta(\theta)\ne0$ at joint $j$. Consider an adapter that uses only the reference, measured motion, tracker targets, and desired gains over $[t_k-W,t_k]$. Assume it issues $u=v$ and $\tff=0$ whenever these inputs coincide with those of a nominal loop.

Suppose the adapter masks $\theta$ from time $t_a$ onward. For $t_k\ge t_a+W$, the entire input window then coincides with a nominal window. The adapter must issue $u=v$. Yet on any regular period starting at such a $t_k$, \cref{obs:mask}(ii) requires $u=v-\delta(\theta)\ne v$, a contradiction. This argument requires a regular period after the window has filled and concerns exact masking.

Persistent state can retain the correction after motion recovers, as in integral action~\citep{francis1976}. Feeding a previous command back into the adapter is one form of memory. Signals that compare issued commands with their consequences can also distinguish the two loops.

\subsection{Command-Referenced Signals}\label{app:signals}

The following three sources of evidence can distinguish the deployed robot from the nominal robot during identical motion. Their usefulness depends on excitation, contact, and model accuracy.

\parhead{(a) Drive torque against the issued command}
Let $\hat\tau=\kappa K_0e-\sqrt{\kappa}\,\eta D_0\dot q+\tff$ be the torque that the issued command would produce in a nominal drive. For an unsaturated drive without command delay, \cref{eq:servo} gives
\[
\tc-\hat\tau=(k_s-1)\,\kappa K_0\,e-(d_s-1)\sqrt{\kappa}\,\eta D_0\,\dot q ,
\]
which exposes $k_s$ and $d_s$ as $e$ and $\dot q$ vary. This difference does not depend on $\rho$ or $\tL$, which act downstream of the drive.

\parhead{(b) Momentum residual}
The unexplained generalized force $\xi=M\dot\gv+h-S^{\top}\tc$ of \cref{eq:xi_def} is the part of the momentum balance that the nominal model $(M,h)$, driven by the measured drive torque, does not explain. Inserting \cref{eq:eom} and $\tau=\rho\,\tc-\tL$ gives
\begin{equation}
\xi=S^{\top}\big((\rho-1)\odot\tc-\tL\big)+J_c^{\top}\lambda+\tauext+\ximod ,
\label{eq:xi_expanded}
\end{equation}
where $\odot$ is the elementwise product over the joints and $\ximod=(M-M_a)\dot\gv+(h-h_a)$ is the error of the link model. The momentum residual $r$ is a filtered estimate of $\xi$ (\cref{app:observer}). For a joint $j$ that carries no contact or external force, such as a joint of a swing leg or of an unloaded arm, and an exact link model, its component is $\xi_j=(\rho_j-1)\tau_{c,j}-\tau_{L,j}$. Dropping the subscript $j$, under the compensating command and below saturation the drive torque is $\tc=(\tdes+\tL)/\rho$, hence
\[
\xi=\Big(1-\frac1{\rho}\Big)\tdes-\frac{\tL}{\rho}.
\]
With $\tL=0$, a weakened joint has $\xi\ne0$ whenever it transmits nonzero torque, even when it is exactly compensated. Contact forces, external loads, and model error can confound this evidence. A single residual does not generally identify both $\rho$ and $\tL$.

\parhead{(c) Forward-model error}
To isolate the effect of the gain command, write $f(\phi,u)$ for a nominal one-step predictor with the remaining inputs $\phi$ held fixed. A compensated motion with $u=v-\delta$ follows the trajectory produced by nominal gains $v$. The gain contribution to the prediction discrepancy is $f(\phi,v)-f(\phi,v-\delta)$, approximately $(\partial f/\partial u)(\phi,v)\,\delta$ for small $\delta$ at a differentiable point. This term can persist if the predictor responds to the gain change. In practice the model also reads drive torque and a short history (\cref{app:arch}), and prediction errors have other sources.

\subsection{Joint Torques Under Contact Constraints}\label{app:contact}

With $n_f\ge1$ feet in rigid, non-sliding contact, each constrained in its six degrees of freedom, a difference $\Delta\tau$ of joint torques can leave the motion unchanged only if the contact forces absorb it, that is, if $S^{\top}\Delta\tau=J_c^{\top}w$ for some stacked foot wrenches $w\in\mathbb R^{6n_f}$. The six base rows of this equation require $w$ to exert zero net wrench on the floating base, which leaves $6n_f-6$ free components. There are none in single support and six in double support. The latter are internal forces with which the legs press against each other through the ground. These six components change six independent combinations of leg torques when $J_c$ has full row rank, as it does away from singular leg configurations. Every joint torque is therefore determined by the motion in flight and in single support, and the evidence about the strength of the leg joints accumulates over the phases of a gait, which is a second reason for memory. With a regularized contact model, as in the simulator used here~\citep{todorov2012}, whenever contact forces are uniquely determined by the known motion and contact state (with known external forces), the joint torques are determined without the rigid double-support indeterminacy.

\begin{table}[t!]
\centering\papertablestyle\setlength{\tabcolsep}{3pt}
\caption{Summary of notation. Joint quantities are written for one joint; subscript $k$ denotes a control update.}
\label{tab:notation}
\begin{tabularx}{\columnwidth}{@{}l Y@{}}
\toprule
Symbol & Meaning\\
\midrule
$\Delta,t_k,t_a$ & Control period (20\,ms), update time $k\Delta$, start of masking\\
$q,\dot q,\qs,e$ & Position, velocity, tracker target, and error $e=\qs-q$\\
$K_0,D_0,\tmax$ & Nominal PD gains and torque limit\\
$\theta$ & Hardware parameters $(\rho,k_s,d_s,l,\tL,L_c)$ (\cref{tab:changes})\\
$\tc,\tau$ & Reported drive torque and delivered torque $\rho\tc-\tL$\\
$\kv,\ev,v$ & Desired multipliers and their logarithms $v=(\log\kv,\log\ev)$\\
$\kappa,\eta,u$ & Commanded multipliers and their logarithms $u=(\log\kappa,\log\eta)$\\
$\ke,\ze$ & Delivered stiffness $\rho k_s\kappa K_0$ and damping ratio $\eta d_s\sqrt{\rho/k_s}\,\zeta_0$ at common inertia\\
$\tdes,\tff$ & Desired PD torque and commanded feed-forward torque\\
$\delta(\theta),\Cbox,\Pi_{\Cbox}$ & Hardware shift in log-gains, command box, and coordinatewise projection\\
$H,R,\Rs$ & Headroom, delivered-to-desired stiffness ratio, and bounded stiffness ratio (\cref{eq:curve})\\
$H_\eta,\Rs_\eta,\kappa_{\min},\kappa_{\max}$ & Damping-ratio headroom, bounded damping ratio, and general stiffness bounds (\cref{app:mask_proof})\\
$\zeta_0,W$ & Nominal damping ratio and window length in \cref{obs:evidence}\\
$x,I,c,\tload$ & Joint deviation, inertia, tracker gain, and constant external torque\\
$L_c,L,\Ls$ & Command delay, nominal loop delay, and scalar total delay $\Ls=L+L_c$\\
$T,\Ts$ & Dimensionless delay $\Ls\sqrt{\ke/I}$ and its critical value\\
$\gv,M,h,M_a,h_a$ & Generalized velocity and the nominal and actual inertia matrices and bias forces\\
$S,J_c,\lambda,\tauext$ & Joint selector, contact Jacobian, contact forces, and external generalized force\\
$\xi,r,\bar r$ & Unexplained generalized force, observer residual, and smoothed residual\\
$m,y_k,\underline y_k,\epsilon_k$ & Number of joints averaged, effort, baseline, and relative rise\\
$g_k,\sigma,v^0,\alpha,\beta$ & Gate, logistic function, base log-gains, amplitudes, and interior scale (\cref{eq:gate})\\
$v_{\mathrm{cap}},\bar\kappa,\underline\eta$ & Desired log-gains after applying the stiffness cap and damping-ratio floor\\
$\epsilon_{\mathrm{on}},\epsilon_{\mathrm{w}}$ & Gate threshold and width\\
$\kappa_0,L_0$ & Tracker-specific stiffness and delay scales of the cap\\
$\eta_{\mathrm{ref}},L_{\mathrm{ref}}$ & Reference damping-ratio multiplier and reference delay cap (\cref{eq:cap})\\
$u^\star,\tau^\star_{\mathrm{ff}},B$ & Teacher labels and scale matrix $\operatorname{diag}(\log3,\log2)$\\
$d,a^g,a^{\mathrm{ff}},\bar u,p_k$ & Pre-activation correction, gain and torque pre-activations, raw log-gains, and normalized feed-forward torque\\
\bottomrule
\end{tabularx}
\end{table}

\section{Method Details}\label{app:method}

This section expands the settings of \cref{sec:bench_impl}. At each 50\,Hz update, the observer estimates unexplained effort, the tone layer proposes desired gains, and the network supplies the correction. The teacher provides supervision only in simulation.

\subsection{Momentum Observer}\label{app:observer}

Let $\mu=M\gv$ be the generalized momentum of the nominal model. The observer~\citep{deluca2003,haddadin2017} computes
\begin{equation}
r(t)=\kobs\Big[\mu(t)-\mu(0)-\!\int_0^{t}\!\big(S^{\top}\tc+\dot M\gv-h+r\big)\,\dd s\Big],
\label{eq:observer}
\end{equation}
with $\kobs=10\,\mathrm{s}^{-1}$. Differentiating \cref{eq:observer} gives $\dot r=\kobs(\xi-r)$. The residual $r$ is the unexplained generalized force $\xi$ of \cref{eq:xi_def}, low-pass filtered with a time constant of 0.1\,s. The observer is evaluated once per control period with the period-mean drive torque, and its $n$ joint components are used.

\subsection{Tone Layer}\label{app:tone_gate}

\parhead{Whole-body effort}
We apply a second low-pass filter with time constant 0.15\,s to $r$ and average the $m=4$ largest values of $|\bar r_{k,j}|/\tau_{\max,j}$ to obtain $y_k$. The baseline $\underline y_k$ is the 20th percentile of $y$ over the preceding 8\,s, floored at 0.01. We exclude the first 0.8\,s from the baseline window and set $\epsilon_k=0$ until 15 window samples have accumulated (about 1.1\,s after startup). Subsequently we clip $(y_k-\underline y_k)/\underline y_k$ to $[-1,4]$.

\parhead{Gate and its decay under steady effort}
In \cref{eq:gate}, $\sigma(x)=(1+\mathrm e^{-x})^{-1}$, $\epsilon_{\mathrm{on}}=0.6$, $\epsilon_{\mathrm{w}}=0.2$, and $\beta=0.95$. The projection onto $\beta\Cbox$ keeps the normalized desired gains strictly inside $(-1,1)$ for \cref{eq:student}.

Consider an ideal upward step in the aggregated effort $y_k$ to a constant level of at least 0.01, starting with a full window at the old level. Once about 80\% of the window contains the new level, the baseline catches up and $g_k$ returns to $\sigma(-3)\approx0.047$. This takes about $0.8\times8=6.4$\,s. A physical payload step need not produce this timing because the observer, filtering, contact changes, and window startup all affect the effort history.

\parhead{Base table and amplitudes}
The base log-gains are $v^0_j=(\log3\,\tanh b_{\kappa,j},\log2\,\tanh b_{\eta,j})$ with one offset pair $b_j$ per joint. Left and right joints of the same type share the amplitudes $\alpha$. The 16 types include pitch, roll, and yaw at the hip, waist, shoulder, and wrist, plus the knee, elbow, and two ankle axes (pitch and roll).

We first fit the base offsets by an evolution strategy on training motions. With stiffness offsets frozen, we then refit damping offsets together with the amplitudes and refine them by proximal policy optimization (PPO)~\citep{schulman2017}. We reward the improvement in keypoint tracking over a paired rollout with original gains and penalize falls, gain deviations, jerk, and torque rate. The base table raises ScaleBFM's low gains and restores SONIC's released hip-pitch stiffness (\cref{app:baselines}).

\subsection{Privileged Teacher}\label{app:method_teacher}

\parhead{Calibration}
For each tracker we evaluated uniform tables with $\kappa\in\{0.5,0.7,1,1.25,1.5,2,3\}$ and $\eta=1$ on 24 training scenarios at both $L_c=0$ and $L_c=40$\,ms; no other hardware variation or external disturbance was applied. At each endpoint we chose the largest $\kappa$ within 2\ppt of the best success rate there. These choices give $\kappa_0$ and $\kappa_{40}$. Solving $\bar\kappa(40\,\mathrm{ms})=\kappa_{40}$ gives $L_0=40\,\mathrm{ms}/(\sqrt{\kappa_0/\kappa_{40}}-1)$ (\cref{tab:delay_knots}).

\parhead{Use of the delay limit}
At $L_c=0$ the teacher sets $v_{\mathrm{cap},k}=v_k$. The zero-delay endpoint calibrates the curve without constraining that command. For $L_c>0$ the teacher evaluates \cref{eq:cap} at $\min\{L_c,L_{\mathrm{ref}}\}$ with $\eta_{\mathrm{ref}}=1.4$ and $L_{\mathrm{ref}}=40$\,ms. All joints share the resulting stiffness cap and damping-ratio floor. On ScaleBFM, for example, with leg strength at 40\% and delay at 30\,ms, a desired stiffness at the cap of $1.16K_0$ requires $\kappa=2.91$. Applying the same cap directly to the command would deliver only $0.47K_0$ (values rounded after calculation).

\begin{table}[t]
\centering\papertablestyle\setlength{\tabcolsep}{2.6pt}
\caption{Calibrated endpoints $(\kappa_0,\kappa_{40})$, resulting $L_0$, and stiffness caps $\bar\kappa(L_c)$ of \cref{eq:cap}. The damping floor $\underline\eta(L_c)$ equals 1.02, 1.09, 1.21, and 1.40 at 10, 20, 30, and 40\,ms for every tracker.}
\label{tab:delay_knots}
\begin{tabularx}{\columnwidth}{@{}Ycccccc@{}}
\toprule
 & & & \multicolumn{4}{c}{$\bar\kappa(L_c)$ at $L_c=$}\\
\cmidrule(l){4-7}
Tracker & $(\kappa_0,\kappa_{40})$ & $L_0$ (ms) & 10\,ms & 20\,ms & 30\,ms & 40\,ms \\
\midrule
SONIC & (1.50, 0.70) & 86.2 & 1.20 & 0.99 & 0.83 & 0.70 \\
ScaleBFM & (2.00, 1.00) & 96.6 & 1.64 & 1.37 & 1.16 & 1.00 \\
HoloMotion & (2.00, 0.70) & 57.9 & 1.45 & 1.11 & 0.87 & 0.70 \\
HGPT & (3.00, 1.00) & 54.6 & 2.14 & 1.61 & 1.25 & 1.00 \\
SuperMimic* & (1.25, 1.00) & 338.9 & 1.18 & 1.11 & 1.05 & 1.00 \\
\bottomrule
\end{tabularx}
\end{table}

\parhead{Representable gain and feed-forward labels}
Because the network outputs pass through a hyperbolic tangent (\cref{eq:student}), we first clip the normalized gain label $B^{-1}u^{\star}_k$ to $[-0.995,0.995]$ so that $\operatorname{arctanh}$ remains finite. This yields the representable gain label $\tilde u^{\star}_k=B\,\clip(B^{-1}u^{\star}_k,-0.995,0.995)$, with multipliers $(\tilde\kappa^{\star},\tilde\eta^{\star})$ and pre-activation target $a^{g\star}_k=\operatorname{arctanh}(B^{-1}\tilde u^{\star}_k)$. Let $\tau_{\mathrm{des},k}$ be the desired torque of \cref{sec:masking} evaluated at $(e_k,\dot q_k)$ with the capped desired multipliers of \cref{eq:teacher}. The PD part of the drive torque under $\tilde u^{\star}_k$ and the feed-forward label are
\begin{equation}
\begin{aligned}
\tau_{\mathrm{pd},k}&=k_s\tilde\kappa^{\star}K_0\,e_k-d_s\sqrt{\tilde\kappa^{\star}}\,\tilde\eta^{\star}D_0\,\dot q_k ,\\
\tau^{\star}_{\mathrm{ff},k}&=\frac{\tau_{\mathrm{des},k}+\hat\tau_{L,k}}{\rho}-\tau_{\mathrm{pd},k}.
\end{aligned}
\label{eq:teacher_ff}
\end{equation}
Before output filtering, this label makes the delivered torque of \cref{eq:servo} equal $\tau_{\mathrm{des},k}$ at the sampled state, provided that the drive is unsaturated, the feed-forward command is not clipped, no command delay acts, and $\hat\tau_L=\tau_L$. Here $\hat\tau_L=\tau_{\mathrm{fr}}\tanh(\dot q/(0.2\,\mathrm{rad/s}))+b_{\mathrm{vis}}\dot q$ is the simulated joint friction, with Coulomb level $\tau_{\mathrm{fr}}$ and viscous coefficient $b_{\mathrm{vis}}$. When neither the box projection nor the representability clip changes the compensating gains, $\tau_{\mathrm{pd},k}=\tau_{\mathrm{des},k}/\rho$, and \cref{eq:teacher_ff} reduces to $\hat\tau_L/\rho$, the feed-forward part of \cref{eq:hide}. The normalized feed-forward label $\tau^{\star}_{\mathrm{ff},k}/(\tfrac12\tmax)$ is clipped to $[-0.99,0.99]$, giving $a^{\mathrm{ff}\star}_k=\operatorname{arctanh}\!\big(\clip(\tau^{\star}_{\mathrm{ff},k}/(\tfrac12\tmax),-0.99,0.99)\big)$.

\subsection{Restoration Network}\label{app:arch}

\parhead{Inputs}
\Cref{tab:input_features} lists the inputs. The 16 command-referenced features comprise six for prior commands and torque, four from the observer, and six from the forward model. Errors and velocities are divided by scales measured on nominal rollouts of the tracker, and torques by $\tmax$.

\begin{table*}[t]
\centering\papertablestyle
\caption{The restoration network uses 41 features for each joint and 15 global features. The second and third blocks are the 16 command-referenced features. The network does not read the reference motion.}
\label{tab:input_features}
\begin{tabularx}{\textwidth}{@{}p{0.24\textwidth}rY@{}}
\toprule
Block & Size & Contents (per joint unless marked global) \\
\midrule
Kinematic & 6 & Target error $\qs-q$ and its change over one step; change of the target over one step; joint velocity and its change over one step; nominal PD torque $K_0(\qs-q)-D_0\dot q$. \\
Previous commands and drive torque & 6 & Previous log-gains $u_{k-1}$ (2) and previous normalized feed-forward command $p_{k-1}$ (\cref{eq:ff_rate}); drive torque of the previous period; root-mean-square drive torque over about 1\,s; saturation indicator. \\
Residuals & 10 & \emph{Forward model:} magnitude of the one-step position-prediction error; position and velocity prediction errors filtered with time constants of 0.1\,s and 1\,s (4); whole-body relative rise of the position-prediction error, computed like $\epsilon_k$ (\cref{eq:gate}) from the four largest filtered errors. \emph{Momentum observer:} residual $r_k$ and filtered residual $\bar r_k$ (2); relative rise $\epsilon_k$; residual--torque cross-moment $z_k$ (\cref{eq:crossmoment}). \\
Static descriptors & 19 & Logarithm of $K_0$ relative to a reference value for the actuator type (1); $\log_{10}[\tmax/(50\,\mathrm{N\,m})]$ (1); side indicator (1; left, right, or center); one-hot code of the 16 joint types (16). \\
Global state (global) & 15 & Base angular velocity (3), gravity direction in the base frame (3), base linear velocity (3) and its smoothed derivative (3), magnitudes of the two foot forces (2), base speed (1). \\
\bottomrule
\end{tabularx}
\end{table*}

\parhead{Cross-moment feature}
For a joint without contact, external, or parasitic torque and with an exact link model, \cref{eq:xi_expanded} gives $\xi_j=(\rho_j-1)\tau_{c,j}$. The residual is proportional to the drive torque, with slope $\rho_j-1$. The cross-moment estimates this slope by a regularized running regression. With $\tilde r_k=r_k/\tmax$, $\tilde\tau_{c,k-1}=\tau_{c,k-1}/\tmax$, and $\gamma_z=\exp[-\Delta/(1\,\mathrm s)]$,
\begin{equation}
\begin{aligned}
m^{r\tau}_k&=\gamma_z m^{r\tau}_{k-1}+(1-\gamma_z)\,\tilde r_k\,\tilde\tau_{c,k-1},\\
m^{\tau\tau}_k&=\gamma_z m^{\tau\tau}_{k-1}+(1-\gamma_z)\,\tilde\tau_{c,k-1}^{2},\\
z_k&=\clip\!\Big(\frac{m^{r\tau}_k}{m^{\tau\tau}_k+10^{-3}},\,-1,\,0.5\Big).
\end{aligned}
\label{eq:crossmoment}
\end{equation}
The root-mean-square drive-torque feature is $\sqrt{\clip(m^{\tau\tau}_k,0,1)}$.

\parhead{Forward model}
The forward model $f$ is a multilayer perceptron with hidden widths 512, 512, and 256 and ELU activations. From three frames of joint positions, velocities, target errors, drive torques, and log-gains, the gravity direction, the base velocities, and the foot forces, it predicts the change of the 29 joint positions and velocities over one period. It is fitted before the restoration network, on nominal transitions under gain tables that are fixed within each episode.

\parhead{Architecture}
The 41 features of each joint are concatenated with the 15 global features and pass through a linear layer of 64 units with layer normalization and ELU activation, followed by a gated recurrent unit (GRU) of 64 units. All joints share the weights of this encoder, and each joint keeps its own recurrent state, one way to retain evidence beyond a finite window (\cref{obs:evidence}). The recurrent states of the 29 joints and a projection of the global features form 30 tokens. One self-attention layer with four heads followed by a feed-forward block shares evidence across joints. For example, a torso load can appear in the leg residuals. Two heads with one hidden layer of 64 units output, for each joint, the gain correction $d_{k,j}\in\mathbb R^{2}$ and the feed-forward pre-activation $a^{\mathrm{ff}}_{k,j}$. The network has 63,491 parameters, and one adapter step takes 3.2\,ms on one core of an AMD EPYC 7J13 processor.

\parhead{Output filter}\label{app:output}
The raw command $\bar u_k$ of \cref{eq:student} is low-pass filtered with a time constant of 40\,ms, $\gamma_u=\exp[-\Delta/(40\,\mathrm{ms})]$, and rate-limited to 0.15 per step in each log-gain (a rise of at most 16.2\% per step):
\begin{equation}
\begin{aligned}
\tilde u_k&=\gamma_u\tilde u_{k-1}+(1-\gamma_u)\bar u_k,\\
u_k&=\Pi_{\Cbox}\big(u_{k-1}+\clip(\tilde u_k-u_{k-1},-0.15,0.15)\big).
\end{aligned}
\label{eq:supp_gain_filter}
\end{equation}
The feed-forward torque is $\tau_{\mathrm{ff},k}=\tfrac12\tmax\,p_k$ with the normalized command
\begin{equation}
p_k=p_{k-1}+\clip\big(\tanh a^{\mathrm{ff}}_k-p_{k-1},-0.25,0.25\big),
\label{eq:ff_rate}
\end{equation}
so that the torque changes by at most $\tmax/8$ per step. We initialize $\tilde u=u=p=0$, so each episode starts with nominal gains and zero feed-forward torque.

\subsection{Training}\label{app:distill}

\parhead{DAgger}
We froze the tone layer and forward model before dataset aggregation~\citep{ross2011}. Training ran for 40 iterations of 192 episodes each (7,680 episodes) on windows of 45--350 frames from training scenarios with D1 and D2 sensing (\cref{app:sensing}).

\emph{Roll out.} In iteration $i=0,\ldots,39$ the teacher controlled each episode with probability $\max(0,1-i/15)$. Otherwise the student controlled it. Both used the same output filter (\cref{eq:supp_gain_filter,eq:ff_rate}).

\emph{Label.} At each visited state, including states reached by the student, the teacher computed its full pre-activation targets. When tracking recovered, those targets still reflected the hardware variation. We kept the latest 4,000 episodes.

\emph{Fit.} Each iteration used two epochs of Adam with learning rate $10^{-3}$ and gradient clipping at 1.0. We used minibatches of 128 chunks of up to 64 steps. The recurrent state persisted throughout each episode, and each replayed chunk started from the state cached during collection. The per-joint loss was
\[
\mathcal L=\tfrac13\big[\|a^g-a^{g\star}\|^2
              +0.5\,(a^{\mathrm{ff}}-a^{\mathrm{ff}\star})^2\big].
\]

\parhead{Mirror augmentation and model selection}
Each training chunk was replaced with probability 0.5 by its mirror image about the sagittal plane. Among the checkpoints saved after 25, 30, 35, and 40 iterations, we selected the one with the largest gain in completion (\cref{app:stats}) over the tone layer on the calibration set under D1, subject to mean jerk at most 1.05 times that of the tone layer.

\section{BodyShift Benchmark and Protocol}\label{app:benchmark_protocol}

We designed \bench to test how well a frozen tracker handles deployment variations. We paired existing motion data with our own perturbation schedules, then evaluated controllers on identical scenarios. The three test blocks cover hardware variations, external disturbances and combinations of the two (\cref{tab:main}).

\subsection{Trackers and Simulation}\label{app:bench_trackers}

Five frozen trackers ran at 50\,Hz on a 29-joint Unitree G1 in MuJoCo~3.3.7~\citep{todorov2012}. We used released weights for SONIC~\citep{sonic2025}, ScaleBFM~\citep{scalebfm2026}, HoloMotion~\citep{holomotion2026} and HGPT~\citep{hgpt2026}. We trained our own SuperMimic~\citep{supermimic2026} tracker, denoted SuperMimic*. Joint servos ran every 5\,ms for SONIC, HoloMotion and SuperMimic* and every 1\,ms for ScaleBFM and HGPT. Hardware variations followed \cref{eq:servo}. Delay held back the whole packet while the servo continued reading fresh measurements.

\subsection{Scenarios}\label{app:bench_scenarios}

A \emph{scenario} fixes a 12\,s window of a reference motion, its reference initial pose, a perturbation with its severity and onset time, and three shared seeds for episode initialization and sensor noise (for learned controllers, each seed also pairs with an independently trained model; \cref{app:stats}). Each tracker is evaluated on 15,238 scenarios from 354 source motions (the ScaleBFM test motions and retargeted ACCAD, LAFAN1, and dance motions~\citep{scalebfm2026,mahmood2019amass,harvey2020lafan1}) and on 645 unperturbed windows.

One \emph{episode} executes a scenario with one seed. Unless stated otherwise, we averaged over the three shared seeds and weighted each scenario equally. Thus the main comparison used 45,714 episodes per tracker and controller, excluding the unperturbed windows.

\parhead{Hardware-variation block}
The 9,808 scenarios span 30 families. Of these, 22 vary one factor on a specified joint group or set of links (\cref{tab:training_ranges}). One family covers 60 randomized robots, four combine two factors, and three use external motions. \Cref{tab:main} groups the families into seven classes. Strength or drive gains change from $t=0$ in 3,944 scenarios and actuator strength changes during motion through faults or drift in 2,016. The other classes are randomized robots (1,800), two-factor combinations (480), friction or link mass and inertia (900), command delay (428), and torque-limit derating (240).

\parhead{Controlled comparison subset}
For ablations and matched comparisons, we define a disjoint union of four test families,
\[
\Dfour=\Dfour_{\mathrm{strength}}\cup\Dfour_{\mathrm{fault}}
       \cup\Dfour_{\mathrm{gains}}\cup\Dfour_{\mathrm{delay}} .
\]
In order, these contain 700 scenarios with both legs weakened from $t=0$, 500 with mid-motion faults in both legs, 600 with lowered drive gains, and 400 with command delay. Thus $|\Dfour|=2{,}200$ per tracker. The 428 delay scenarios in \cref{tab:main} include these 400 plus 28 on external motions at 20\,ms (\cref{tab:supp_families}). The latter are outside $\Dfour$.

\begin{table*}[t!]
\centering\papertablestyle
\caption{Hardware-variation families, training ranges, and evaluated test levels. Test levels outside the training range are in \textbf{bold}.}
\label{tab:training_ranges}
\begin{tabularx}{\textwidth}{@{}>{\raggedright\arraybackslash}p{0.20\textwidth}>{\raggedright\arraybackslash}p{0.28\textwidth}Y@{}}
\toprule
Variation & Training range (groups) & Evaluated test levels (groups)\\
\midrule
Strength $\rho$ & $[0.35,0.95]$ (legs, left leg, waist, arms, all) & both legs, all joints: $0.9,0.8,0.7,0.6,0.5,0.4,\mathbf{0.3}$; arms, waist: $0.8,0.6,0.4,\mathbf{0.25}$; left leg: $0.8,0.7,0.6,0.5,0.4,\mathbf{0.3}$; right leg (mirrored): $0.7,0.5,0.35$; hips, knees, ankles (\emph{held out}): $0.7,0.5,0.35$\\
Sudden fault $\rho$ ($t_0\in[2,8]$\,s) & $[0.35,0.95]$ (legs, left leg) & both legs, left leg: $0.8,0.65,0.5,0.4,\mathbf{0.3}$; right leg (mirrored): $0.65,0.5,0.35$; ankles (\emph{held out}): $0.65,0.5,0.35$\\
Gradual drift $\rho$ (4\,s ramp) & \emph{held out} & both legs, all joints: final $\rho\in\{0.7,0.55,0.45,0.35,0.25\}$ (onset $t_0\in[2,4]$\,s)\\
Lowered / raised drive gains $k_s$ & $[0.5,0.8]$ / $[1.3,2.0]$ (all joints, $d_s=\sqrt{k_s}$) & all joints ($d_s=\sqrt{k_s}$): $0.7,0.55,\mathbf{0.45,0.35,0.25,0.15}$ / $1.3,1.6,2.0,\mathbf{2.5,3.0}$\\
Added Coulomb friction & $[0.02,0.08]\,\tau_{\max}$ (all, legs) & all joints, both legs: $0.04,0.08,\mathbf{0.12,0.18,0.25}\times\tau_{\max}$\\
Link mass and inertia scale & $[1.10,1.35]$ (all robot links) & all robot links: $1.2,\mathbf{1.4,1.6,1.8,2.0}$\\
Torque-limit derating $l$ & $[0.35,0.70]$ (legs, waist) & both legs: $0.7,0.6,0.5,0.4$\\
Command delay $L_c$ & $[10,40]$\,ms (all joints) & all joints: $10,20,30,40$\,ms\\
Robot instances & spread $[0.2,0.5]$; $d_s=\sqrt{k_s}$ & 60 instances, spread $0.2$--$1.3$; different generator with per-type strength, lognormal friction, and decoupled $d_s$\\
Two-factor families & weakened legs + command delay & four two-factor pairs from $t=0$, two levels each\\
\bottomrule
\end{tabularx}
\end{table*}

\parhead{Two-factor and external-motion families}
All four two-factor families began at $t=0$ with two severity levels each. We paired leg strength with whole-body friction at $(\rho,\tau_{\mathrm{fr}}/\tmax)=(0.7,0.06)$ or $(0.5,0.12)$ and with delay at $(0.7,10\,\mathrm{ms})$ or $(0.5,20\,\mathrm{ms})$. The link mass and inertia scale paired with leg strength at $(1.2,0.7)$ or $(1.4,0.5)$. Lowered drive gains paired with friction at $(k_s,\tau_{\mathrm{fr}}/\tmax)=(0.6,0.06)$ or $(0.4,0.12)$. On retargeted ACCAD, LAFAN1 and dance clips, we tested weakened legs ($\rho\in\{0.7,0.5,0.35\}$), leg faults ($\rho\in\{0.65,0.4\}$) and command delay (20\,ms).

\parhead{Robot instances}
Each of the 60 robots is sampled with a spread $\varsigma\in[0.2,1.3]$. The strength of joint $j$ is $\rho_j=\clip(1-\varsigma\,Y_{\mathrm{type}(j)}-0.1\,\varsigma\,U_j,\,0.2,\,1)$, with $Y_c\sim\mathrm{Beta}(2,4)$ shared by the joints of type $c$ and $U_j\sim\mathrm{Uniform}[0,1]$. Coulomb friction is $0.06\,\varsigma\,\tmax\exp(0.6Z_{f,j})$, limited to $0.2\,\tmax$. The PD scales are drawn per joint group $g$ (legs, waist, arms) as $k_{s,g}=\exp(0.3\,\varsigma Z_{k,g})$ and $d_{s,g}=\sqrt{k_{s,g}}\exp(0.15\,\varsigma Z_{d,g})$, with independent standard normal $Z$. All links share a mass and inertia scale $1+\varsigma\,\mathrm{Uniform}[-0.05,0.20]$.

\parhead{Disturbance block}\label{app:loads_protocol}
All 4,150 scenarios use the nominal robot. Seven families of gravity loads (2,950 scenarios in \cref{tab:load_worlds}) apply the weight $m\mathbf g$ of a mass $m$, chosen to span success from near 100\% to near 0\%, at a body-fixed point, with a cubic smoothstep onset at $t_s\in[0.8,3.5]$\,s, a duration of 2--6\,s, and a release time of 0.10--0.40\,s. Six families sample nine levels (3, 4.5, 7, 10, 14, 20, 28, 40, and 56\,kg, with $\pm20\%$ jitter, 450 scenarios each), and \texttt{loadstep} samples five (4, 8, 14, 24, and 36\,kg, 250 scenarios). The block also contains
\begin{itemize}[leftmargin=1.35em,nosep,topsep=2pt]
\item \emph{impacts (300):} impulses of 6--80\,N\,s on the pelvis, the torso, or the shoulders.
\item \emph{brief pushes (250):} peak forces of 150--850\,N over 0.10--0.37\,s on the pelvis or the torso.
\item \emph{sustained forces (250):} peak forces of 25--130\,N lasting 1--4\,s, as a drag ramp or a sinusoidal tether, on the pelvis, the torso, or the wrists.
\item \emph{encoder noise (200):} zero-mean Gaussian noise with standard deviations $(\sigma_q,\sigma_{\dot q})$ from $(0.002\,\mathrm{rad},\,0.10\,\mathrm{rad/s})$ to $(0.016\,\mathrm{rad},\,0.80\,\mathrm{rad/s})$.
\item \emph{initial drops (200):} root height drops of 0.05--0.35\,m at episode start.
\end{itemize}

\begin{table*}[t!]
\centering\papertablestyle
\caption{The seven families of gravity loads: attachment points, rise times at the onset, and ranges of the sampled masses.}
\label{tab:load_worlds}
\begin{tabularx}{\textwidth}{@{}>{\raggedright\arraybackslash}p{0.14\textwidth}>{\raggedright\arraybackslash}p{0.46\textwidth}>{\raggedright\arraybackslash}p{0.20\textwidth}Y@{}}
\toprule
Family & Body and distribution of the body-fixed offset (m) & Rise time (s) & Sampled (kg) \\
\midrule
\texttt{carry} & Torso; $x\in[0.10,0.16]$, $y\in[-0.04,0.04]$, $z\in[0,0.12]$ & $0.30$--$0.60$ & $2.4$--$67.0$ \\
\texttt{backpack} & Torso; $x\in[-0.14,-0.08]$, $y\in[-0.03,0.03]$, $z\in[0.05,0.20]$ & $0.30$--$0.60$ or $0.01$--$0.03$ & $2.4$--$67.2$ \\
\texttt{hipbelt} & Pelvis; $x,y\in[-0.02,0.02]$, $z\in[0.02,0.06]$ & $0.30$--$0.60$ & $2.4$--$66.8$ \\
\texttt{ankle2} & Both ankle-roll links (split equally); $[-0.01,0.01]^3$ & $0.30$--$0.60$ & $2.4$--$67.0$ \\
\texttt{handover} & Both wrists (60\%), one wrist (25\%, half mass), or torso (15\%) & $0.30$--$0.60$ & $1.2$--$67.2$ \\
\texttt{handstep} & Same wrist and torso mixture; $[-0.03,0.03]^3$ & $0.01$--$0.03$ & $1.2$--$66.8$ \\
\texttt{loadstep} & Same wrist and torso mixture; five mass levels & $0.01$--$0.03$ & $1.7$--$43.0$ \\
\bottomrule
\end{tabularx}
\end{table*}

\parhead{Combined block}
The 1,280 scenarios pair a backpack load with weakened legs ($\rho=0.6$), with command delay (20\,ms), or with lowered drive gains ($k_s=0.45$, $d_s=\sqrt{0.45}$), 360 scenarios each, and pushes with weakened legs ($\rho=0.6$, 200).

\parhead{Training and test split}
Adapters are trained on 11,779 scenarios from 6,166 motions (6,941 with a single hardware variation or a training robot instance, 3,621 without hardware variations, and 1,217 combining weakened legs with command delay), and checkpoints are selected on a calibration set of 595 scenarios from 439 motions. Training, calibration, and test motions are disjoint. The test set extends beyond the training distribution (\cref{tab:training_ranges}). It contains severities outside the training range, joint groups that never occur in training, gradual drift, three of the four two-factor combinations, and robot instances from a different generator.

\subsection{Controllers}\label{app:baselines}

\parhead{Original gains and nominal normalization}
The \emph{original gains} (\ctl{O}) are the table $(K_{\mathrm{orig}},D_{\mathrm{orig}})$ of each tracker's release. The nominal gains $(K_0,D_0)$ of \cref{eq:servo} equal them, except at SONIC's two hip-pitch joints, where the released table has $99.10\,\mathrm{N\,m/rad}$ and $6.309\,\mathrm{N\,m\,s/rad}$ and $(K_0,D_0)$ has $40.18$ and $2.558$. The base table of the tone layer supplies the difference.

\parhead{Tuned fixed gains}
We selected \ctl{F} for each tracker after comparing success, keypoint error, and jerk on the 15,238 test scenarios themselves. This choice favors \ctl{F}. The four candidates multiplied the original gains by $(\kappa,\sqrt\kappa)$ for $\kappa\in\{1,1.5,2,2.5\}$. We chose $\kappa=1.5$ for SONIC, HoloMotion, and HGPT and $\kappa=2.0$ for ScaleBFM and SuperMimic*. \Cref{tab:supp_fixed_kappa} reports every candidate.

\parhead{Separate sweep of 21 tables}
\Cref{fig:tradeoff_main} compares success on the 600 lowered-gain and 400 delay scenarios in $\Dfour$, using one seed per scenario. The sweep used $K_p=\kappa K_0$, $K_d=\eta\sqrt{\kappa}D_0$ with $\kappa\in\{0.5,0.7,1.0,1.4,2.0,2.8,4.0\}$ and $\eta\in\{0.7,1.0,1.4\}$. In \cref{fig:tradeoff_main}, ``calib.'' marks the table of this sweep that performed best on the calibration set, and ``tuned'' marks \ctl{F}.

\parhead{Controllers on \retone's interface}
The \emph{tone layer} (\ctl{T}) issues $u=v$. The \emph{privileged teacher} executes its own labels. The \emph{privileged reference} applies \cref{eq:hide} with the true $\rho$, $k_s$, and $d_s$, without the gain bounds and without the delay cap. \emph{RLS} estimates the strength $\rho$ online by recursive least squares on the momentum residual and drive torque and applies \cref{eq:hide} with its estimate; with ``+ cap'' (``+delay cap'' in \cref{fig:tradeoff_main}) it also receives the true command delay. \emph{PPO} is trained on the interface, inputs, and output bounds of \retone with a privileged critic for 24,000 episodes; its reward is the difference in tracking return from a paired rollout of the tone layer, with a penalty on the action rate and constraints on jerk and torque rate.

\parhead{Target-offset adapter}
This adapter shares the teacher, inputs, and training budget of \retone. It approximates the requested torque at the sampling instant by shifting the held target to
\[
q_{\mathrm{cmd}}=q+\frac{\kappa}{\kv}\,(\qs-q)+\frac{\tff}{K_0\,\kv},
\]
where $q$ is the joint position at the update instant and $\kv$ is the tone layer's desired stiffness multiplier. Within each period the servo keeps the gains of the tone layer (\cref{eq:intersample}). The damping command is not delivered, and the feed-forward offset enters inside the drive's saturation scaled by $k_s$.

\parhead{TAM and ResMimic}
Both are our re-implementations on the 50\,Hz command interface that all adapters share, and both keep the original gains, so that a zero output recovers \ctl{O}. \emph{TAM}~\citep{son2026tam} outputs a residual feed-forward torque with $|\tff|\le\tfrac12\tmax$. It uses the recurrent architecture and onboard inputs of \cref{sec:student} and is distilled for 7,680 DAgger episodes from a privileged teacher. Its teacher label completes the original gains' PD torque to the nominal value, $\tff^{\star}=(\tau_{\mathrm{orig,nom}}+\hat\tau_L)/\rho-\tau_{\mathrm{orig,dep}}$, where $\tau_{\mathrm{orig,nom}}=K_{\mathrm{orig}}e-D_{\mathrm{orig}}\dot q$ is the nominal PD torque and $\tau_{\mathrm{orig,dep}}=k_s K_{\mathrm{orig}}e-d_s D_{\mathrm{orig}}\dot q$ is the PD part of the drive torque on the deployed robot. \emph{ResMimic}~\citep{resmimic} commands shifted joint targets $\qs_k+\Delta\qs_k$ with $|\Delta\qs_k|\le0.35$\,rad. Its actor maps 33 features per joint (kinematic features, a preview of the reference, the previous offset, and static descriptors) and the 15 global features to the offsets and is trained with PPO for 24,000 episodes, with the reward and constraints of the PPO baseline. PPO and the target-offset adapter were trained for SONIC and ScaleBFM. We trained TAM and ResMimic for all five trackers.

\subsection{Sensing and State Estimation}\label{app:sensing}

The tracker and the adapter read the same simulated encoders and IMU at 50\,Hz, and the adapter also reads the drive torque $\tc$ of the previous control period. A sensor model perturbs these readings at three levels (\cref{tab:sensor_specification}). We trained with D1 and D2 and report D1 by default. The held-out level D3 delays torque readings by one additional step. Scale errors and biases are drawn once per episode and noise at every control step.

\begin{table*}[t!]
\centering\papertablestyle
\caption{Sensor errors at the three severity levels. Relative scale errors ($1\pm\cdot$) and biases ($\pm\cdot$) are sampled uniformly on symmetric intervals once per episode, and zero-mean Gaussian sensor noise with the listed standard deviations is sampled at each 50\,Hz control step ($\Delta=20$\,ms). The accelerometer noise density $n_{\mathrm{acc}}$ enters each velocity increment with standard deviation $n_{\mathrm{acc}}\sqrt{\Delta}$.}
\label{tab:sensor_specification}
\begin{tabularx}{\textwidth}{@{}Yccc@{}}
\toprule
Quantity & D1 (standard) & D2 (moderate) & D3 (severe, held out) \\
\midrule
Torque: relative scale error / bias / noise std (bias and noise as fractions of $\tau_{\max}$) & 0.05 / 0.01 / 0.01 & 0.10 / 0.02 / 0.02 & 0.20 / 0.04 / 0.04 \\
Additional torque delay (control steps) & 0 & 0 & 1 \\
Position noise (rad) / velocity noise (rad/s) & 0.0005 / 0.02 & 0.0010 / 0.05 & 0.0020 / 0.10 \\
Gyroscope noise (rad/s) / attitude noise (rad) & 0.01 / 0.005 & 0.02 / 0.010 & 0.04 / 0.020 \\
Accelerometer bias ($\mathrm{m/s^2}$) / noise ($\mathrm{m/s^2}/\sqrt{\mathrm{Hz}}$) & 0.05 / 0.003 & 0.10 / 0.006 & 0.20 / 0.012 \\
\bottomrule
\end{tabularx}
\end{table*}

Two quantities that the robot does not measure are estimated, in simulation and on hardware alike. The base linear velocity comes from a three-state Kalman filter that predicts with the IMU velocity increments and corrects with leg odometry, weighted by the estimated foot contact. The wrenches of the two feet are estimated by damped least squares from the momentum balance of the nominal model, restricted to the base and the two legs, with the measured drive torques.

\subsection{Metrics}\label{app:stats}

An episode \emph{succeeds} if it completes all 600 control steps without triggering the termination rule of its tracker. For SONIC, ScaleBFM, HoloMotion, and HGPT, the pose of the pelvis and of the torso is compared with the reference, each expressed in its own heading frame (origin at the pelvis projected onto the ground, orientation given by the pelvis yaw) and relative to the first step. The episode terminates if either body exceeds 0.25\,m of height error or 1.0\,rad of rotation error. SuperMimic* terminates when the root-height error is above 0.25\,m or the error of the vertical component of the projected gravity is above 0.8. The \emph{completion} is the fraction of the episode executed before termination. The \emph{keypoint error} is the mean absolute position error, over the three axes, of 14 bodies in the heading frame (pelvis, torso, and the left and right hip-roll, knee, ankle-roll, shoulder-roll, elbow, and wrist-yaw links). The \emph{joint jerk} at step $k\ge3$ is $\frac1{29}\sum_j|q_{k,j}-3q_{k-1,j}+3q_{k-2,j}-q_{k-3,j}|/\Delta^{3}$. Jerk and keypoint error are averaged over the steps before termination. Learned controllers use one independently trained model per seed. The one-seed gain sweep and sensing study are identified separately in \cref{fig:tradeoff_main,tab:deploy_levels}.

\section{Additional Simulation Results}\label{app:results}

\subsection{Hardware Variations and the Two Modules}\label{app:classes}

\begin{figure}[t]
\centering
\includegraphics[width=\columnwidth]{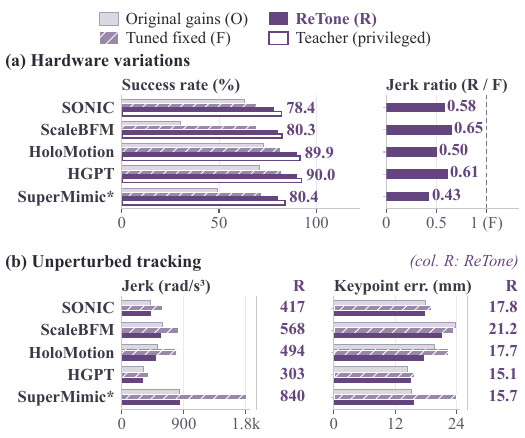}
\caption{Hardware variations at standard sensor level D1 (\cref{tab:sensor_specification}) and unperturbed tracking without sensor noise. (a)~Success rate on the 9,808 hardware-variation scenarios for original gains (\ctl{O}), tuned fixed gains (\ctl{F}), \retone (\ctl{R}; values printed), and the privileged teacher, alongside the joint-jerk ratio of \retone to \ctl{F}. (b)~Joint jerk and keypoint error on the 645 unperturbed windows per tracker (printed column: \retone).}
\label{fig:state_survival}
\end{figure}

On the hardware-variation block, mean success was 83.8\% for \retone and 86.5\% for the privileged teacher. Across trackers, \retone produced 0.43--0.65 times the jerk of \ctl{F} (\cref{fig:state_survival}a). \Cref{tab:supp_tone_attribution} separates the two modules. \Cref{tab:supp_families} reports all 30 families, including the 400 delay scenarios in $\Dfour$ and the separate 28 on external motions. Even though the teacher does not explicitly model link-mass or inertia changes, on the 300 scenarios scaling both by up to $2.0\times$, \retone still raised success from 25.3--95.7\% (\ctl{O}) to 90.6--99.0\%.

On 645 unperturbed windows per tracker without sensor noise, \retone reached 100.0\% on SONIC, HoloMotion, and HGPT, 99.8\% vs.\ 99.7\% for \ctl{O} on SuperMimic*, and 97.3\% vs.\ 92.9\% on ScaleBFM. Keypoint error differed from \ctl{O} by $-2.6$ to $+0.6$\,mm (\cref{fig:state_survival}b).

\begin{table*}[t!]
\centering\papertablestyle\setlength{\tabcolsep}{3.5pt}
\caption{Success rate (\%) of the tone layer alone (\ctl{T}) and full \retone (\ctl{R}) by benchmark block and for two hardware-variation classes (counts in parentheses; bold marks the higher rate or a tie). Across all 15,238 scenarios, the five-tracker mean is 67.3\% for \ctl{T} versus 79.6\% for \ctl{R}.}
\label{tab:supp_tone_attribution}
\begin{tabular*}{\textwidth}{@{\extracolsep{\fill}}l rr rr rr rr rr@{}}
\toprule
 & \multicolumn{2}{c}{SONIC} & \multicolumn{2}{c}{ScaleBFM} & \multicolumn{2}{c}{HoloMotion} & \multicolumn{2}{c}{HGPT} & \multicolumn{2}{c}{SuperMimic*}\\
\cmidrule(lr){2-3}\cmidrule(lr){4-5}\cmidrule(lr){6-7}\cmidrule(lr){8-9}\cmidrule(lr){10-11}
Block or class & \ctl{T} & \ctl{R} & \ctl{T} & \ctl{R} & \ctl{T} & \ctl{R} & \ctl{T} & \ctl{R} & \ctl{T} & \ctl{R}\\
\midrule
Hardware variations (9,808) & 63.8 & \textbf{78.4} & 62.9 & \textbf{80.3} & 74.1 & \textbf{89.9} & 76.5 & \textbf{90.0} & 60.4 & \textbf{80.4}\\
\quad Strength or gain scaling, from $t=0$ (3,944) & 65.1 & \textbf{81.8} & 64.7 & \textbf{83.0} & 72.9 & \textbf{90.6} & 77.9 & \textbf{91.5} & 61.5 & \textbf{82.7}\\
\quad Torque-limit derating (240) & \textbf{80.4} & \textbf{80.4} & 87.1 & \textbf{88.1} & \textbf{95.0} & \textbf{95.0} & \textbf{95.4} & 94.2 & \textbf{79.6} & 78.9\\
Disturbance (4,150) & 72.5 & \textbf{73.0} & 69.5 & \textbf{71.1} & 83.5 & \textbf{83.9} & 80.8 & \textbf{81.7} & 77.1 & \textbf{78.1}\\
Combined (1,280) & 30.9 & \textbf{44.8} & 24.5 & \textbf{46.8} & 44.5 & \textbf{58.9} & 46.7 & \textbf{64.9} & 26.2 & \textbf{56.6}\\
\bottomrule
\end{tabular*}
\end{table*}

\begin{table*}[t!]
\centering\papertablestyle\setlength{\tabcolsep}{3.5pt}
\caption{Success rate (\%) on all 30 hardware-variation families for original gains (\ctl{O}) and \retone (\ctl{R}), with scenario counts in parentheses.}
\label{tab:supp_families}
\begin{tabular*}{\textwidth}{@{\extracolsep{\fill}}l rr rr rr rr rr@{}}
\toprule
 & \multicolumn{2}{c}{SONIC} & \multicolumn{2}{c}{ScaleBFM} & \multicolumn{2}{c}{HoloMotion} & \multicolumn{2}{c}{HGPT} & \multicolumn{2}{c}{SuperMimic*}\\
\cmidrule(lr){2-3}\cmidrule(lr){4-5}\cmidrule(lr){6-7}\cmidrule(lr){8-9}\cmidrule(lr){10-11}
Family & \ctl{O} & \ctl{R} & \ctl{O} & \ctl{R} & \ctl{O} & \ctl{R} & \ctl{O} & \ctl{R} & \ctl{O} & \ctl{R}\\
\midrule
Weakened legs (700) & 60.7 & 72.9 & 22.9 & 78.0 & 70.6 & 85.6 & 68.7 & 87.4 & 43.9 & 72.3\\
Weakened left leg (360) & 71.1 & 82.7 & 29.2 & 86.0 & 74.2 & 90.9 & 76.4 & 94.4 & 52.2 & 80.8\\
Weakened right leg (180) & 63.9 & 76.7 & 22.2 & 83.7 & 67.2 & 93.5 & 78.3 & 94.3 & 50.0 & 82.4\\
Weakened hips (180) & 65.0 & 72.8 & 25.6 & 88.0 & 74.4 & 90.4 & 84.4 & 93.3 & 46.1 & 76.3\\
Weakened knees (180) & 68.3 & 92.8 & 72.8 & 90.4 & 70.0 & 95.9 & 93.3 & 99.8 & 70.6 & 95.2\\
Weakened ankles (180) & 96.1 & 93.0 & 25.6 & 89.4 & 100.0 & 100.0 & 99.4 & 100.0 & 94.4 & 99.6\\
Weakened arms (240) & 100.0 & 100.0 & 90.8 & 95.4 & 100.0 & 100.0 & 100.0 & 100.0 & 100.0 & 100.0\\
Weakened waist (240) & 97.5 & 98.9 & 75.4 & 90.6 & 97.9 & 99.6 & 97.5 & 99.7 & 98.3 & 100.0\\
Weakened actuators, all joints (700) & 61.6 & 73.1 & 20.6 & 74.5 & 70.6 & 86.3 & 69.2 & 88.4 & 43.7 & 73.3\\
Fault, both legs (500) & 50.2 & 66.3 & 20.6 & 72.6 & 61.6 & 82.9 & 60.9 & 83.8 & 36.4 & 67.5\\
Fault, left leg (300) & 68.3 & 78.0 & 39.0 & 86.3 & 70.8 & 89.6 & 73.0 & 92.8 & 49.3 & 79.9\\
Fault, right leg (180) & 62.8 & 78.9 & 32.2 & 89.8 & 70.6 & 91.1 & 81.1 & 92.0 & 55.6 & 86.3\\
Fault, ankles (180) & 97.8 & 93.7 & 40.6 & 93.9 & 100.0 & 100.0 & 100.0 & 100.0 & 98.9 & 100.0\\
Drift, legs (500) & 38.4 & 59.9 & 10.4 & 68.0 & 51.9 & 75.2 & 50.8 & 74.3 & 21.2 & 61.1\\
Drift, all joints (300) & 41.7 & 57.7 & 11.0 & 63.3 & 54.7 & 75.1 & 50.7 & 78.7 & 22.3 & 62.7\\
Lowered drive gains (600) & 40.5 & 80.0 & 1.7 & 79.8 & 46.5 & 86.6 & 39.0 & 82.6 & 17.5 & 80.7\\
Raised drive gains (300) & 61.0 & 100.0 & 94.0 & 96.7 & 97.3 & 100.0 & 100.0 & 100.0 & 91.3 & 100.0\\
Friction, legs (300) & 90.6 & 99.1 & 40.0 & 88.1 & 93.2 & 100.0 & 83.7 & 99.8 & 69.0 & 98.1\\
Friction, all joints (300) & 88.6 & 96.9 & 40.3 & 88.1 & 92.9 & 99.4 & 73.7 & 98.9 & 64.3 & 97.6\\
Added mass and inertia (300) & 84.6 & 93.9 & 25.3 & 96.0 & 95.7 & 99.0 & 86.3 & 97.4 & 43.3 & 90.6\\
Torque-limit derating (240) & 81.4 & 80.4 & 74.3 & 88.1 & 97.2 & 95.0 & 93.8 & 94.2 & 77.5 & 78.9\\
Command delay (400) & 61.8 & 68.0 & 60.0 & 68.8 & 84.7 & 99.0 & 90.1 & 91.1 & 82.8 & 88.9\\
Robot instances (1,800) & 58.4 & 76.2 & 22.1 & 76.8 & 67.6 & 87.8 & 62.8 & 88.3 & 40.6 & 76.5\\
Weakened legs + friction (120) & 43.9 & 78.1 & 1.9 & 84.2 & 50.0 & 95.6 & 48.6 & 94.2 & 20.8 & 76.4\\
Weakened legs + delay (120) & 57.5 & 74.7 & 8.3 & 79.7 & 83.3 & 95.3 & 86.7 & 95.8 & 40.8 & 80.3\\
Added mass + weakened legs (120) & 40.0 & 51.1 & 0.8 & 62.8 & 45.6 & 78.6 & 46.7 & 77.5 & 11.7 & 55.3\\
Lowered drive gains + friction (120) & 41.7 & 92.8 & 0.0 & 90.8 & 46.7 & 97.8 & 30.0 & 91.7 & 0.0 & 93.6\\
Weakened legs, external motions (84) & 36.9 & 54.0 & 10.7 & 57.1 & 51.2 & 71.0 & 46.4 & 76.6 & 26.2 & 60.7\\
Leg faults, external motions (56) & 44.6 & 56.5 & 16.1 & 66.1 & 53.6 & 81.0 & 48.2 & 85.1 & 30.4 & 75.6\\
Delay, external motions (28) & 92.9 & 91.7 & 71.4 & 66.7 & 100.0 & 100.0 & 100.0 & 98.8 & 100.0 & 91.7\\
\bottomrule
\end{tabular*}
\end{table*}

\subsection{Fixed Gain Tables}\label{app:fixed_tables}

We chose \ctl{F} from the four candidates in \cref{tab:supp_fixed_kappa} after examining all three metrics on the test set (\cref{app:baselines}). Relative to \ctl{F}, the next lower $\kappa$ reduced success on every tracker by up to 9.9\ppt. The next higher $\kappa$ raised jerk by 29--56\% and changed success by $-0.6$ to $+2.5\ppt$. On each tracker, \retone achieved higher success and lower keypoint error and jerk than all four tables.

In the separate one-seed sweep of 21 tables (\cref{fig:tradeoff_main}), \retone reached 74.5--85.0\% on the 600 scenarios with lowered drive gains and 68.0--98.5\% on the 400 delay scenarios in $\Dfour$. The privileged reference, which compensates without gain bounds or a delay cap, attained 97.5--100.0\% with lowered drive gains but 48.5--80.8\% under delay.

\begin{table}[t!]
\centering\papertablestyle\setlength{\tabcolsep}{3pt}
\caption{Success rate (\%), keypoint error (mm), and mean joint jerk (rad/s$^3$) over all 15,238 scenarios per tracker for whole-body fixed-gain tables $K_p=\kappa K_{\mathrm{orig}}$, $K_d=\sqrt\kappa\,D_{\mathrm{orig}}$, and \retone. \ctl{O} denotes original gains, \ctl{F} the selected fixed table, and \ctl{R} \retone.}
\label{tab:supp_fixed_kappa}
\begin{tabular*}{\columnwidth}{@{\extracolsep{\fill}}llrrr@{}}
\toprule
Tracker & Gains & Success rate & Error & Jerk\\
\midrule
SONIC & $\kappa=1.0$ (O) & 61.4 & 28.4 & 734\\
 & $\kappa=1.5$ (F) & 66.4 & 26.4 & 1050\\
 & $\kappa=2.0$ & 67.2 & 27.6 & 1516\\
 & $\kappa=2.5$ & 65.6 & 29.4 & 2178\\
 & \retone (R) & 74.1 & 23.1 & 642\\
\addlinespace[2pt]
ScaleBFM & $\kappa=1.0$ (O) & 33.2 & 37.9 & 710\\
 & $\kappa=1.5$ & 58.1 & 29.6 & 790\\
 & $\kappa=2.0$ (F) & 64.8 & 28.0 & 1003\\
 & $\kappa=2.5$ & 67.3 & 28.4 & 1296\\
 & \retone (R) & 75.0 & 25.5 & 656\\
\addlinespace[2pt]
HoloMotion & $\kappa=1.0$ (O) & 70.6 & 28.2 & 764\\
 & $\kappa=1.5$ (F) & 78.0 & 25.7 & 1262\\
 & $\kappa=2.0$ & 78.9 & 27.1 & 1967\\
 & $\kappa=2.5$ & 78.3 & 29.2 & 2951\\
 & \retone (R) & 85.6 & 20.8 & 699\\
\addlinespace[2pt]
HGPT & $\kappa=1.0$ (O) & 68.6 & 22.5 & 467\\
 & $\kappa=1.5$ (F) & 78.5 & 19.6 & 595\\
 & $\kappa=2.0$ & 79.4 & 20.0 & 880\\
 & $\kappa=2.5$ & 79.0 & 21.2 & 1210\\
 & \retone (R) & 85.6 & 17.9 & 404\\
\addlinespace[2pt]
SuperMimic* & $\kappa=1.0$ (O) & 50.8 & 35.8 & 1104\\
 & $\kappa=1.5$ & 64.9 & 27.9 & 1494\\
 & $\kappa=2.0$ (F) & 68.3 & 28.3 & 2274\\
 & $\kappa=2.5$ & 67.7 & 31.4 & 3449\\
 & \retone (R) & 77.7 & 22.3 & 981\\
\bottomrule
\end{tabular*}
\end{table}

\subsection{External Loads}\label{app:load_results}

\Cref{tab:supp_load_aggregates} separates gravity loads, applied forces, and noise and drops. It also includes the backpack condition with weakened legs. Because a pure load leaves the hardware nominal ($\delta(\theta)=0$), the tone layer alone accounted for most of the gain: across the seven gravity-load families, \ctl{T} gained 5.5--27.7\ppt over \ctl{O} and 3.3--7.2\ppt over \ctl{F}. Adding the restoration network added 0.6--2.5\ppt to \ctl{T} on pure loads and 7.2--34.5\ppt when a backpack coincided with weakened legs. Under this combination, \retone surpassed both \ctl{O} and \ctl{F} on every tracker.

\begin{table}[t!]
\centering\papertablestyle\setlength{\tabcolsep}{2.0pt}
\caption{Success rate (\%) on parts of the disturbance block and on weakened legs combined with a backpack (counts in parentheses). Bold marks the best of original gains (\ctl{O}), tuned fixed gains (\ctl{F}), and \retone (\ctl{R}).}
\label{tab:supp_load_aggregates}
\begin{tabular*}{\columnwidth}{@{\extracolsep{\fill}}llrrr@{}}
\toprule
Tracker & Population (scenarios) & \ctl{O} & \ctl{F} & \ctl{R}\\
\midrule
SONIC & Gravity loads (2,950) & 67.2 & 69.4 & \textbf{73.5}\\
 & Three force families (800) & 63.6 & 64.2 & \textbf{66.8}\\
 & \quad Brief pushes (250) & 51.2 & 52.0 & \textbf{53.5}\\
 & Noise and drops (400) & 79.0 & 76.8 & \textbf{81.8}\\
 & Weakened legs + backpack (360) & 27.2 & 34.2 & \textbf{37.8}\\
\addlinespace[2pt]
ScaleBFM & Gravity loads (2,950) & 45.3 & 69.0 & \textbf{75.5}\\
 & Three force families (800) & 44.8 & 48.2 & \textbf{54.3}\\
 & \quad Brief pushes (250) & 32.4 & 33.2 & \textbf{41.3}\\
 & Noise and drops (400) & 61.2 & 66.5 & \textbf{72.5}\\
 & Weakened legs + backpack (360) & 0.0 & 42.2 & \textbf{44.4}\\
\addlinespace[2pt]
HoloMotion & Gravity loads (2,950) & 73.6 & 77.5 & \textbf{83.6}\\
 & Three force families (800) & 78.9 & 79.1 & \textbf{84.8}\\
 & \quad Brief pushes (250) & 71.2 & 74.4 & \textbf{75.1}\\
 & Noise and drops (400) & 79.0 & 77.8 & \textbf{84.1}\\
 & Weakened legs + backpack (360) & 38.1 & 40.0 & \textbf{46.9}\\
\addlinespace[2pt]
HGPT & Gravity loads (2,950) & 71.0 & 76.3 & \textbf{81.8}\\
 & Three force families (800) & 74.5 & 74.6 & \textbf{79.0}\\
 & \quad Brief pushes (250) & 63.2 & 64.8 & \textbf{66.4}\\
 & Noise and drops (400) & 84.0 & 83.0 & \textbf{86.2}\\
 & Weakened legs + backpack (360) & 39.7 & 55.0 & \textbf{60.9}\\
\addlinespace[2pt]
SuperMimic* & Gravity loads (2,950) & 59.6 & 67.5 & \textbf{75.9}\\
 & Three force families (800) & 76.0 & 73.8 & \textbf{81.4}\\
 & \quad Brief pushes (250) & 70.0 & 71.2 & \textbf{73.2}\\
 & Noise and drops (400) & 84.2 & 79.2 & \textbf{87.5}\\
 & Weakened legs + backpack (360) & 1.7 & 43.6 & \textbf{45.9}\\
\bottomrule
\end{tabular*}
\end{table}

\subsection{Delivered Stiffness and Delay Diagnostics}\label{app:deliv_stiffness}

\Cref{fig:collapse}a uses 1,112 episodes per tracker (1,111 for ScaleBFM under \ctl{T}) with a strength or gain change and recorded commands. We included joints with $\rho_j k_{s,j}<0.97$. For each, $\kappa_{\mathrm{ref},j}$ is the geometric mean of the tone layer's desired stiffness multiplier over 16 nominal windows. This fixed reference replaces the instantaneous $\kv$ in the diagnostic.

We took the geometric mean of $H_j=3\rho_j k_{s,j}/\kappa_{\mathrm{ref},j}$ over affected joints to obtain episode headroom $H$. We averaged $R_j=\rho_j k_{s,j}\kappa_j/\kappa_{\mathrm{ref},j}$ geometrically over those joints and executed steps after onset to obtain $R$. We then evaluated $\Rs(H)$ from \cref{eq:curve}. This is an episode-level reference. Because clipping is nonlinear, averaging the individual $\Rs(H_j)$ can give a different value.

The mean absolute log-distance $D=\operatorname{mean}|\log_2 R-\log_2\Rs(H)|$ fell by 56--67\% from \ctl{T} to \retone. The corresponding fold distance $2^D$ fell from 1.80--1.84 to 1.22--1.30. In 84--91\% of \retone episodes, $R$ was within a factor of 1.5 of $\Rs(H)$. The delay diagnostic in \cref{fig:collapse}b used 16 scenarios per delay and the same unperturbed reference.

\subsection{Mid-Motion Fault Response and Localization}\label{app:diag_timing}

\begin{figure}[t]
\centering
\includegraphics[width=\columnwidth]{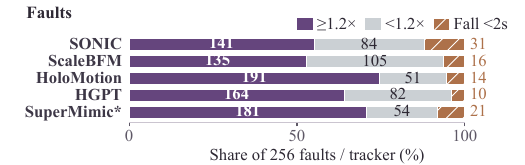}
\caption{Outcomes across 256 mid-motion faults per tracker (complementing \cref{fig:fault}). Bars separate falls within 2\,s from episodes lasting at least 2\,s whose stiffness rise reaches or stays below the $1.2$-fold threshold.}
\label{fig:fault_counts}
\end{figure}

\Cref{fig:fault_counts} complements \cref{fig:fault} with counts over 256 mid-motion faults per tracker. An episode counts as a sustained response if it lasts at least 2\,s after the fault and its mean commanded log-stiffness on the affected joints rises by at least $\log1.2$ from the 0.5\,s before the fault to the interval 1--2\,s after it. In these episodes, 90\% of the rise is reached after a median of 0.70, 0.78, 0.56, 0.56, and 0.66\,s on SONIC, ScaleBFM, HoloMotion, HGPT, and SuperMimic*. The response was localized. Log-stiffness rose by 0.2--0.4 more on affected than on unaffected joints (\cref{tab:supp_localization}).

\begin{table}[t!]
\centering\papertablestyle\setlength{\tabcolsep}{2.5pt}
\caption{Localization of the response to mid-motion faults: mean change in commanded log-stiffness (from 0.5\,s before onset to 1--2\,s after) on affected and unaffected joints, and their paired difference with its 95\% confidence interval (values rounded to one decimal place). The second column gives the number of episodes lasting at least 2\,s after the fault, out of 256.}
\label{tab:supp_localization}
\begin{tabular*}{\columnwidth}{@{\extracolsep{\fill}}lrrrr@{}}
\toprule
Tracker & Avail./all & Aff. & Unaff. & Diff. [95\% CI]\\
\midrule
SONIC & 225/256 & 0.4 & 0.2 & 0.2 [0.2, 0.3]\\
ScaleBFM & 240/256 & 0.3 & 0.1 & 0.2 [0.2, 0.2]\\
HoloMotion & 242/256 & 0.5 & 0.3 & 0.3 [0.2, 0.3]\\
HGPT & 246/256 & 0.5 & 0.2 & 0.3 [0.2, 0.3]\\
SuperMimic* & 235/256 & 0.5 & 0.2 & 0.4 [0.3, 0.4]\\
\bottomrule
\end{tabular*}
\end{table}

\subsection{Ablations}\label{app:comp_ablations}

\begin{figure}[t]
\centering
\includegraphics[width=\columnwidth]{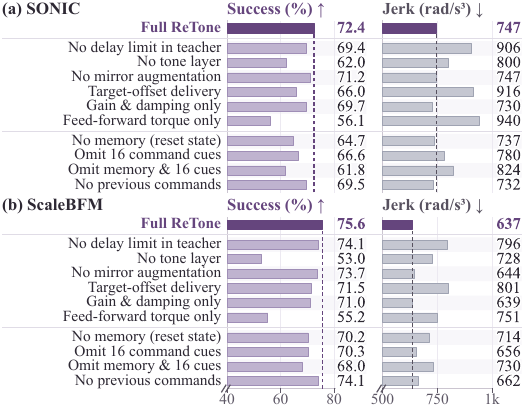}
\caption{All ablations on the 2,200-scenario hardware-variation subset $\Dfour$ (\cref{app:bench_scenarios}), averaged over three independently trained models. Compared with \cref{fig:matched}, this figure adds variants without mirror augmentation and without previous commands. The axes start at 40\% and 500\,rad/s$^3$.}
\label{fig:matched_full}
\end{figure}

\Cref{fig:matched_full} reports means over three independently trained models for SONIC and ScaleBFM, in that order. For each single-channel variant we disabled the other output at inference. We trained the remaining variants from scratch with the full budget.

Relative to full \retone (72.4\% and 75.6\%), omitting mirror augmentation cost 1.2 and 1.9\ppt. Removing only the three previous-command features per joint ($u_{k-1}$ and $p_{k-1}$; \cref{tab:input_features}) cost 2.9 and 1.5\ppt. Removing the tone layer cost 10.4 and 22.7\ppt, with the larger loss on ScaleBFM, whose original gains are low. Removing both memory and all 16 command-referenced features cost 10.7 and 7.6\ppt. This last variant still read the two estimated foot-force magnitudes among the global features (\cref{app:sensing}).

\subsection{Reference Methods}\label{app:magnitudes}

\Cref{tab:supp_magnitudes} compares \retone with the reference methods of \cref{sec:bench_comparators,app:baselines} on $\Dfour$. Online strength identification (RLS) reached 56.9\% on SONIC and 53.6\% on ScaleBFM, and reinforcement learning on the same interface (PPO) reached 52.6\% and 49.2\%, close to the tone layer alone (53.2\% and 48.4\%). The privileged reference reached 77.2\% and 78.1\%, and the privileged teacher 79.4\% and 81.7\%.

\begin{table}[t!]
\centering\papertablestyle\setlength{\tabcolsep}{2.3pt}
\caption{Reference methods on $\Dfour$ (2,200 scenarios per tracker): success rate (\%), mean fraction of the episode completed (\%), keypoint error (mm), and joint jerk (rad/s$^3$). For \retone, success is the three-model mean matching \cref{fig:matched_full}, and completion, error, and jerk follow the D1 reference evaluation of \cref{tab:deploy_levels}.}
\label{tab:supp_magnitudes}
\begin{tabular*}{\columnwidth}{@{\extracolsep{\fill}}llrrrr@{}}
\toprule
Tracker & Method & Succ. & Comp. & Error & Jerk\\
\midrule
SONIC & Original & 53.0 & 64.8 & 33.4 & 848.3\\
 & Tuned fixed & 61.3 & 71.8 & 29.8 & 1218.6\\
 & Tone layer & 53.2 & 64.6 & 33.4 & 870.8\\
 & Privileged teacher & 79.4 & 86.8 & 22.2 & 716.2\\
 & RLS & 56.9 & 67.0 & 29.3 & 1140.2\\
 & RLS + cap & 56.7 & 67.1 & 29.8 & 1074.9\\
 & Privileged reference & 77.2 & 84.5 & 21.2 & 778.1\\
 & \retone & 72.4 & 80.1 & 26.1 & 746.8\\
 & PPO & 52.6 & 64.3 & 32.6 & 906.0\\
\midrule
ScaleBFM & Original & 23.3 & 44.0 & 40.8 & 726.7\\
 & Tuned fixed & 54.8 & 67.9 & 31.9 & 1205.2\\
 & Tone layer & 48.4 & 63.2 & 33.5 & 691.9\\
 & Privileged teacher & 81.7 & 90.6 & 23.9 & 640.5\\
 & RLS & 53.6 & 66.7 & 31.3 & 894.6\\
 & RLS + cap & 55.9 & 69.2 & 30.9 & 757.8\\
 & Privileged reference & 78.1 & 87.9 & 24.1 & 706.8\\
 & \retone & 75.6 & 84.1 & 26.7 & 636.7\\
 & PPO & 49.2 & 63.8 & 33.2 & 702.8\\
\bottomrule
\end{tabular*}
\end{table}

\begin{table*}[!tp]
\centering\papertablestyle\renewcommand{\arraystretch}{0.96}\setlength{\tabcolsep}{2.4pt}
\caption{Comparison with 50\,Hz re-implementations of ResMimic~\citep{resmimic} (Res.) and TAM~\citep{son2026tam} against original gains (\ctl{O}) and \retone (\ctl{R}) across all 15,238 scenarios per tracker. We report success rate (\%) by block and by class of hardware variation (scenario counts in parentheses) and all-scenario keypoint error (mm). Bold marks the best within each tracker or five-tracker mean.}
\label{tab:supp_ext_surv}
\begin{tabular*}{\textwidth}{@{\extracolsep{\fill}}l rrrr rrrr rrrr@{}}
\toprule
 & \multicolumn{4}{c}{SONIC} & \multicolumn{4}{c}{ScaleBFM} & \multicolumn{4}{c}{HoloMotion}\\
\cmidrule(lr){2-5}\cmidrule(lr){6-9}\cmidrule(lr){10-13}
Block or class & \ctl{O} & Res. & TAM & \ctl{R} & \ctl{O} & Res. & TAM & \ctl{R} & \ctl{O} & Res. & TAM & \ctl{R}\\
\midrule
Hardware variations (9,808) & 63.1 & 63.1 & 70.9 & \textbf{78.4} & 30.4 & 30.9 & 59.3 & \textbf{80.3} & 72.6 & 72.4 & 84.4 & \textbf{89.9}\\
\quad Strength or gain scaling, from $t=0$ (3,944) & 65.2 & 65.4 & 72.8 & \textbf{81.8} & 34.8 & 35.3 & 65.9 & \textbf{83.0} & 73.7 & 73.4 & 85.8 & \textbf{90.6}\\
\quad Strength faults or drift, mid-motion (2,016) & 53.9 & 53.8 & 63.1 & \textbf{68.5} & 22.1 & 22.1 & 51.2 & \textbf{75.4} & 63.5 & 63.4 & 77.6 & \textbf{83.0}\\
\quad Robot instances (1,800) & 58.4 & 58.4 & 70.0 & \textbf{76.2} & 22.1 & 22.8 & 51.2 & \textbf{76.8} & 67.6 & 67.3 & 81.1 & \textbf{87.8}\\
\quad Two-factor combinations (480) & 45.8 & 45.2 & 60.0 & \textbf{74.2} & 2.8 & 2.3 & 43.5 & \textbf{79.4} & 56.4 & 57.1 & 82.1 & \textbf{91.8}\\
\quad Friction and link mass (900) & 87.9 & 88.7 & 91.3 & \textbf{96.6} & 35.2 & 36.8 & 68.7 & \textbf{90.7} & 93.9 & 94.2 & 99.4 & \textbf{99.5}\\
\quad Command delay (428) & 63.8 & 62.1 & 57.2 & \textbf{69.5} & 60.7 & 61.4 & 59.1 & \textbf{68.7} & 85.7 & 85.3 & 81.8 & \textbf{99.1}\\
\quad Torque-limit derating (240) & 81.4 & \textbf{81.7} & 80.8 & 80.4 & 74.3 & 73.3 & 77.5 & \textbf{88.1} & \textbf{97.2} & 95.4 & 95.8 & 95.0\\
\midrule
Disturbance (4,150) & 67.6 & 70.6 & 70.8 & \textbf{73.0} & 46.7 & 47.3 & 54.3 & \textbf{71.1} & 75.1 & 80.6 & 80.4 & \textbf{83.9}\\
Combined (1,280) & 27.9 & 28.9 & 38.0 & \textbf{44.8} & 10.9 & 10.5 & 31.2 & \textbf{46.8} & 41.2 & 41.9 & 52.0 & \textbf{58.9}\\
\midrule
All scenarios: success (\%) $\uparrow$ & 61.4 & 62.3 & 68.1 & \textbf{74.1} & 33.2 & 33.6 & 55.6 & \textbf{75.0} & 70.6 & 72.1 & 80.6 & \textbf{85.6}\\
All scenarios: error (mm) $\downarrow$ & 28.4 & 27.9 & 25.0 & \textbf{23.1} & 37.9 & 37.6 & 30.7 & \textbf{25.5} & 28.2 & 27.2 & 24.5 & \textbf{20.8}\\
\midrule
 & \multicolumn{4}{c}{HGPT} & \multicolumn{4}{c}{SuperMimic*} & \multicolumn{4}{c}{Five-tracker mean}\\
\cmidrule(lr){2-5}\cmidrule(lr){6-9}\cmidrule(lr){10-13}
Block or class & \ctl{O} & Res. & TAM & \ctl{R} & \ctl{O} & Res. & TAM & \ctl{R} & \ctl{O} & Res. & TAM & \ctl{R}\\
\midrule
Hardware variations (9,808) & 70.8 & 71.0 & 81.9 & \textbf{90.0} & 49.3 & 50.4 & 68.1 & \textbf{80.4} & 57.2 & 57.6 & 72.9 & \textbf{83.8}\\
\quad Strength or gain scaling, from $t=0$ (3,944) & 74.2 & 74.4 & 83.1 & \textbf{91.5} & 54.5 & 55.6 & 74.3 & \textbf{82.7} & 60.5 & 60.8 & 76.4 & \textbf{85.9}\\
\quad Strength faults or drift, mid-motion (2,016) & 63.6 & 64.5 & 75.7 & \textbf{84.2} & 39.6 & 39.8 & 59.4 & \textbf{71.9} & 48.5 & 48.7 & 65.4 & \textbf{76.6}\\
\quad Robot instances (1,800) & 62.8 & 63.2 & 80.8 & \textbf{88.3} & 40.6 & 41.4 & 59.6 & \textbf{76.5} & 50.3 & 50.6 & 68.5 & \textbf{81.1}\\
\quad Two-factor combinations (480) & 53.0 & 53.1 & 73.3 & \textbf{89.8} & 18.3 & 22.1 & 52.7 & \textbf{76.4} & 35.3 & 36.0 & 62.3 & \textbf{82.3}\\
\quad Friction and link mass (900) & 81.2 & 81.3 & 94.3 & \textbf{98.7} & 58.9 & 62.2 & 77.9 & \textbf{95.4} & 71.4 & 72.6 & 86.3 & \textbf{96.2}\\
\quad Command delay (428) & 90.7 & 88.1 & 81.3 & \textbf{91.6} & 83.9 & 83.9 & 78.7 & \textbf{89.1} & 77.0 & 76.2 & 71.6 & \textbf{83.6}\\
\quad Torque-limit derating (240) & 93.8 & 93.8 & \textbf{94.6} & 94.2 & 77.5 & 76.2 & 78.8 & \textbf{78.9} & 84.8 & 84.1 & 85.5 & \textbf{87.3}\\
\midrule
Disturbance (4,150) & 72.9 & 75.4 & 76.9 & \textbf{81.7} & 65.1 & 69.1 & 70.7 & \textbf{78.1} & 65.5 & 68.6 & 70.6 & \textbf{77.6}\\
Combined (1,280) & 37.7 & 37.9 & 51.3 & \textbf{64.9} & 16.5 & 17.7 & 39.1 & \textbf{56.6} & 26.8 & 27.4 & 42.3 & \textbf{54.4}\\
\midrule
All scenarios: success (\%) $\uparrow$ & 68.6 & 69.4 & 78.0 & \textbf{85.6} & 50.8 & 52.8 & 66.4 & \textbf{77.7} & 56.9 & 58.0 & 69.7 & \textbf{79.6}\\
All scenarios: error (mm) $\downarrow$ & 22.5 & 22.5 & 19.5 & \textbf{17.9} & 35.8 & 34.5 & 27.5 & \textbf{22.3} & 30.6 & 29.9 & 25.5 & \textbf{21.9}\\
\bottomrule
\end{tabular*}
\end{table*}

\subsection{ResMimic and TAM}\label{app:external}

\Cref{tab:supp_ext_surv} expands \cref{tab:external_main} by block and class. Over all 15,238 scenarios, \retone led both residual adapters in success, keypoint error, and jerk on every tracker. Its mean success exceeded TAM by 9.9\ppt and ResMimic by 21.6\ppt. Mean jerk was 22.1\% and 15.5\% lower, respectively. Mean keypoint error fell to 21.9\,mm from 25.5\,mm for TAM and 29.9\,mm for ResMimic.

Command delay exposed a limitation of a held torque offset. Under delay TAM trailed \ctl{O} by 1.6--9.4\ppt across the five trackers. The offset can shift torque at the update instant, but it leaves the unsaturated PD slopes unchanged until the next update (\cref{app:mask_proof}), so it cannot lower delivered stiffness or raise damping under delay (\cref{app:delay_proof}).

\subsection{Sensor Levels and Added Delay}\label{app:sensor_robust}

We tested \ctl{T} and \retone on the same 2,200 scenarios in $\Dfour$ at each of three sensor levels (\cref{tab:sensor_specification}). \Cref{tab:deploy_levels} uses one seed per scenario. Its D1 row is therefore a separate comparison from the three-model ablations in \cref{fig:matched_full}.

At the held-out level D3, \retone stayed 6.8--22.2\ppt above \ctl{T}. To test timing sensitivity separately, we kept D1 sensing and added delay to every scenario, including those already delayed. Relative to D1, an extra 5\,ms lowered \retone's success by 0.3--2.9\ppt, and an extra 10\,ms lowered it by 1.3--7.3\ppt.

\begin{table*}[p]
\centering\papertablestyle\renewcommand{\arraystretch}{0.92}\setlength{\tabcolsep}{4pt}
\caption{Sensor levels and added command delay on $\Dfour$ (2,200 scenarios per condition, one seed per scenario) for the tone layer (\ctl{T}) and \retone (\ctl{R}). We report success rate (\%), completion (\%), keypoint error (mm), and joint jerk (rad/s$^3$).}
\label{tab:deploy_levels}
\begin{tabular*}{\textwidth}{@{\extracolsep{\fill}}ll rr rr rr rr@{}}
\toprule
 & & \multicolumn{2}{c}{Success rate} & \multicolumn{2}{c}{Completion} & \multicolumn{2}{c}{Error} & \multicolumn{2}{c}{Jerk}\\
\cmidrule(lr){3-4}\cmidrule(lr){5-6}\cmidrule(lr){7-8}\cmidrule(l){9-10}
Tracker & Condition & \ctl{T} & \ctl{R} & \ctl{T} & \ctl{R} & \ctl{T} & \ctl{R} & \ctl{T} & \ctl{R}\\
\midrule
SONIC & D1 & 53.2 & 71.2 & 64.6 & 80.1 & 33.4 & 26.1 & 870.8 & 746.8\\
 & D2 & 52.5 & 71.8 & 64.3 & 80.1 & 33.5 & 26.1 & 887.3 & 762.7\\
 & D3 & 53.0 & 59.8 & 64.3 & 71.6 & 33.6 & 31.3 & 945.8 & 796.4\\
 & D1 + 5\,ms & 51.9 & 68.5 & 62.7 & 77.5 & 33.9 & 27.0 & 879.1 & 716.4\\
 & D1 + 10\,ms & 49.1 & 63.9 & 60.5 & 73.6 & 34.3 & 28.5 & 1025.1 & 803.8\\
\addlinespace[2pt]
ScaleBFM & D1 & 48.4 & 74.0 & 63.2 & 84.1 & 33.5 & 26.7 & 691.9 & 636.7\\
 & D2 & 47.9 & 73.1 & 63.2 & 83.8 & 33.6 & 26.9 & 725.3 & 676.9\\
 & D3 & 45.3 & 66.6 & 61.5 & 78.8 & 34.3 & 29.2 & 839.5 & 759.5\\
 & D1 + 5\,ms & 46.3 & 71.1 & 61.9 & 82.7 & 34.2 & 27.5 & 712.2 & 653.5\\
 & D1 + 10\,ms & 44.4 & 68.4 & 59.9 & 80.2 & 35.0 & 28.4 & 774.1 & 702.1\\
\addlinespace[2pt]
HoloMotion & D1 & 66.1 & 87.1 & 74.5 & 91.6 & 30.4 & 21.9 & 837.5 & 634.8\\
 & D2 & 65.5 & 87.3 & 74.4 & 91.5 & 30.5 & 22.0 & 917.5 & 756.4\\
 & D3 & 65.4 & 86.1 & 74.1 & 90.4 & 30.9 & 22.7 & 1151.3 & 1031.7\\
 & D1 + 5\,ms & 64.0 & 86.8 & 73.0 & 91.3 & 30.9 & 22.0 & 849.5 & 599.0\\
 & D1 + 10\,ms & 61.2 & 85.8 & 70.9 & 90.6 & 31.6 & 22.5 & 938.4 & 634.9\\
\addlinespace[2pt]
HGPT & D1 & 68.4 & 85.7 & 77.3 & 90.9 & 25.5 & 19.0 & 498.1 & 414.0\\
 & D2 & 68.9 & 85.1 & 77.3 & 90.7 & 25.5 & 19.1 & 503.1 & 423.9\\
 & D3 & 68.9 & 85.8 & 77.5 & 90.6 & 25.7 & 19.3 & 527.6 & 436.0\\
 & D1 + 5\,ms & 67.4 & 84.1 & 76.5 & 89.9 & 26.0 & 19.6 & 525.9 & 435.4\\
 & D1 + 10\,ms & 64.3 & 82.0 & 74.1 & 88.6 & 26.9 & 20.4 & 599.3 & 490.3\\
\addlinespace[2pt]
SuperMimic* & D1 & 51.5 & 77.1 & 63.3 & 84.9 & 36.3 & 23.6 & 1067.1 & 924.5\\
 & D2 & 50.8 & 77.3 & 63.1 & 85.0 & 36.4 & 23.6 & 1083.4 & 934.4\\
 & D3 & 51.2 & 73.4 & 63.1 & 81.5 & 36.3 & 26.1 & 1108.4 & 932.6\\
 & D1 + 5\,ms & 50.1 & 76.6 & 62.4 & 84.4 & 36.6 & 24.1 & 931.1 & 760.2\\
 & D1 + 10\,ms & 46.6 & 73.0 & 59.5 & 82.3 & 37.7 & 25.2 & 1027.6 & 778.8\\
\bottomrule
\end{tabular*}
\end{table*}

\newpage
\section{Recorded Simulation Sequences}\label{app:visualizations}

\begin{figure*}[p]
\centering
\includegraphics[width=0.86\textwidth,keepaspectratio]{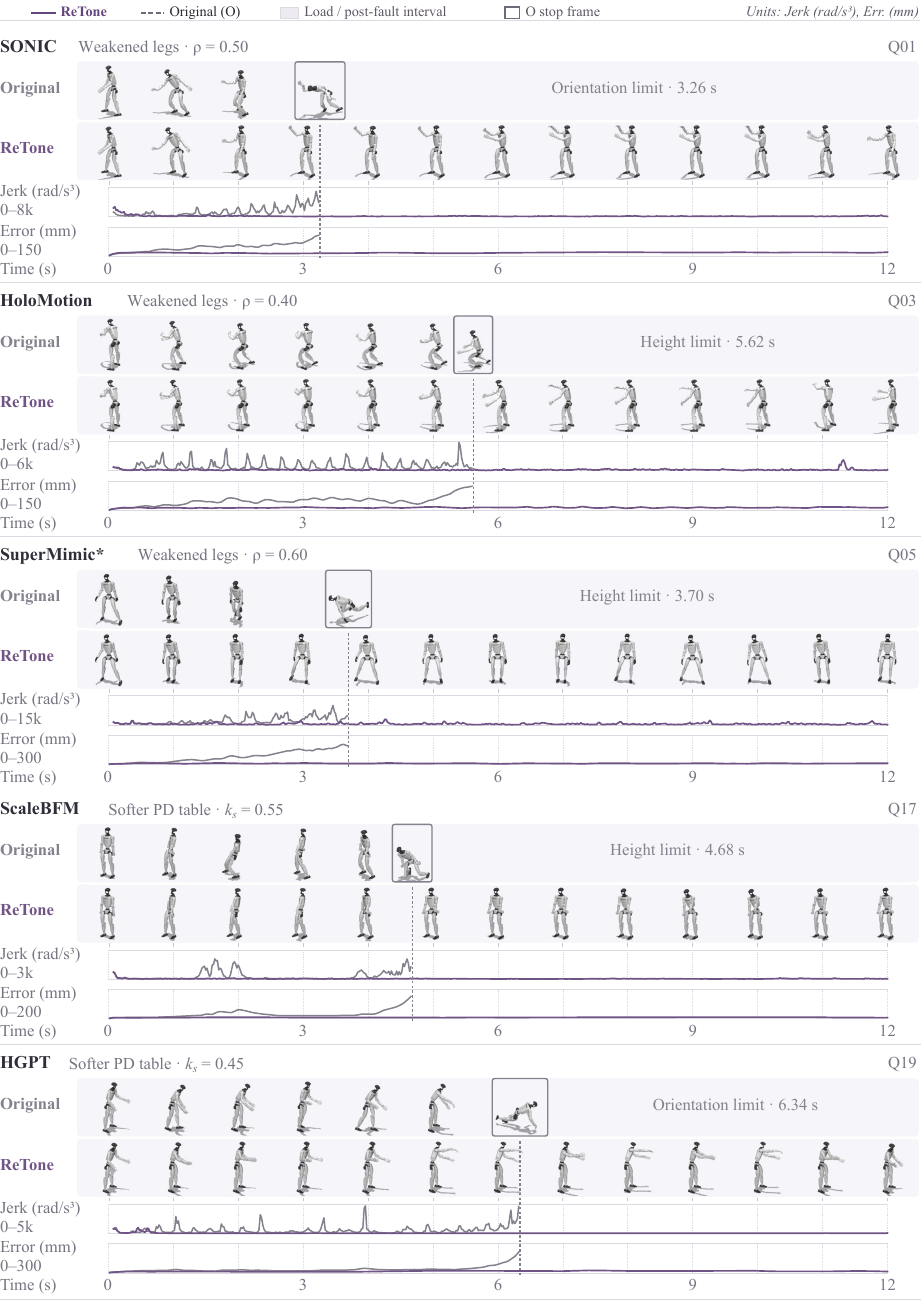}
\caption{Representative rollouts with a stiffness deficit from the start of the motion, one per tracker (identifiers refer to \cref{tab:visual_metrics}). The first three rows show weakened legs from $t=0$ (Q01, Q03, Q05). The last two show lowered drive gains with $k_s=0.55$ and $0.45$ (Q17 and Q19, respectively). With \retone all five trackers completed the full 12\,s with lower jerk and error.}
\label{fig:visual_stiff}
\end{figure*}

\begin{figure*}[p]
\centering
\includegraphics[width=0.86\textwidth,keepaspectratio]{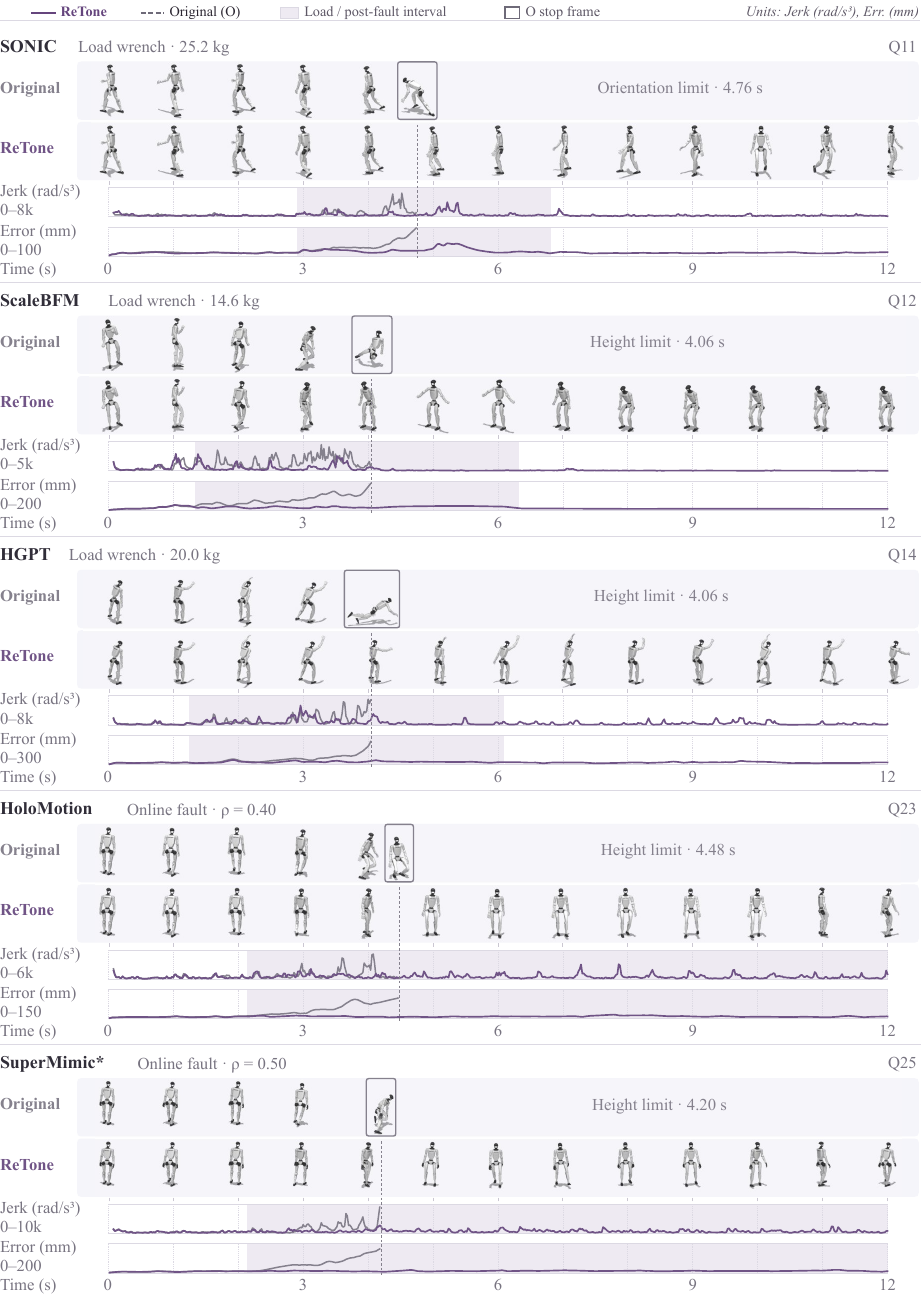}
\caption{Representative gravity-load and mid-motion fault rollouts across all five trackers (\cref{tab:visual_metrics}). Shading marks the wrist or torso load interval in the first three rows (Q11, Q12, Q14) and the period after a leg fault in the final two (Q23, Q25). \retone completed all five 12\,s motions with lower jerk and error while maintaining posture through each disturbance.}
\label{fig:visual_load_fault}
\end{figure*}

\begin{figure*}[p]
\centering
\includegraphics[width=0.86\textwidth,keepaspectratio]{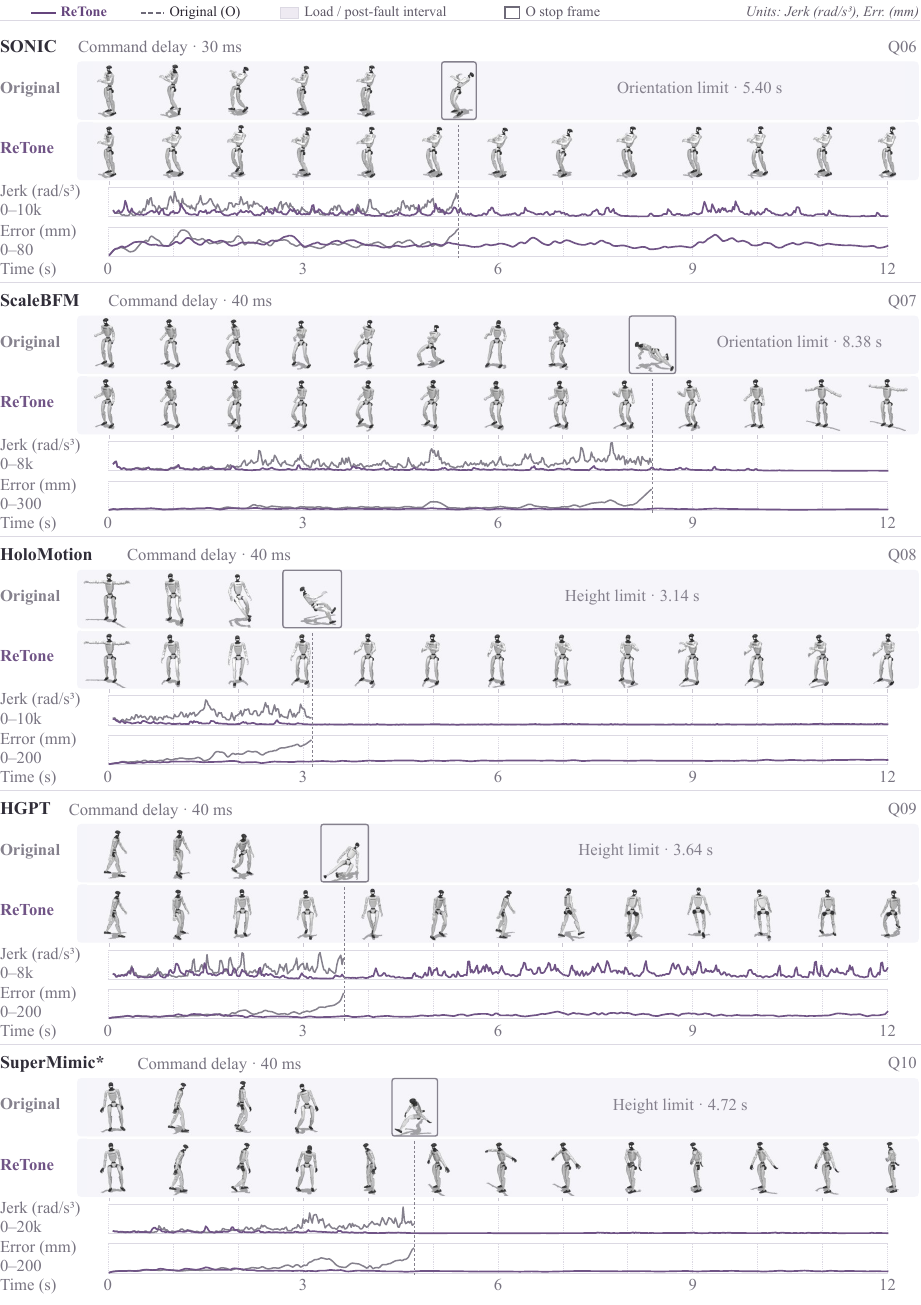}
\caption{Under 30--40\,ms of command delay, \retone completed all five 12\,s motions (Q06--Q10 in \cref{tab:visual_metrics}). Over each shared interval, \retone reduced jerk by a factor of 2.1--5.7 relative to the original gains.}
\label{fig:visual_latency}
\end{figure*}

We selected 25 illustrative pairs of rollouts, five per tracker, in which the original gains led to early termination between 3.1 and 8.5\,s (\cref{tab:visual_metrics}). The pairs illustrate three impedance demands: weakened legs and lowered drive gains reduce stiffness from the start, gravity loads and mid-motion faults require an online response during motion, and command delay limits the stiffness the robot can tolerate. \Cref{fig:visual_stiff,fig:visual_load_fault,fig:visual_latency} show 15 examples, one per tracker in each group.

We rendered the recorded 50\,Hz states in MuJoCo~3.3.7 at 0.02\,s, at integer seconds, and at the original-gain termination frame (boxed). The camera followed the root horizontally at a fixed angle and scale. We averaged jerk and keypoint error (\cref{app:stats}) only over the interval both runs covered. \retone had lower jerk and lower keypoint error in all 25 selected pairs.

\begin{table*}[p]
\centering\papertablestyle\setlength{\tabcolsep}{4pt}
\caption{Paired recordings under the original gains (O) and \retone (R). Here, $T_{\mathrm{O}}$ is the time to termination under the original gains. Joint jerk $J$ (rad/s$^3$) and keypoint error $E$ (mm) are means over the interval that both runs cover. Loads are gravity-equivalent masses, and lowered drive gains use $d_s=\sqrt{k_s}$.}
  \label{tab:visual_metrics}
  \begin{tabular*}{0.88\textwidth}{@{\extracolsep{\fill}}lllrrrrr@{}}
  \toprule
   & & & & \multicolumn{2}{c}{$J$} & \multicolumn{2}{c}{$E$}\\
  \cmidrule(lr){5-6}\cmidrule(lr){7-8}
  ID & Tracker & Perturbation & $T_{\mathrm{O}}$ (s) & O & R & O & R\\
  \midrule
  Q01 & SONIC & Legs: $\rho=0.50$ & 3.3 & 1366.2 & 270.0 & 46.4 & 16.2\\
  Q02 & ScaleBFM & Legs: $\rho=0.80$ & 3.6 & 553.4 & 113.1 & 48.2 & 15.3\\
  Q03 & HoloMotion & Legs: $\rho=0.40$ & 5.6 & 1021.1 & 197.6 & 48.4 & 13.5\\
  Q04 & HGPT & Legs: $\rho=0.40$ & 3.3 & 1174.7 & 230.0 & 34.4 & 13.2\\
  Q05 & SuperMimic* & Legs: $\rho=0.60$ & 3.7 & 2318.7 & 585.7 & 81.1 & 12.2\\
  \midrule
  Q06 & SONIC & Delay: 30\,ms & 5.4 & 2992.0 & 1366.5 & 36.3 & 34.6\\
  Q07 & ScaleBFM & Delay: 40\,ms & 8.4 & 1972.1 & 440.3 & 38.1 & 15.8\\
  Q08 & HoloMotion & Delay: 40\,ms & 3.1 & 3555.2 & 625.2 & 62.2 & 17.2\\
  Q09 & HGPT & Delay: 40\,ms & 3.6 & 2508.0 & 1186.3 & 37.2 & 17.5\\
  Q10 & SuperMimic* & Delay: 40\,ms & 4.7 & 3846.7 & 975.0 & 41.3 & 17.4\\
  \midrule
  Q11 & SONIC & Wrist load: 25.2\,kg & 4.8 & 735.5 & 443.6 & 21.4 & 13.9\\
  Q12 & ScaleBFM & Wrist load: 14.6\,kg & 4.1 & 1207.4 & 567.6 & 56.4 & 20.3\\
  Q13 & HoloMotion & Torso load: 18.5\,kg & 8.5 & 1766.0 & 1635.4 & 38.9 & 20.2\\
  Q14 & HGPT & Torso load: 20.0\,kg & 4.1 & 1076.7 & 791.6 & 44.9 & 24.6\\
  Q15 & SuperMimic* & Wrist load: 15.5\,kg & 3.8 & 840.4 & 158.1 & 41.1 & 22.0\\
  \midrule
  Q16 & SONIC & Lowered gains: $k_s=0.35$ & 3.4 & 665.0 & 164.7 & 57.8 & 10.6\\
  Q17 & ScaleBFM & Lowered gains: $k_s=0.55$ & 4.7 & 319.7 & 55.8 & 31.1 & 9.0\\
  Q18 & HoloMotion & Lowered gains: $k_s=0.35$ & 8.1 & 866.5 & 272.7 & 86.6 & 12.8\\
  Q19 & HGPT & Lowered gains: $k_s=0.45$ & 6.3 & 545.3 & 48.7 & 36.1 & 14.6\\
  Q20 & SuperMimic* & Lowered gains: $k_s=0.55$ & 4.2 & 2328.8 & 64.2 & 108.3 & 15.0\\
  \midrule
  Q21 & SONIC & Right-leg fault: $\rho=0.35$ & 5.9 & 675.7 & 193.0 & 31.3 & 25.5\\
  Q22 & ScaleBFM & Right-leg fault: $\rho=0.35$ & 4.6 & 332.2 & 104.8 & 29.0 & 16.7\\
  Q23 & HoloMotion & Both-leg fault: $\rho=0.40$ & 4.5 & 709.9 & 514.7 & 32.4 & 10.6\\
  Q24 & HGPT & Right-leg fault: $\rho=0.35$ & 8.4 & 762.4 & 471.2 & 27.3 & 20.3\\
  Q25 & SuperMimic* & Both-leg fault: $\rho=0.50$ & 4.2 & 1093.6 & 582.3 & 38.7 & 10.9\\
  \bottomrule
  \end{tabular*}
  \end{table*}

\clearpage

\section{Hardware Details and Recorded Sequences}\label{app:hardware}

\subsection{Platforms}\label{app:hw_system}

\parhead{Unitree G1}
SuperMimic* and SONIC ran with their simulation weights and settings. A laptop sent packets at 50\,Hz over Ethernet and received state feedback at 1\,kHz. The drives closed their own PD loops between packets (\cref{fig:architecture}).

\parhead{AgiBot X2 Ultra}
We ran the released MorphMimic tracker~\citep{yang2026morphmimic} unchanged at 50\,Hz on the AgiBot X2 Ultra (44.8\,kg deployment-model mass) through ROS\,2 and the manufacturer's hardware abstraction layer. The X2 experiments comprise three sessions: Session~1 (software-imposed strength sweeps and mid-motion faults, lowered gains, and a 1.5\,kg payload), Session~2 (payloads, delay, and gain sweeps), and Session~3 (the paired X2 trials of \cref{tab:hw_dec25}; \cref{app:hw_session3}). \retone adapted 29 of 31 joints, excluding the head. The calibrated endpoints $(\kappa_0,\kappa_{40})=(3.0,1.5)$ gave caps of 2.46, 2.06, 1.75, and 1.50 at 10, 20, 30, and 40\,ms (\cref{eq:cap}).

\parhead{Adapter}
Both robots used adapters trained entirely in simulation (\cref{sec:method}). Drive telemetry estimated $\tc=K_{t,\mathrm{nom}}i_q$ from the nominal torque constant and quadrature current~\citep{lee2023motors}. On the G1 it lagged the command by one step, as in simulation. Regression slopes of reported against commanded torque ranged from 0.94 to 1.03 across the 12 leg joints. Independent safeguards enforced $\kappa\le3.05$, $\sqrt\kappa\,\eta\le3.5$ and $|\tff|\le\tfrac12\tmax$. Across completed \retone runs, mean computation per motion step ranged from 5.77 to 7.50\,ms on the G1 and 2.56 to 2.94\,ms in X2 Sessions~1 and~2, with adapter computation averaging about 3.0 and 1.1\,ms, respectively.

\parhead{Motions}
The G1 used seven held-out 12\,s \bench motions (sway, cross-step squat, twist with lateral bend, arm swings, walk with a turn, deep bow and high reach). X2 Sessions~1 and~2 used held-out 8--12\,s motions (sway, walk with a turn, loop walk, deep squat, four dances including high kicks, two stretches and arm strokes with steps). Both robots wore slack safety ropes.

\subsection{How the Variations Were Applied}\label{app:hw_details}

We scaled drive PD gains by $(k_s,\sqrt{k_s})$ at the final setting and imposed delay by holding packets downstream of the tracker and adapter. The drives retained fresh encoder feedback. Across the G1 and X2 Sessions~1 and~2, delays were 10, 20, or 30\,ms (20\,ms on the X2). Persistent changes ramped in over 1\,s before motion. Mid-motion changes began at 3.0\,s (6.0\,s on the X2 walk). X2 Session~3 used an in-window ramp (\cref{app:hw_session3}). Payloads were 1.5 and 2\,kg water bottles (used singly or combined to 3.5\,kg) or a 5\,kg backpack.

\parhead{Software-imposed actuator weakening}
To impose actuator weakening and mid-motion faults in software on healthy motors, we multiplied drive PD gains and feed-forward torque by $\rho$ and divided reported torque by $\rho$. Below saturation, this reproduces \cref{eq:servo}, but it leaves the motors' torque capacity unchanged.

\subsection{Case Analyses}\label{app:hw_analysis}

We report geometric means over time and the indicated leg joints for commanded stiffness $\kappa$ and inferred unsaturated stiffness $\rho k_s\kappa$ (computed from logged gains below saturation), both relative to $K_0$. For mid-motion changes, we compare the interval before onset with the interval from 1\,s after onset to the end of the motion. Joint errors are RMS over the 29 body joints.

\begin{table*}[t!]
\centering\papertablestyle\setlength{\tabcolsep}{2.5pt}
\caption{X2 Ultra, Session~3. X30 uses leg gains at $k_s=0.50$, X36 and X18 use a 5\,kg backpack with leg $k_s=0.60$, and X47 uses all-joint $k_s=0.75$ with 20\,ms delay. Each trial lasted $T$ seconds. Shared-window comparisons cover $0\le t<T_{\mathrm{Original}}$, the duration of the original-gain run. Errors are in degrees relative to the reference. Leg stiffness is averaged geometrically over the 12 leg joints and time; peak $\kappa$ is the largest per-frame leg geometric mean, and inferred $\ke/K_0=\rho k_s\kappa$ estimates delivered stiffness relative to $K_0$ from logged gains below saturation. The last four columns decompose the \retone command after the ramp into tone request $\kv$ and filtered network factor $\kappa/\kv$.}
\label{tab:hw_dec25}
\begin{tabular*}{\textwidth}{@{\extracolsep{\fill}}lll rrrrrr rrr rrrr@{}}
\toprule
 & & & \multicolumn{6}{c}{Full motion window (ramp included)} & \multicolumn{3}{c}{Shared window} & \multicolumn{4}{c}{After ramp ($t\ge1$\,s)}\\
\cmidrule(lr){4-9}\cmidrule(lr){10-12}\cmidrule(l){13-16}
 & & & & \multicolumn{2}{c}{Tilt error} & \multicolumn{2}{c}{Command} & Inferred & \multicolumn{2}{c}{Tilt error} & Joint & Tone & Network & Command & Inferred\\
Motion & Controller & Outcome & $T$ (s) & Mean & Peak & $\kappa$ & Peak & $\ke/K_0$ & Mean & Peak & RMS & $\kv$ & $\kappa/\kv$ & $\kappa$ & $\ke/K_0$\\
\midrule
X30 & Original & Fall & 4.22 & 14.57 & 43.88 & 1.000 & 1.00 & 0.549 & 14.57 & 43.88 & 18.13 & -- & -- & -- & --\\
    & \retone & Complete & 10.32 & 4.27 & 14.96 & 2.026 & 2.98 & 1.053 & 3.03 & 11.19 & 12.29 & 1.289 & 1.683 & 2.169 & 1.085\\
\addlinespace[2pt]
X36 & Original & Fall & 2.48 & 8.96 & 30.17 & 1.000 & 1.00 & 0.672 & 8.96 & 30.17 & 13.03 & -- & -- & -- & --\\
    & \retone & Complete & 9.80 & 5.06 & 10.86 & 1.697 & 2.98 & 1.048 & 5.08 & 10.70 & 10.21 & 1.245 & 1.418 & 1.766 & 1.060\\
\addlinespace[2pt]
X18 & Original & Operator stop & 3.40 & 13.41 & 34.26 & 1.000 & 1.00 & 0.652 & 13.41 & 34.26 & 17.21 & -- & -- & -- & --\\
    & \retone & Complete & 8.40 & 6.07 & 15.79 & 1.393 & 2.01 & 0.865 & 4.58 & 8.34 & 10.03 & 1.123 & 1.279 & 1.436 & 0.862\\
\addlinespace[2pt]
X47 & Original & Fall & 4.18 & 17.53 & 45.52 & 1.000 & 1.00 & 0.778 & 17.53 & 45.52 & 13.42 & -- & -- & -- & --\\
    & \retone & Complete & 12.00 & 6.75 & 12.12 & 1.381 & 2.19 & 1.049 & 6.30 & 9.80 & 6.65 & 1.239 & 1.143 & 1.416 & 1.062\\
\bottomrule
\end{tabular*}
\end{table*}

\parhead{G1 with weakened actuators}
At 40\% right-leg strength imposed in software, SuperMimic* with original gains fell at 2.68\,s during a squat and at 8.78\,s during a sway. With \retone it completed the same squat (\cref{fig:hw_supp_g1_01}). Over the first 134 frames ($0\le t<2.68$\,s), peak pelvis tilt error dropped from $41.55^\circ$ to $12.95^\circ$ and joint RMS error from $21.36^\circ$ to $6.87^\circ$. The right leg received the largest correction ($\kappa_R=2.27$, $\kappa_L=2.02$, $\kappa_{\mathrm{arms}}=1.19$), giving an inferred unsaturated stiffness of 0.91 times nominal. In 287 of 600 frames, rescaled right-leg torque telemetry exceeded a nominal joint limit (so a motor whose torque limit scaled down to 40\% would have saturated); a physically degraded motor could therefore behave differently.

In unpaired runs at 50\% and 60\% software-imposed right-leg strength, the robot also completed the sway and twist, with inferred unsaturated right-leg stiffness of 0.96 and 0.98 times nominal. At 60\% software-imposed whole-body strength, the operator stopped the original controller at 6.24\,s on the twist. \retone completed a different motion, the walk with a turn.

\parhead{G1 severity sweeps}
Across the 16 completed unpaired SuperMimic* severity-sweep runs with \retone (combining software-imposed weakening and lowered drive gains), affected-leg commands ranged from 9\% below to 23\% above the nominal restoration target $\min\{3,1/(\rho k_s)\}$ (\cref{fig:hardware}f). The largest shortfall occurred on the deep bow at 40\% software-imposed strength (2.28 vs.\ 2.5). The seven arm-swing runs (four strength, three lowered-gain) spanned $-7.3\%$ to $+22.9\%$.

At 80, 60, 40, and 20\% software-imposed right-leg strength on the arm swings, $\kappa_R$ rose from 1.24 to 1.56, 2.32 (\cref{fig:hw_supp_g1_02}), and 2.84 (\cref{fig:hardware}a,f). At 20\% this gave an inferred unsaturated stiffness of 0.57 times nominal against the upper bound of 0.60. Reducing software-imposed whole-body strength from 80\% to 40\% raised $\kappa$ from 1.21 to 2.39 on the walk (\cref{fig:hw_supp_g1_03}) and from 1.41 to 2.28 on the bow (\cref{fig:hardware}a,f), giving inferred unsaturated leg stiffness of 0.96--0.99 and 0.91--1.16 times nominal. At $k_s=0.8,0.6,0.4$, leg commands reached 1.52, 2.05, and 2.42 on arm swings and 1.46, 1.98, and 2.36 on the high reach, giving inferred unsaturated leg stiffness of 0.94--1.23 times nominal (\cref{fig:hw_supp_g1_04}); arm commands rose from 1.34 to 2.18 on arm swings (and from 1.31 to 2.10 on the high reach).

\parhead{G1 delay and faults}
After delay began at 3.0\,s on the high reach (\cref{fig:hw_supp_g1_05}), SONIC lowered $\kappa$ from 1.30 and 1.67 before onset to 1.07 (\cref{fig:hardware}e) and 0.96 (\cref{fig:teaser}a) at 10 and 20\,ms, below the teacher's caps of 1.20 and 0.99. Damping-ratio multipliers of 1.17 and 1.29 exceeded the floors of 1.02 and 1.09. SuperMimic* gave 1.16, 1.13 (\cref{fig:hw_supp_g1_05}), and 1.09 (\cref{fig:hardware}c,e) at 10, 20, and 30\,ms; the latter two slightly exceeded the teacher's caps (1.18, 1.11, and 1.05; \cref{tab:delay_knots}).

Under SuperMimic*, adding a software-imposed whole-body fault to 60\% strength at the 20\,ms delay onset raised $\kappa$ from 1.19 to 2.04 (above the teacher's capped-compensation target $\bar\kappa(20\,\mathrm{ms})/\rho=1.86$). With $k_s=0.6$ as well ($\rho k_s=0.36$), $\kappa$ rose from 1.07 to 2.29, reaching 90\% of the rise within 0.6\,s (\cref{fig:hw_supp_g1_06}).

\parhead{X2 strength and drive gains}
Nominal sway errors were $5.76^\circ$ with original gains and $5.75^\circ$ with \retone. In unpaired Session~1 runs at 80\% and 60\% software-imposed whole-body strength, leg commands on the walk were 1.37 and 1.56, giving inferred unsaturated leg stiffness of 1.10 and 0.93 times nominal. Imposing the same weakening only on the legs gave 1.44 and 1.70 on the squat (\cref{fig:hw_supp_x2_01}). Software-imposed whole-body faults to 80\% and 60\% at 6.0\,s on the walk raised $\kappa$ from 1.13 to 1.52 and from 1.15 to 1.61. The responses reached 90\% of their rise within 0.7 and 0.6\,s (\cref{fig:hw_supp_x2_05}).

At $k_s=0.8$, $\kappa$ was 1.40 on the walk. With 1.5\,kg on its back the X2 completed the deep squat (minimum reference pelvis height 0.32\,m) at $k_s=0.8,0.6$ with commands of 1.30 and 2.05 (\cref{fig:hw_supp_x2_02}). On unloaded Session~2 high kicks at the same whole-body gain scales, the tone layer requested 1.19 and 1.14; filtered network factors ($\kappa/\kv$) of 1.04 and 1.37 brought inferred unsaturated leg stiffness to 0.99 and 0.94 times nominal (\cref{fig:hw_supp_x2_e}).

\parhead{X2 payloads and delay}
The X2 completed a dance unloaded and with four payloads of 1.5--3.5\,kg (up to about 8\% of the 44.8\,kg deployment-model mass, \cref{fig:hw_supp_x2_c}; all Session~2 runs have no original-gain counterparts). Joint error was $9.1^\circ$--$9.7^\circ$ against $9.2^\circ$ unloaded. With 3.5\,kg it also completed a stretch and another dance, plus two dances with 20\,ms delay (\cref{fig:hw_supp_x2_d}). It completed arm strokes at whole-body $k_s=0.8$ with 20\,ms delay from 3.0\,s (\cref{fig:hw_supp_x2_e}). Inferred unsaturated leg stiffness was 1.17--1.30 times nominal on the delayed dances and 1.22 times nominal after onset ($t\ge4$\,s; 1.16 over the full window in \cref{fig:hw_supp_x2_e}) on arm strokes, all below the 20\,ms teacher cap of 2.06. In a separate unpaired Session~2 karate-chop trial (X26), \retone fell at 5.04\,s with leg $k_s=0.8$ and 20\,ms delay from 3\,s.

\subsection{Session 3: Paired X2 Ultra Trials}\label{app:hw_session3}

Session~3 provides four paired X2 trials (\cref{tab:hw_dec25}); X30 appears in \cref{fig:hardware}b,d and X18 in \cref{fig:hardware}b, while X36 and the completed X47 \retone run appear in \cref{fig:teaser}a. We refer to the motions by their session identifiers: X30 (high-step dance), X36 (Wednesday dance), X18 (high-kick dance), and X47 (chest-beat walk). MorphMimic with \retone completed all four (\cref{tab:hw_dec25}). With the original gains, X36 and X30 triggered the height criterion for a fall (estimated pelvis height below 0.40 and 0.35\,m, respectively), X47 triggered the tilt criterion (tilt error above 0.8\,rad), and the operator stopped X18 by gamepad. Each pair used the same motion and perturbation schedule, with one selected trial per controller, so these demonstrations cannot establish success rates.

\parhead{Conditions and ramp}
X18 and X36 combined a 5\,kg backpack (about 11.2\% of the 44.8\,kg deployment-model mass) with lowered gains on all 12 leg joints ($k_s=0.60$). X30 lowered only leg gains ($k_s=0.50$). X47 lowered gains on all 31 joints ($k_s=0.75$) and added 20\,ms of command delay. All runs used $\rho=l=1$.

Gains and delay ramped linearly during the first second of motion. For $a=\clip(t/(1\,\mathrm{s}),0,1)$ and final stiffness scale $b$, the gains ramped independently,
\[
 k_s(t)=1+(b-1)a,\qquad d_s(t)=1+(\sqrt b-1)a .
\]
On X47, $L_c(t)=a\cdot20\,\mathrm{ms}$. Thus the original gains on X18 and X36 had an inferred unsaturated leg stiffness of $0.6K_0$ after the ramp, averaging $0.652K_0$ and $0.672K_0$ over their respective motion windows.

\parhead{Three measurement windows}
\Cref{tab:hw_dec25} uses three windows: the full motion window of each run, the shared window of each pair, and the post-ramp window. The full motion window $\mathcal I$ contains the control steps that the logger marks as motion, which excludes the one-second tail after completion; its duration is $T=|\mathcal I|\Delta$. Over it, we computed the leg mean
\[
 G_{\mathcal I}(z)=\exp\!\left(\frac{1}{12|\mathcal I|}
 \sum_{k\in\mathcal I}\sum_{j=1}^{12}\log z_{k,j}\right).
\]
Here $z=\kappa$ or $\rho k_s\kappa$. The latter estimates delivered stiffness from logged gains below saturation. It cannot verify packet arrival time or torque slopes during saturation.

The shared window of a pair is $0\le t<T_{\mathrm{Original}}$, over which paired joint references matched exactly and reference gravity directions agreed to numerical precision. Pelvis tilt error is the angle between the measured and reference gravity directions in the base frame (independent of yaw). Joint RMS error is computed from measured and reference angles over all 29 body joints and all frames of this window. Over the same 29 body joints, shared-window mean joint jerk (\cref{app:stats}) fell from 1,186 to 453\,rad/s$^3$ on the G1 squat ($-62\%$), from 711 to 200\,rad/s$^3$ on X30 ($-72\%$), from 851 to 607\,rad/s$^3$ on X36 ($-29\%$; \cref{fig:teaser}a), from 1,298 to 791\,rad/s$^3$ on X18 ($-39\%$), and from 549 to 285\,rad/s$^3$ on X47 ($-48\%$). On X36, peak pelvis tilt error with \retone was $10.70^\circ$ over this interval and $10.86^\circ$ over its full motion.

\parhead{Post-ramp compensation}
The post-ramp window restricts each completed run to $1\,\mathrm{s}\le t<T$, where the gains have reached their final values. Because geometric means are multiplicative, the command factors exactly into the tone layer's desired stiffness and the network's correction, $G(\kappa)=G(\kv)\,G(\kappa/\kv)$; the network factor includes the output filter. On X36 (5\,kg backpack and leg $k_s=0.60$), the tone layer requested 1.245, the network multiplied this by 1.418, and the resulting command of 1.766 gave an inferred unsaturated stiffness of 1.060 times nominal. Because all pairs included lowered gains, none isolates payload or delay.

\parhead{Runtime and command limits}
Across the four selected completed \retone runs, mean computation per step was 3.0--3.1\,ms, including 1.25--1.28\,ms for the adapter. No safety-layer command clips were logged in the eight paired trials. Across all joints, the logged torque-limit flag was positive in 38, 5, 15, and 31 frames for the original gains and 0, 0, 0, and 7 frames (none on the legs) for \retone on X18, X36, X30, and X47, respectively. The per-frame leg mean of $\kappa$ reached at least 2.95 in 24 of 490 frames on X36 and 19 of 516 on X30, and in no frames on X18 or X47.

\parhead{Other attempts}
Of the 13 records of this session, eight form the four pairs reported here. One additional X18 run with \retone completed, and three communication errors occurred before motion began. An earlier X47 attempt with \retone at $k_s=0.65$ and 25\,ms delay was aborted at 3.26\,s by a drive-reported motor error (code 61696); the log does not establish its cause. The reported pair used the less severe $k_s=0.75$ and 20\,ms setting.

\subsection{Recorded Sequences}\label{app:hw_results}

\begin{figure*}[p]
\centering
\includegraphics[width=\textwidth]{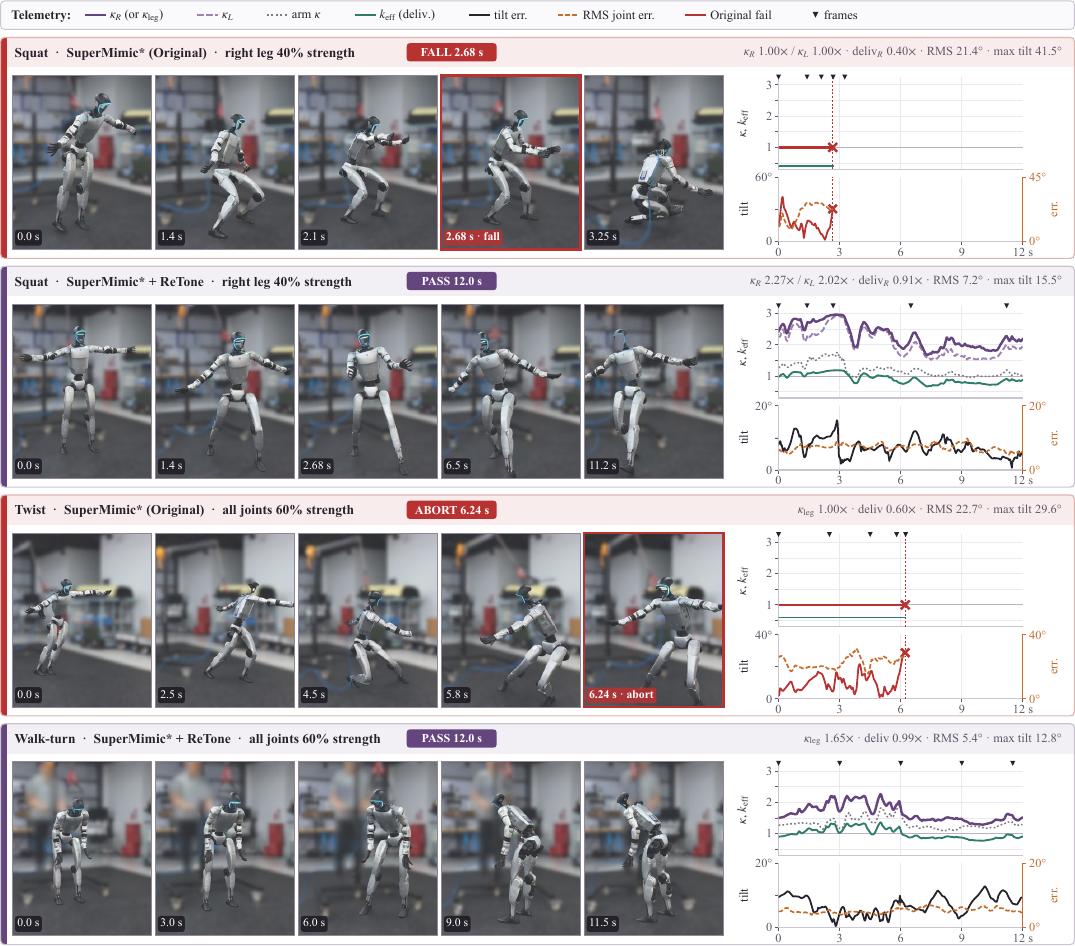}
\caption{G1, original-gain (O) vs.\ \retone (R) contrasts under actuator weakening (SuperMimic*). Top two cards: paired squat with right leg at 40\% strength (O falls at 2.68\,s; R completes the 12\,s motion with $\kappa_R=2.27>\kappa_L=2.02>\kappa_{\mathrm{arms}}=1.19$). The bottom cards show different motions at 60\% whole-body strength. The operator stopped O at 6.24\,s on the twist. R completed the 12\,s walk with a turn. These runs do not form a matched pair.}
\label{fig:hw_supp_g1_01}
\end{figure*}

\begin{figure*}[p]
\centering
\includegraphics[width=\textwidth]{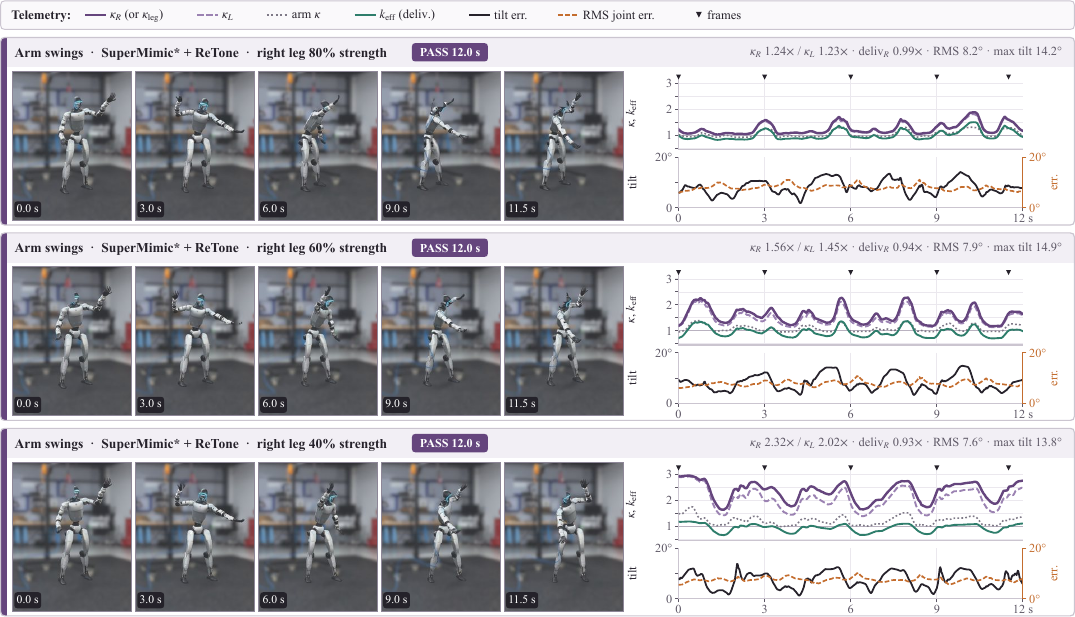}
\caption{G1, right-leg strength sweep from 80\% to 40\% on the arm swings (SuperMimic* with \retone): $\kappa_R$ rises from $1.24$ to $1.56$ and $2.32$, and every run completes.}
\label{fig:hw_supp_g1_02}
\end{figure*}

\begin{figure*}[p]
\centering
\includegraphics[width=\textwidth]{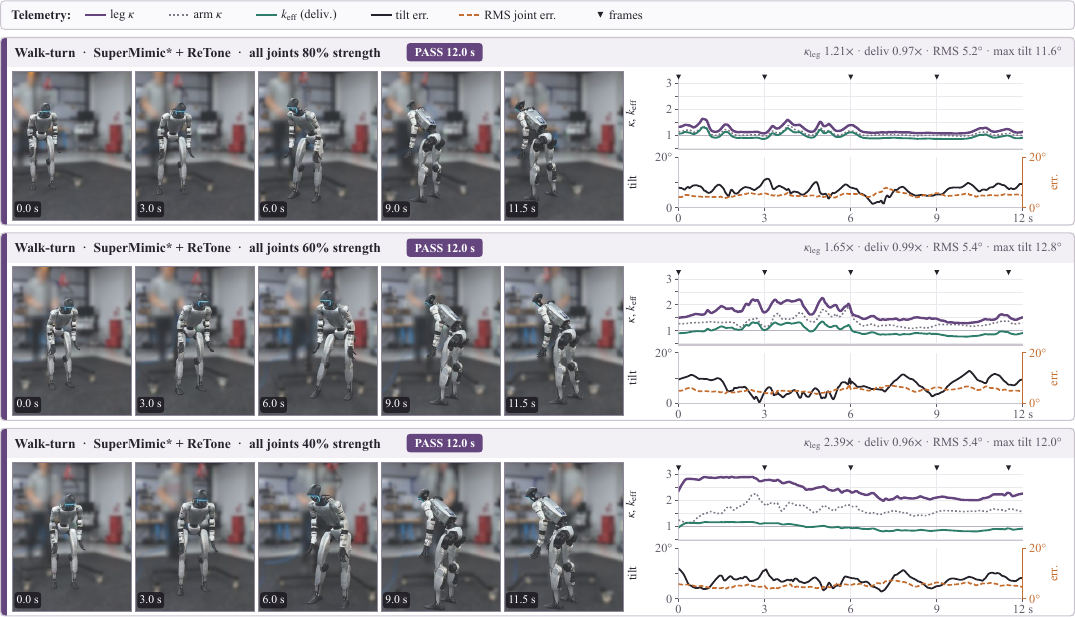}
\caption{G1, whole-body strength sweep from 80\% to 40\% on the walk with a turn (SuperMimic* with \retone): the commanded leg stiffness rises from $1.21$ to $2.39$, keeping inferred unsaturated leg stiffness at $0.96$--$0.99$ times nominal.}
\label{fig:hw_supp_g1_03}
\end{figure*}

\begin{figure*}[p]
\centering
\includegraphics[width=\textwidth]{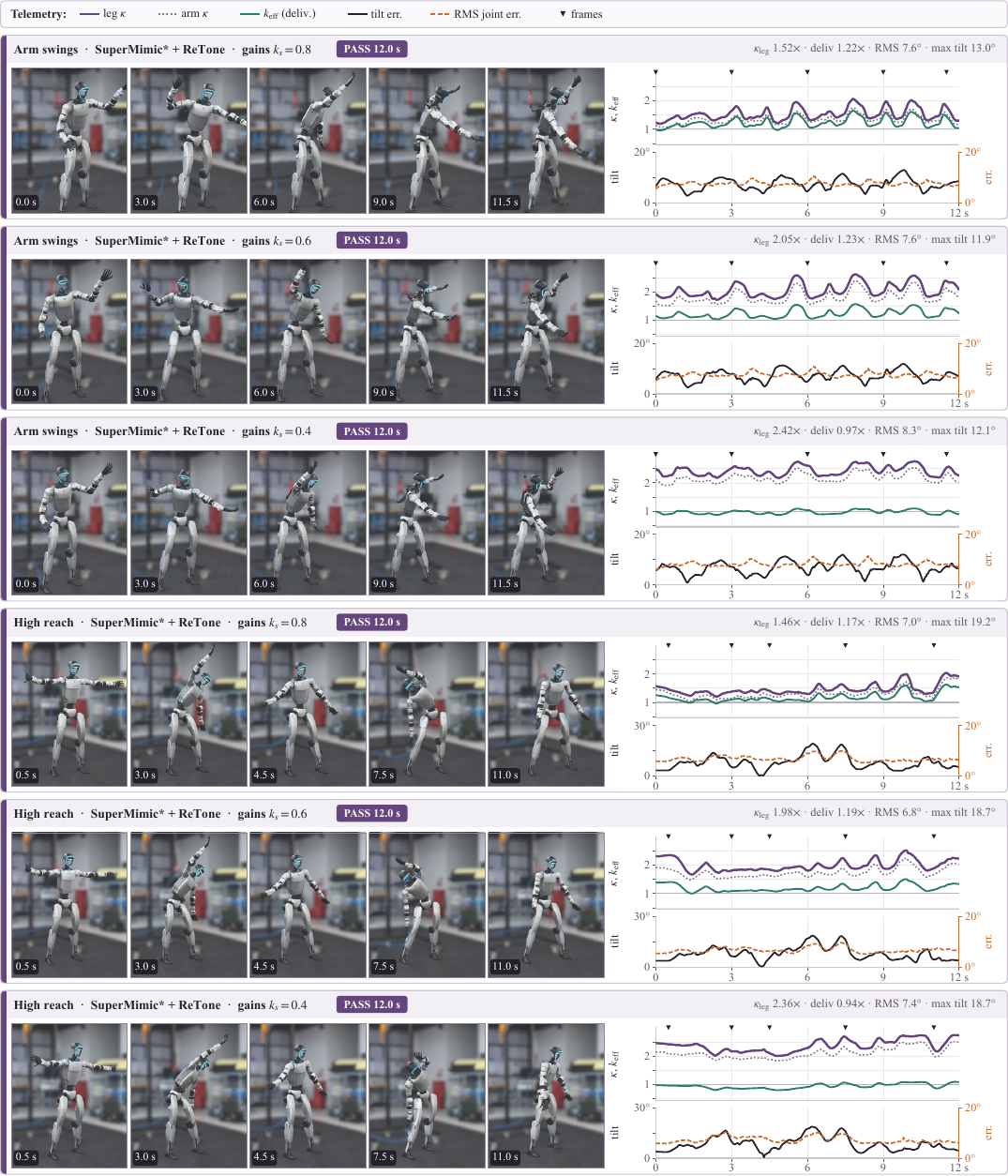}
\caption{G1, drive gains lowered to $k_s=0.8$, $0.6$, and $0.4$ (SuperMimic* with \retone) on the arm swings (top three cards) and the high reach (bottom three cards): the commanded leg stiffness rises from $1.52$ to $2.42$ and from $1.46$ to $2.36$, and every run completes.}
\label{fig:hw_supp_g1_04}
\end{figure*}

\begin{figure*}[p]
\centering
\includegraphics[width=\textwidth]{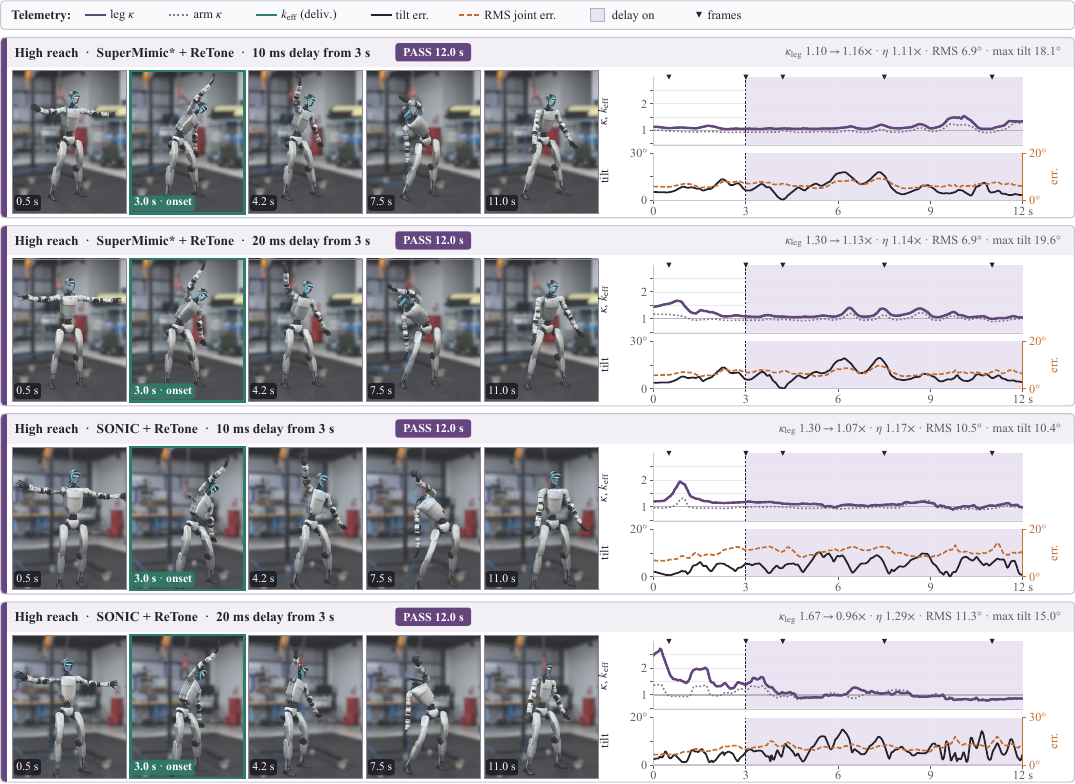}
\caption{G1, mid-motion command delay of 10 and 20\,ms switched on at $t=3.0$\,s of the high reach (shaded: $t\ge3.0$\,s) under SuperMimic* (top two cards) and SONIC (bottom two cards), both with \retone. Under SONIC, the post-onset commanded leg stiffness stays at $1.07$ and $0.96$, below the teacher's caps of $1.20$ and $0.99$; under SuperMimic* it stays at $1.16$ and $1.13$ (against teacher caps of $1.18$ and $1.11$).}
\label{fig:hw_supp_g1_05}
\end{figure*}

\begin{figure*}[p]
\centering
\includegraphics[width=\textwidth]{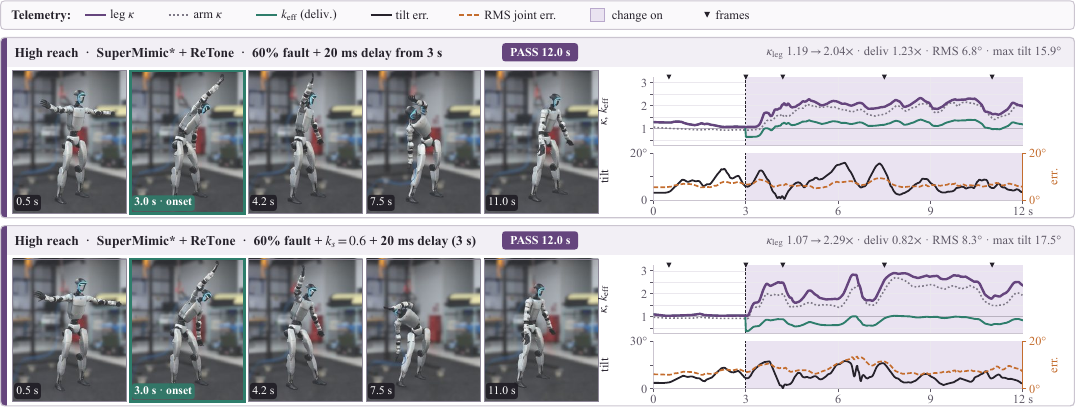}
\caption{G1, combined mid-motion changes switched on at $t=3.0$\,s of the high reach (SuperMimic* with \retone; shaded: $t\ge3.0$\,s). Top: whole-body fault to 60\% strength with 20\,ms delay (commanded leg stiffness $1.19$ to $2.04$). Bottom: the same with drive gains lowered to $k_s=0.6$ ($1.07$ to $2.29$).}
\label{fig:hw_supp_g1_06}
\end{figure*}

\begin{figure*}[p]
\centering
\includegraphics[width=\textwidth]{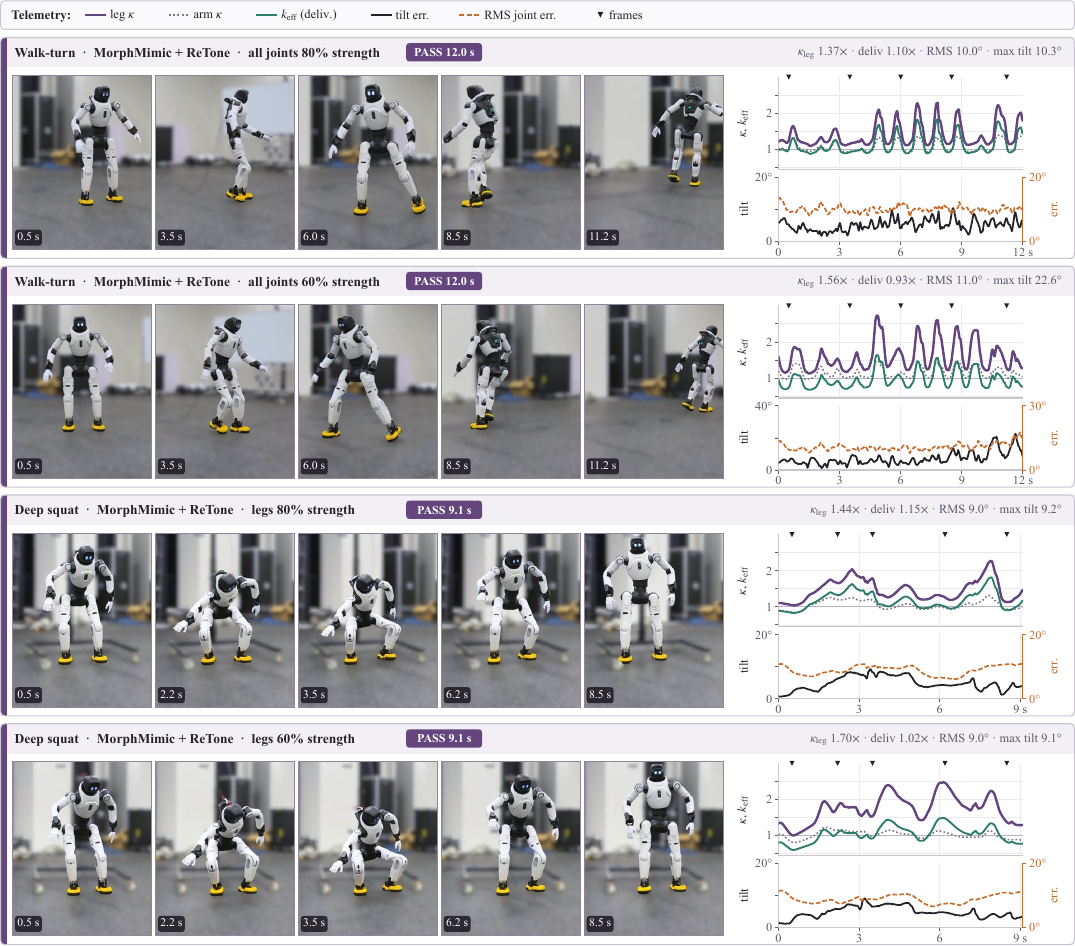}
\caption{X2 Ultra (Session~1), actuator weakening sweeps (MorphMimic with \retone). Top two cards: all actuators at 80\% and 60\% strength on the walk with a turn. Bottom two cards: leg actuators at 80\% and 60\% strength on the deep squat.}
\label{fig:hw_supp_x2_01}
\end{figure*}

\begin{figure*}[p]
\centering
\includegraphics[width=\textwidth]{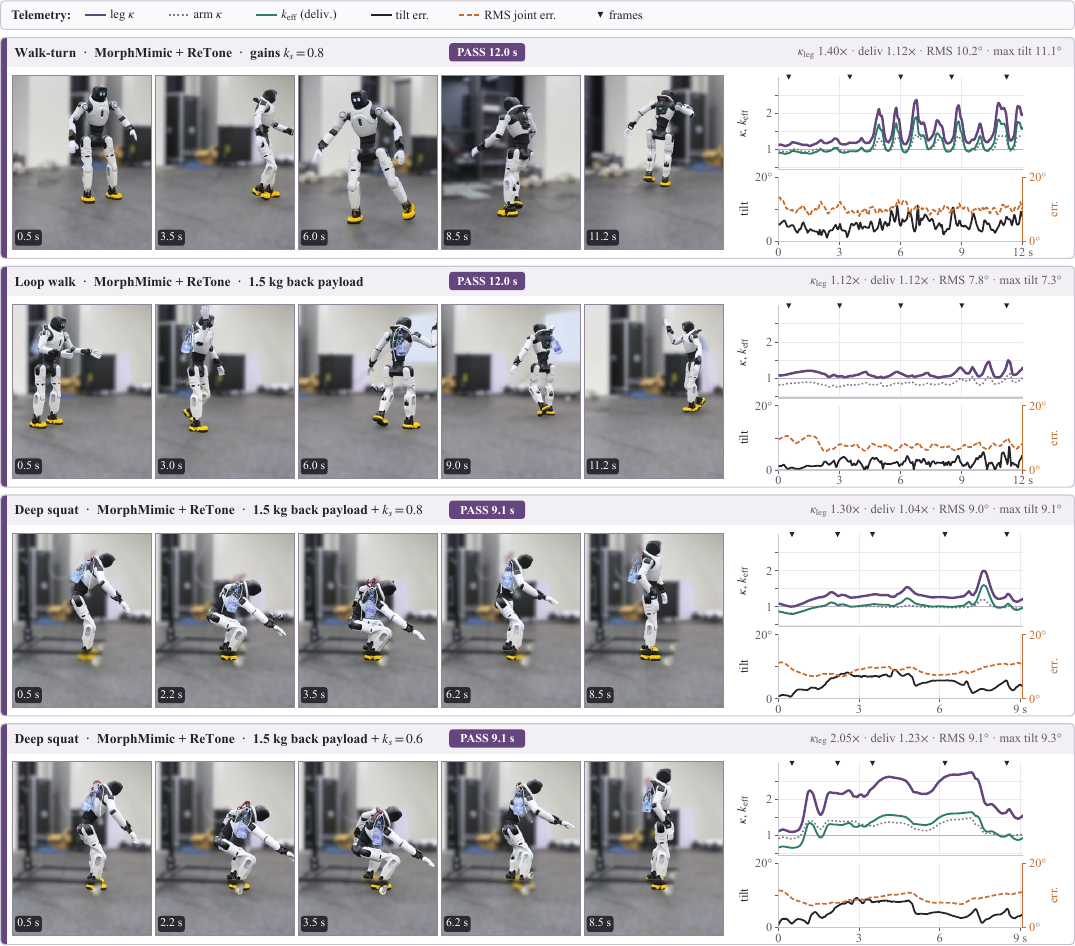}
\caption{X2 Ultra (Session~1), lowered drive gains and a 1.5\,kg bottle on the back (MorphMimic with \retone). Top: walk with a turn at $k_s=0.8$. Second: loop walk with the 1.5\,kg bottle. Bottom two cards: deep squat with the bottle at $k_s=0.8$ and $0.6$ (commanded leg stiffness $1.30$ and $2.05$).}
\label{fig:hw_supp_x2_02}
\end{figure*}

\begin{figure*}[p]
\centering
\includegraphics[width=\textwidth]{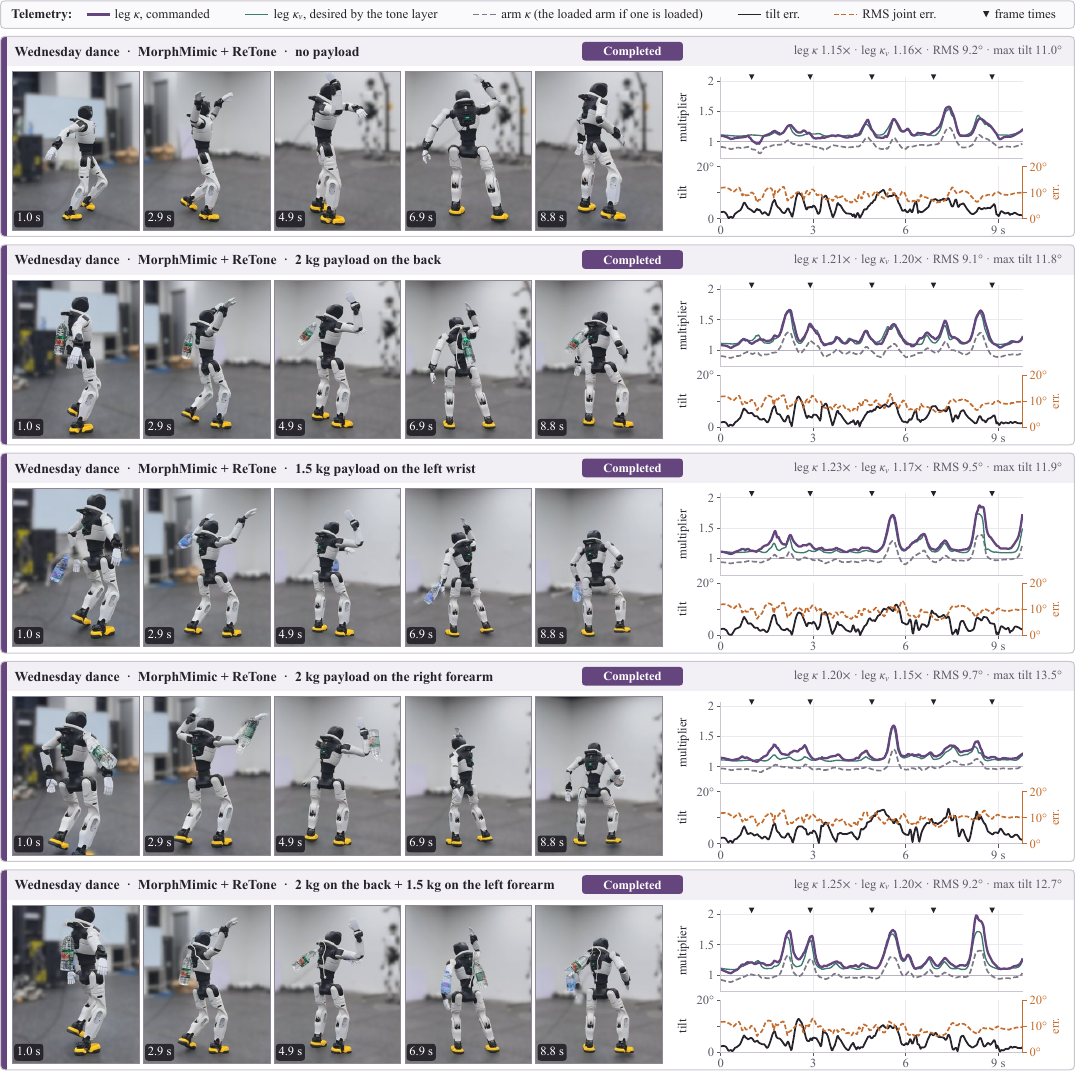}
\caption{X2 Ultra (Session~2), controlled payload sweep on one dance (MorphMimic with \retone): unloaded, 2\,kg on the back, 1.5\,kg on the left wrist, 2\,kg on the right forearm, and 3.5\,kg (2\,kg on the back + 1.5\,kg on the left forearm). The four loaded runs complete with RMS joint error within $9.1^\circ$--$9.7^\circ$ (against $9.2^\circ$ unloaded).}
\label{fig:hw_supp_x2_c}
\end{figure*}

\begin{figure*}[p]
\centering
\includegraphics[width=\textwidth]{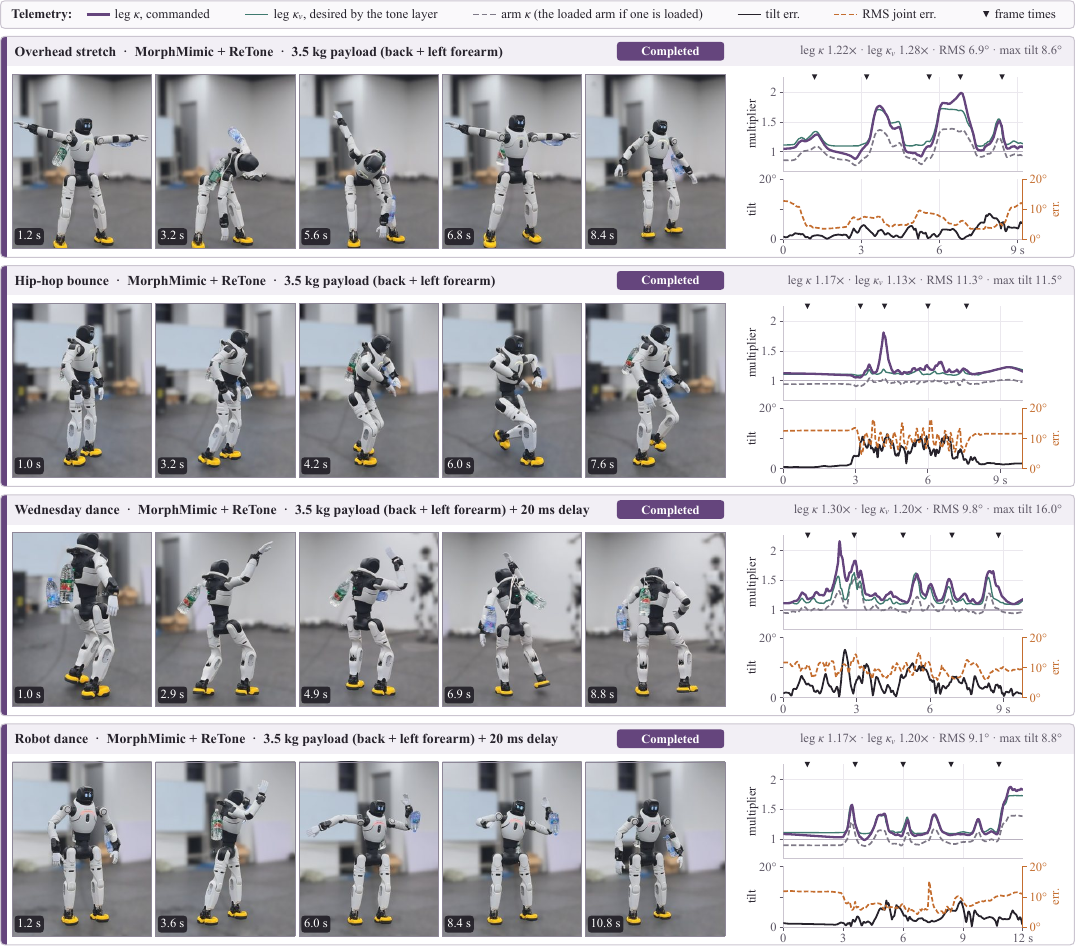}
\caption{X2 Ultra (Session~2), 3.5\,kg payload (2\,kg on the back + 1.5\,kg on the left forearm) across motions and with a 20\,ms delay (MorphMimic with \retone). Top two cards: overhead stretch and hip-hop bounce. Bottom two cards: two dances with 20\,ms command delay from $t=0$.}
\label{fig:hw_supp_x2_d}
\end{figure*}

\begin{figure*}[p]
\centering
\includegraphics[width=\textwidth]{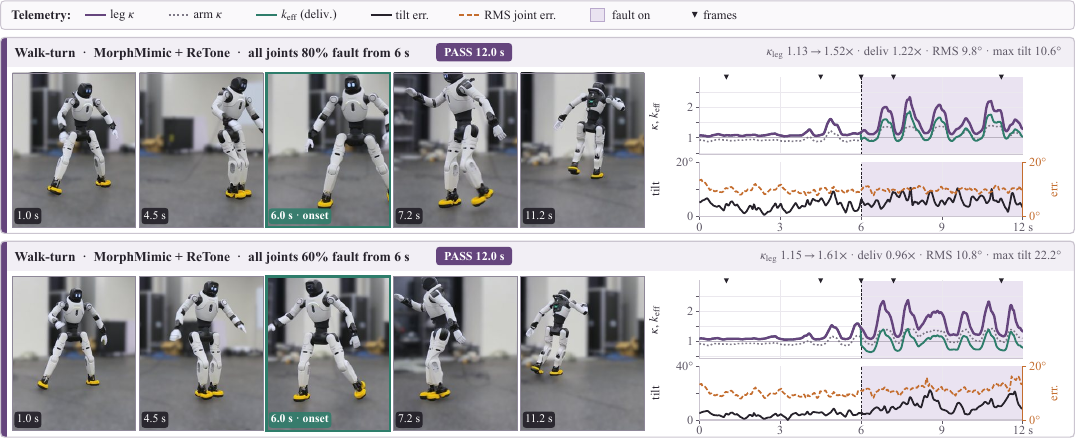}
\caption{X2 Ultra (Session~1), mid-motion whole-body faults switched on at $t=6.0$\,s of the walk with a turn (MorphMimic with \retone; shaded: $t\ge6.0$\,s): fault to 80\% (top; commanded leg stiffness $1.13$ to $1.52$) and fault to 60\% (bottom; $1.15$ to $1.61$).}
\label{fig:hw_supp_x2_05}
\end{figure*}

\begin{figure*}[p]
\centering
\includegraphics[width=\textwidth]{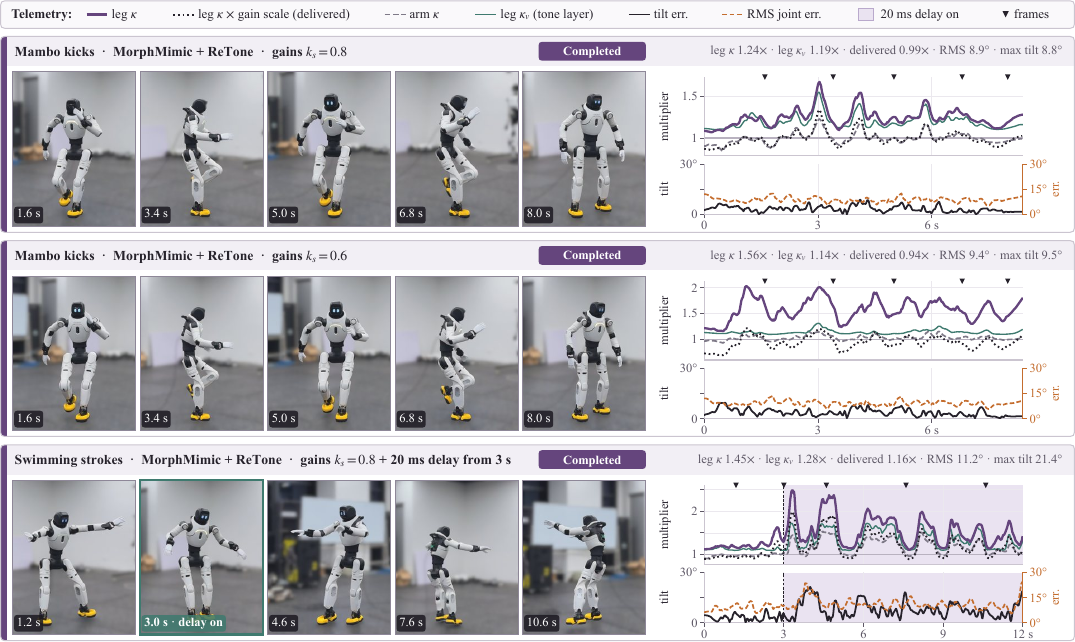}
\caption{X2 Ultra (Session~2), lowered drive gains and mid-motion delay onset (MorphMimic with \retone). Top two cards: all gains lowered to $k_s=0.8$ and $0.6$ on the dance with single-leg high kicks (inferred unsaturated leg stiffness $0.99$ and $0.94$ times nominal; tone layer requests $\kv=1.19$ and $1.14$). Bottom card: $k_s=0.8$ with 20\,ms command delay switched on at $t=3.0$\,s of the arm-stroke sequence (shaded).}
\label{fig:hw_supp_x2_e}
\end{figure*}

\Cref{fig:hw_supp_g1_01,fig:hw_supp_g1_02,fig:hw_supp_g1_03,fig:hw_supp_g1_04,fig:hw_supp_g1_05,fig:hw_supp_g1_06} show the G1 and \cref{fig:hw_supp_x2_01,fig:hw_supp_x2_02,fig:hw_supp_x2_c,fig:hw_supp_x2_d,fig:hw_supp_x2_05,fig:hw_supp_x2_e} show X2 Sessions~1 and~2 (the card headers label the high-kick dance as ``Mambo kicks'' and the arm-stroke sequence as ``Swimming strokes''). Each card pairs five frames with 50\,Hz stiffness commands and tracking error; when $\rho k_s\ne 1$, the plots also show the inferred unsaturated stiffness $\rho k_s\kappa$ relative to $K_0$ (labeled $k_{\mathrm{eff}}$ on G1 and Session~1 cards and ``delivered'' on \cref{fig:hw_supp_x2_e}). On the failed original-gain cards, the nominal arm stiffness trace (identically 1) is omitted. For mid-motion changes on the G1 and in Session~1 (\cref{fig:hw_supp_g1_05,fig:hw_supp_g1_06,fig:hw_supp_x2_05}), card headers compare pre- and post-onset geometric means; all other cards and all RMS/tilt summaries in card headers use whole motion windows (rather than the shared windows of \cref{tab:hw_dec25}). Session~2 traces also show the tone layer's desired stiffness $\kv$.

\section{Related Work}\label{app:related}\label{sec:related}

\parhead{Humanoid whole-body motion tracking}
Physics-based character control demonstrated that reinforcement learning can track large libraries of human motions in simulation~\citep{peng2018deepmimic,luo2023phc}. Recent humanoid controllers transfer this tracking paradigm to physical robots for expressive whole-body control and teleoperation~\citep{cheng2024exbody,fu2024humanplus,he2024omnih2o,he2025hover}, and scale to generalist motion trackers and behavior foundation models~\citep{chen2025gmt,beyondmimic2025,sonic2025,supermimic2026,holomotion2026,scalebfm2026,hgpt2026,yang2026morphmimic} that track reference motions from motion-capture archives~\citep{mahmood2019amass,harvey2020lafan1} or learned human motion generation and representation models~\citep{tevet2023mdm,jiang2023motiongpt,shi2025genm3,shi2026mcmogen,shi2026morefun}. Because training a generalist tracker is costly and assumes nominal robot dynamics and fixed servo gains, trackers are typically deployed with frozen weights. \retone is orthogonal to tracker architecture and reference source, adapting joint impedance for any frozen tracker without retraining it or modifying its inputs.

\parhead{Adapting a frozen policy}
Residual adapters modify the inputs, references, or actions of a frozen policy~\citep{any2track,splitadapter,sun2026mosaic,stabres2026,resmimic,huang2026adamimic,tear,cai2026ila,parsuram2026cgmt}. Other methods augment locomotion controllers~\citep{daac,sgcpg,cheng2022l1rl,lyu2024rl2ac}, infer dynamics from history~\citep{kumar2021rma}, search for new behaviors after damage~\citep{cully2015}, or align simulation with reality~\citep{hwangbo2019,he2025asap,xie2026fada}. \retone instead commands joint gains directly; on regular periods under \cref{obs:mask}, a held offset alone cannot undo a change in unsaturated PD slopes.

\parhead{Variable impedance}
Building on impedance control~\citep{hogan1985,abudakka2020}, learned controllers have compared action spaces and controller gains~\citep{peng2017actionspace,bronars2026tune}, placed the gains in the policy's action space~\citep{buchli2011,martinmartin2019vices,bogdanovic2020,spoljaric2025varstiff,radosavovic2024terrain,gainadaptor,jammot2026impedancemimic}, added impedance reflexes or online gain adaptation~\citep{huang2026unireflex,zhang2025bresa,wang2026stiffness,lee2022draco}, adapted impedance alongside a fixed whole-body policy~\citep{kpi,do2026compliantwbc}, trained compliant policies~\citep{chip,softmimic,xu2025facet,lu2026gentlehumanoid,zhang2026falcon}, and deployed a distilled residual torque controller at 1\,kHz~\citep{son2026tam}. \retone combines plug-in deployment on a frozen tracker with separating desired-impedance choice from online hardware compensation.

\parhead{Adaptive and fault-tolerant control}
Adaptive control compensates for uncertainty in the control channel~\citep{slotine1987,tao2004}, and fault-hiding reconfiguration makes a faulty plant appear nominal to its controller~\citep{lunze2006,richter2011}. \Cref{obs:mask} gives joint-servo masking conditions, and \cref{obs:evidence} shows that a finite window of nominal-looking motion cannot sustain masking if the adapter preserves nominal commands on nominal windows. We also draw on delay gain limits~\citep{hale1993,zhao2015latency,smith1957}, momentum-based observers~\citep{deluca2003,haddadin2017,sariyildiz2015}, and learned fault handlers~\citep{lee2026tolebi,zhong2026ftwbc,gravina2026faulttolerant}.

\end{document}